\documentclass{article}

\PassOptionsToPackage{numbers,sort&compress}{natbib}
\usepackage{PRIMEarxiv}

\usepackage[utf8]{inputenc} 
\usepackage[T1]{fontenc}    
\usepackage{hyperref}       
\usepackage{url}            
\usepackage{booktabs}       
\usepackage{amsmath}
\usepackage{amsfonts}       
\usepackage{nicefrac}       
\usepackage{microtype}      
\usepackage{fancyhdr}       
\usepackage{graphicx}       
\usepackage{tabularx}
\usepackage{array}
\usepackage{natbib}
\usepackage[font=small,labelfont=bf]{caption}
\usepackage{newunicodechar}
\usepackage{afterpage}
\usepackage{float}
\usepackage[section]{placeins}
\graphicspath{{media/}}     

\numberwithin{figure}{subsection}
\numberwithin{table}{subsection}
\newunicodechar{≤}{\ensuremath{\leq}}
\newunicodechar{≥}{\ensuremath{\geq}}
\newunicodechar{−}{\ensuremath{-}}
\newunicodechar{×}{\ensuremath{\times}}
\newunicodechar{±}{\ensuremath{\pm}}
\newunicodechar{Δ}{\ensuremath{\Delta}}
\newunicodechar{²}{\ensuremath{^{2}}}
\newunicodechar{³}{\ensuremath{^{3}}}
\newunicodechar{°}{\ensuremath{^{\circ}}}
\newunicodechar{µ}{\ensuremath{\mu}}

\title{Agent One Technical Report}

\author{
  Trinidad Monreal\textsuperscript{a}, Paula Riba\textsuperscript{a,b}, Hern\'an Chaves\textsuperscript{a,c}, Diego Fern\'andez Slezak\textsuperscript{a,d,e}, Mauricio F. Farez\textsuperscript{a,f,g} \\[8pt]
  \small\textsuperscript{a}Entelai, Buenos Aires, Argentina \\
  \small\textsuperscript{b}Departamento de Im\'agenes mamarias, Instituto Oulton, C\'ordoba, Argentina \\
  \small\textsuperscript{c}Departamento de Im\'agenes, Fleni, Buenos Aires, Argentina \\
  \small\textsuperscript{d}Departamento de Computaci\'on, Facultad de Ciencias Exactas y Naturales, Universidad de Buenos Aires, Buenos Aires, Argentina \\
  \small\textsuperscript{e}Instituto en Ciencias de la Computaci\'on (ICC), CONICET--Universidad de Buenos Aires, Buenos Aires, Argentina \\
  \small\textsuperscript{f}Departamento de Neurolog\'ia, Fleni, Buenos Aires, Argentina \\
  \small\textsuperscript{g}Centro para la Investigaci\'on de Enfermedades Neuroinmunol\'ogicas (CIEN), Fleni, Buenos Aires, Argentina
}

\begin{document}
\maketitle

\begin{abstract}
Agent One is an AI-native imaging platform that integrates a picture archiving and communication system (PACS), a radiology information system (RIS), and a DICOM viewer with embedded artificial intelligence (AI) tools. This technical report describes its three AI modules: Agent Mammo for digital screening mammography, Agent X-Ray for chest radiography, and Agent Neuro for volumetric brain MRI. Each module separates image analysis from report drafting. Deep learning models first detect, localize, segment, or quantify findings, and a second stage then drafts a structured report for the radiologist. In Agent X-Ray and Agent Neuro, this report is built from fixed templates by deterministic rules. In Agent Mammo, a vision-language model describes the study and deterministic safety rules decide whether that description is used: a report is drafted only for studies classified as negative or benign, and every other study receives a fixed report that defers interpretation to the radiologist. We evaluated the malignancy and breast density outputs of Agent Mammo on five cohorts that differ in geography, acquisition equipment, disease prevalence, and reference standard; Agent X-Ray in a multi-reader observer study of COVID-19 pneumonia and against three radiologists on 200 CheXpert studies; and Agent Neuro in studies of volumetric concordance, scanner robustness, lesion segmentation, atrophy prevalence, and clinical decision impact. Agent One is an assistive tool: every AI output and draft report must be reviewed, edited, and signed by a qualified physician. We describe the operating boundaries and limitations of each module.
\end{abstract}


\section{Introduction}\label{sec:1}

The integration of artificial intelligence (AI) into routine radiological workflows offers a pathway to reduce physician workload, reduce diagnostic variability, and accelerate patient triage. However, deploying deep learning models across imaging modalities requires architectures tailored to specific clinical requirements, from identifying subtle abnormalities in high-resolution mammograms to quantifying progressive subcortical atrophy in 3D neuroimaging.

Agent One was developed to address these challenges by embedding assistive computer-aided detection and diagnosis (CADe/CADx) tools in the Picture Archiving and Communication System (PACS), Radiology Information System (RIS), and DICOM viewer used to read studies, whether as part of the Agent One platform or connected to an institution's existing PACS. The AI tools support the radiologist during interpretation (concurrent reading) and help prioritize the worklist (triage). They do not replace the radiologist's judgment. Under a human-in-the-loop model, the physician reviews every AI output and makes the final diagnosis. Agent One currently includes three AI modules:

\begin{itemize}
\item
  \textbf{Agent Mammo:} targeted at breast cancer screening, it drafts structured BI-RADS reports for negative and benign studies and refers all other studies to the radiologist.
\item
  \textbf{Agent X-Ray:} designed for the triage of chest radiographs across a 14-class pathology taxonomy.
\item
  \textbf{Agent Neuro:} designed for quantitative neuroimaging, it provides volumetric parcellation and lesion delineation for neurodegenerative and demyelinating diseases.
\end{itemize}

This technical report describes the system architecture of Agent One (Section~\ref{sec:2}), the modality-specific perception and reasoning implementations (Section~\ref{sec:3}), the clinical evaluation and validation of each module (Section~\ref{sec:4}), and the limitations, operating boundaries, and clinical safety framework (Section~\ref{sec:5}).

\section{System Architecture}\label{sec:2}

Agent One is an AI-native imaging platform that combines a PACS, a RIS, and a DICOM viewer with embedded AI tools. As a platform, it accepts, stores, and displays studies from any DICOM-compliant modality. The AI modules can run within this platform or be connected to an institution's existing PACS. In the latter case, radiologists keep reading in their own viewer, and the AI outputs arrive in the study as standard DICOM objects (Section~\ref{sec:2_3}). The rest of this report focuses on the AI modules.

To ensure wide accessibility, computational efficiency, and clinical interpretability, the modules share a decoupled perception-reasoning architecture. This division isolates spatial localization from narrative generation, which provides transparent diagnostic evidence and mitigates the risks inherent to end-to-end models. The architecture operates through three sequential stages and serves as a high-level framework that is customized within the specific pipeline of each modality.

\FloatBarrier
\subsection{Upstream Perception Engine}\label{sec:2_1}

Raw DICOM inputs undergo modality-specific preprocessing prior to feature extraction. Following this standardization, the perception engines use deep learning backbones tailored to the spatial dimensions and clinical targets of the input data (for example, 2D spatial localization for radiography and mammography, or 3D volumetric segmentation for MRI). The neural network architectures, preprocessing steps, training datasets, and classification thresholds of each module are described in the respective sections of Section~\ref{sec:3}.

\FloatBarrier
\subsection{Downstream Multimodal Reasoning and Synthesis}\label{sec:2_2}

The extracted perceptual features are routed to downstream synthesis modules that generate standardized clinical narratives. To accommodate the different complexity of report generation across clinical domains, Agent One uses two types of synthesis engines:

\begin{itemize}
\item
  \textbf{Agent Mammo:} a Vision-Language Model (VLM) describes the study, and deterministic safety rules decide whether that description is used in a structured BI-RADS report.
\item
  \textbf{Agent X-Ray and Agent Neuro:} deterministic, template-based logic gateways map upstream statistical triggers and probabilistic outputs directly into standardized radiological prose.
\end{itemize}

\FloatBarrier
\subsection{Encapsulation and Interoperability}\label{sec:2_3}

To provide immediate, at-a-glance triage, the final outputs are rendered into visually structured PDF reports containing quantitative metrics, normative distribution curves, heatmaps, and spatial reconstructions, as appropriate for each modality. These deliverables are produced in the deployment language and serialized as standard DICOM objects: a Structured Report (SR) containing the report text, and the visual PDF summary, stored both as a DICOM Encapsulated PDF and as Secondary Capture images. All objects are stored with the original images in the PACS in use, either the Agent One PACS or the institution's existing PACS. The Agent One viewer displays the encapsulated PDF, while the Secondary Capture images make the summary visible in any DICOM viewer.

\FloatBarrier
\subsection{Clinical Workflow Integration: Worklist and DICOM Viewer}\label{sec:2_4}

Whether the AI modules run within the Agent One platform or are connected to an institution's existing PACS, a study follows the same path: studies from DICOM-compliant modalities are stored in the PACS, AI analysis starts automatically for supported study types, and a draft report is returned to the study. The report status, shown in the worklist, tracks this progress through four states:

\begin{itemize}
\item
    \textbf{Analyzing:} the AI modules are running (upstream perception followed by downstream reasoning and synthesis).
\item
    \textbf{AI Pre-report:} the analysis is complete, and the AI-generated draft report (SR) and its PDF summary are available in the study.
\item
    \textbf{Physician Pre-report:} the draft has been edited and saved by a physician and can still be modified.
\item
    \textbf{Final Report:} the report has been signed by a physician and can no longer be edited.
\end{itemize}

\begin{figure}[!htbp]
\centering
\includegraphics[width=\linewidth,height=0.82\textheight,keepaspectratio]{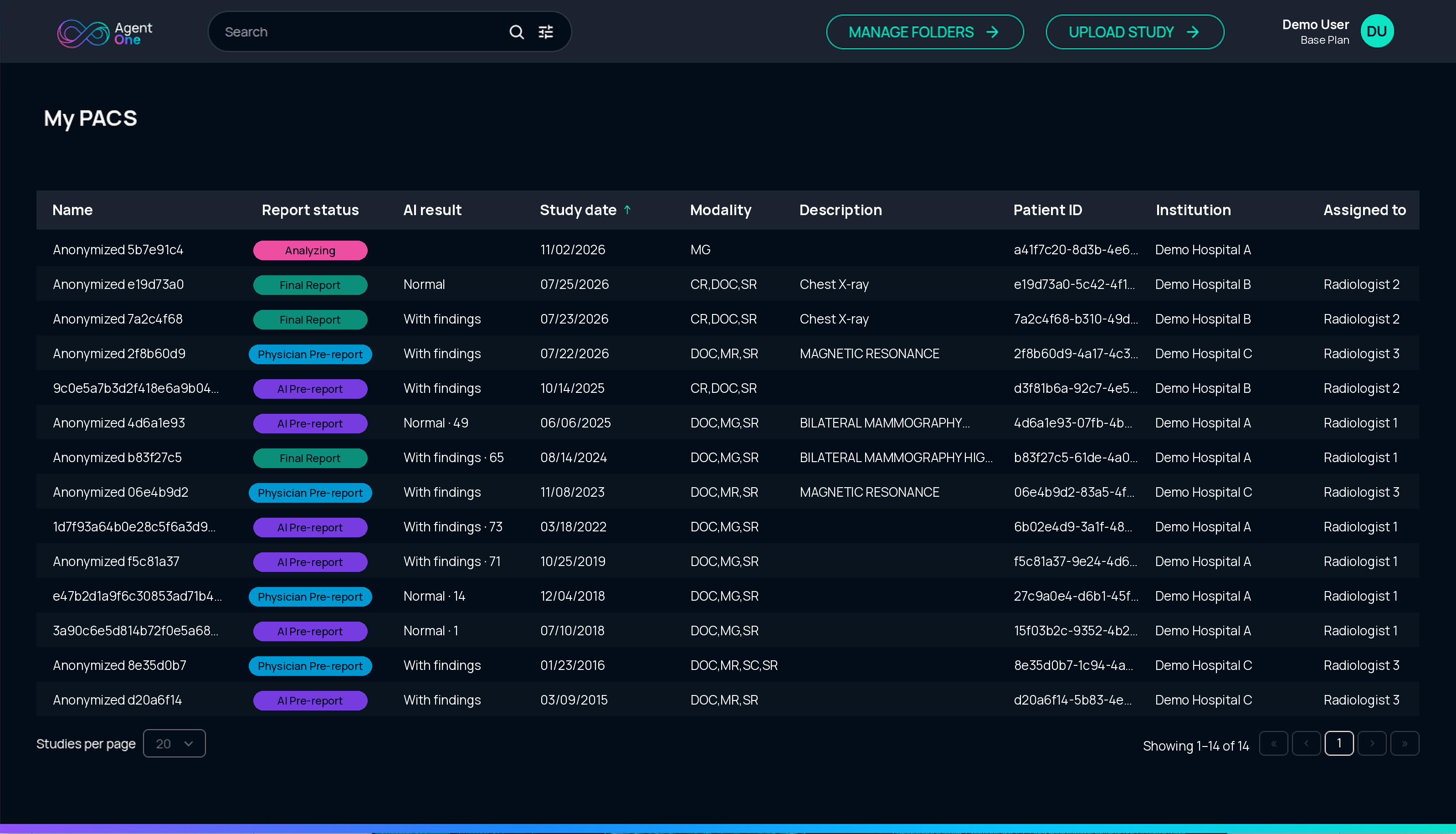}
\caption{Agent One worklist showing report status and AI result for each study. Patient names are anonymized by the system; user, institution and radiologist names are placeholders.}
\label{fig:2_4_1}
\end{figure}

The Agent One worklist (Figure~\ref{fig:2_4_1}) lists each study with its report status and AI result (Normal or With findings), allowing the radiologist to prioritize reading. Opening a study loads the DICOM viewer (Figures 2.4.2--2.4.4), which displays the images alongside the report text and allows encapsulated PDF summaries to be viewed directly within the interface (examples in Figures 3.1.3, 3.2.1, 3.3.1, and 3.3.2). The Physician Pre-report and Final Report states are available in the Agent One viewer, where the radiologist can copy, edit or finalize the report. When the modules are connected to an institutional PACS, the report is delivered to that PACS as an AI Pre-report (SR and PDF) and displayed in the institution's own viewer.

\begin{figure}[!htbp]
\centering
\includegraphics[width=\linewidth,height=0.82\textheight,keepaspectratio]{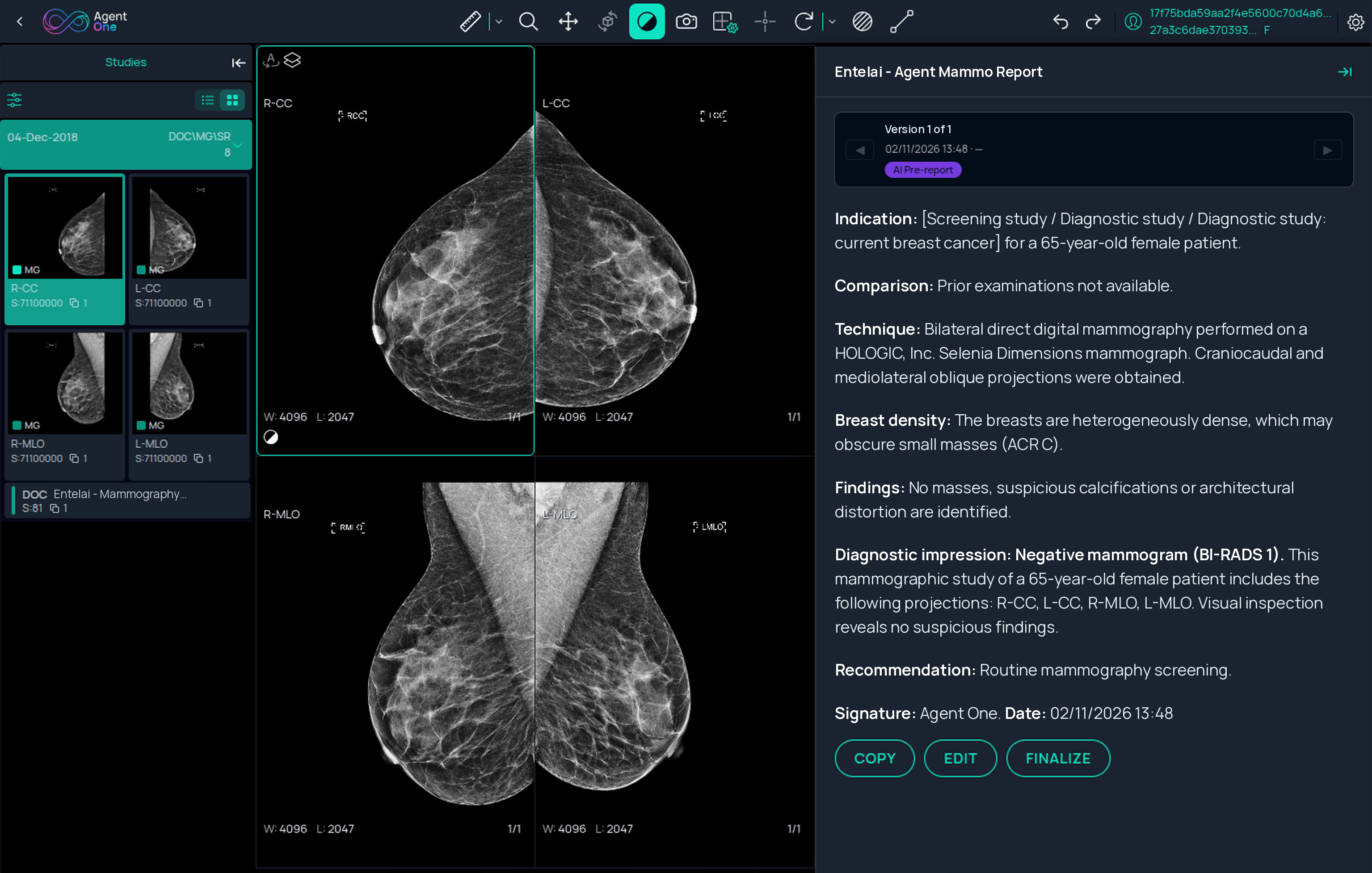}
\caption{Example of Agent Mammo in the DICOM viewer for a 65-year-old female patient with a ground-truth BI-RADS 1 and ACR density C: four-view screening mammogram and the AI pre-report, which the radiologist can copy, edit or finalize.}
\label{fig:2_4_2}
\end{figure}

\begin{figure}[!htbp]
\centering
\includegraphics[width=\linewidth,height=0.82\textheight,keepaspectratio]{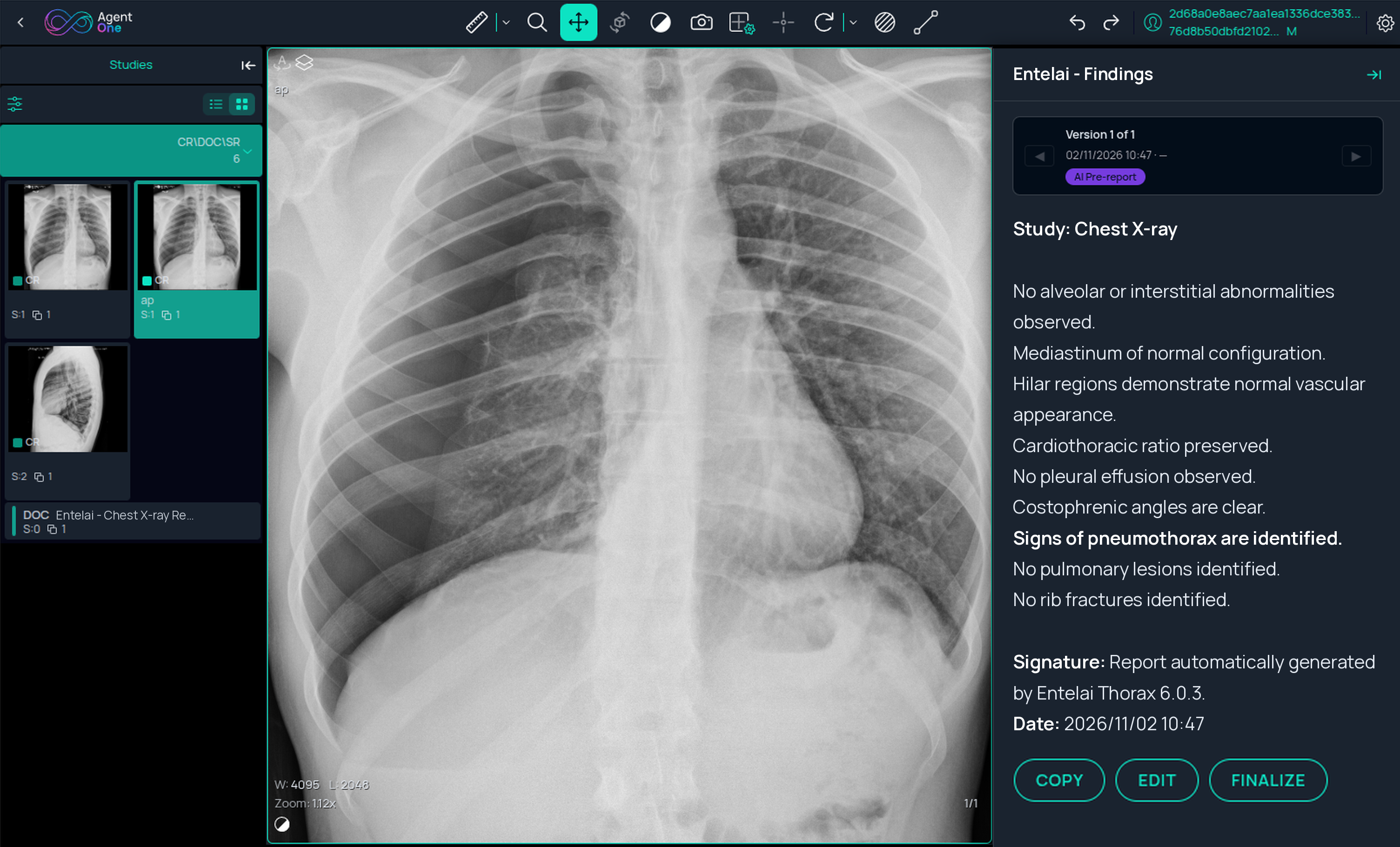}
\caption{Example of Agent X-Ray in the DICOM viewer for a 28-year-old male patient with a ground-truth diagnosis of pneumothorax: frontal chest radiograph and the AI pre-report, which the radiologist can copy, edit or finalize. The study also contains a lateral series, which is not analyzed.}
\label{fig:2_4_3}
\end{figure}

\begin{figure}[!htbp]
\centering
\includegraphics[width=\linewidth,height=0.82\textheight,keepaspectratio]{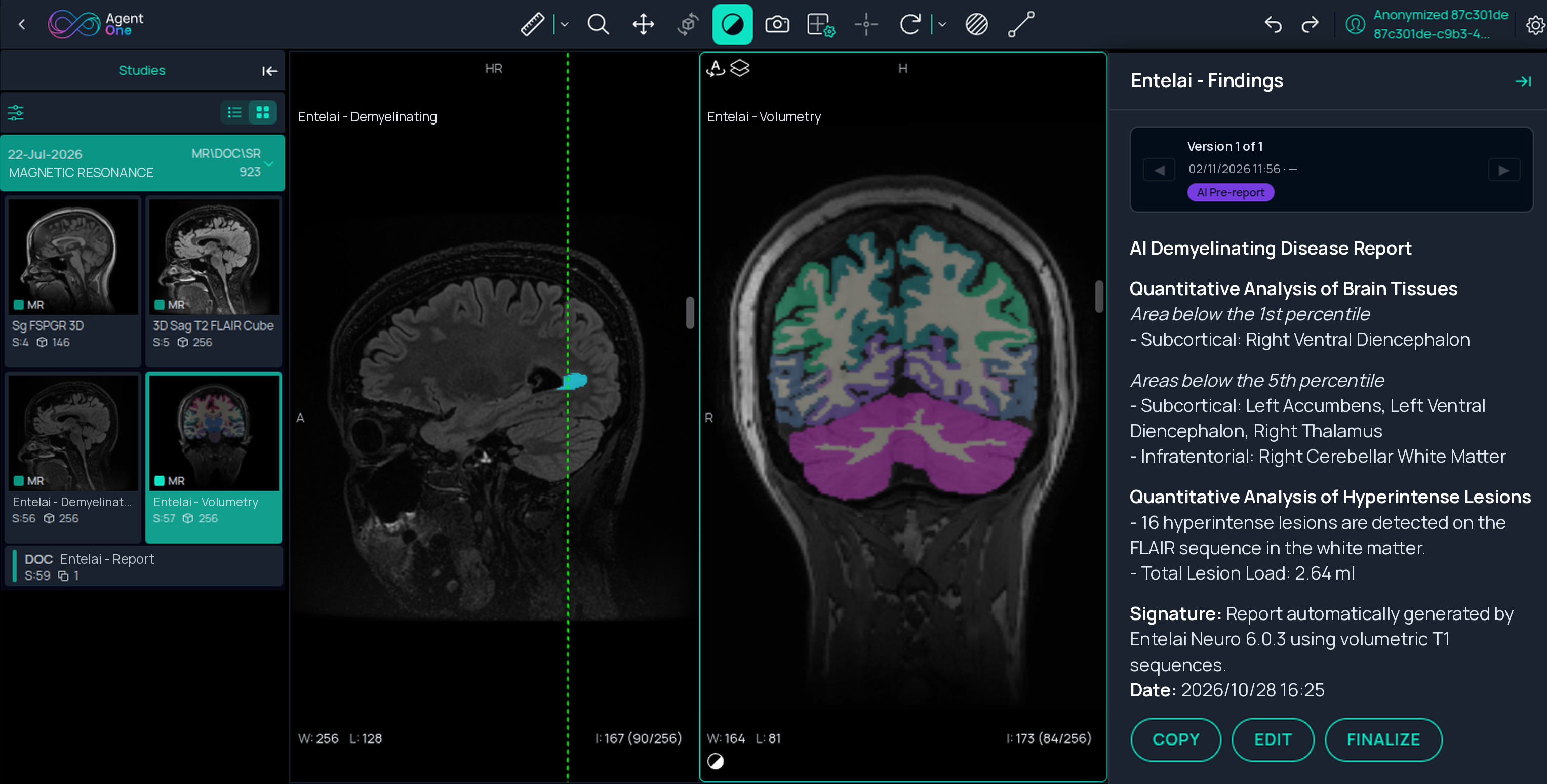}
\caption{Example of Agent Neuro in the DICOM viewer for a 34-year-old female patient: lesion overlay on sagittal FLAIR, parcellation overlay on coronal T1, and the AI pre-report, which the radiologist can copy, edit or finalize.}
\label{fig:2_4_4}
\end{figure}

\section{Modality-Specific Modules}\label{sec:3}

This section describes how the Agent One architecture is implemented in each of the three clinical domains, highlighting the solutions engineered for each modality.

\FloatBarrier
\subsection{Agent Mammo}\label{sec:3_1}

\begin{figure}[!htbp]
\centering
\includegraphics[width=\linewidth,height=0.82\textheight,keepaspectratio]{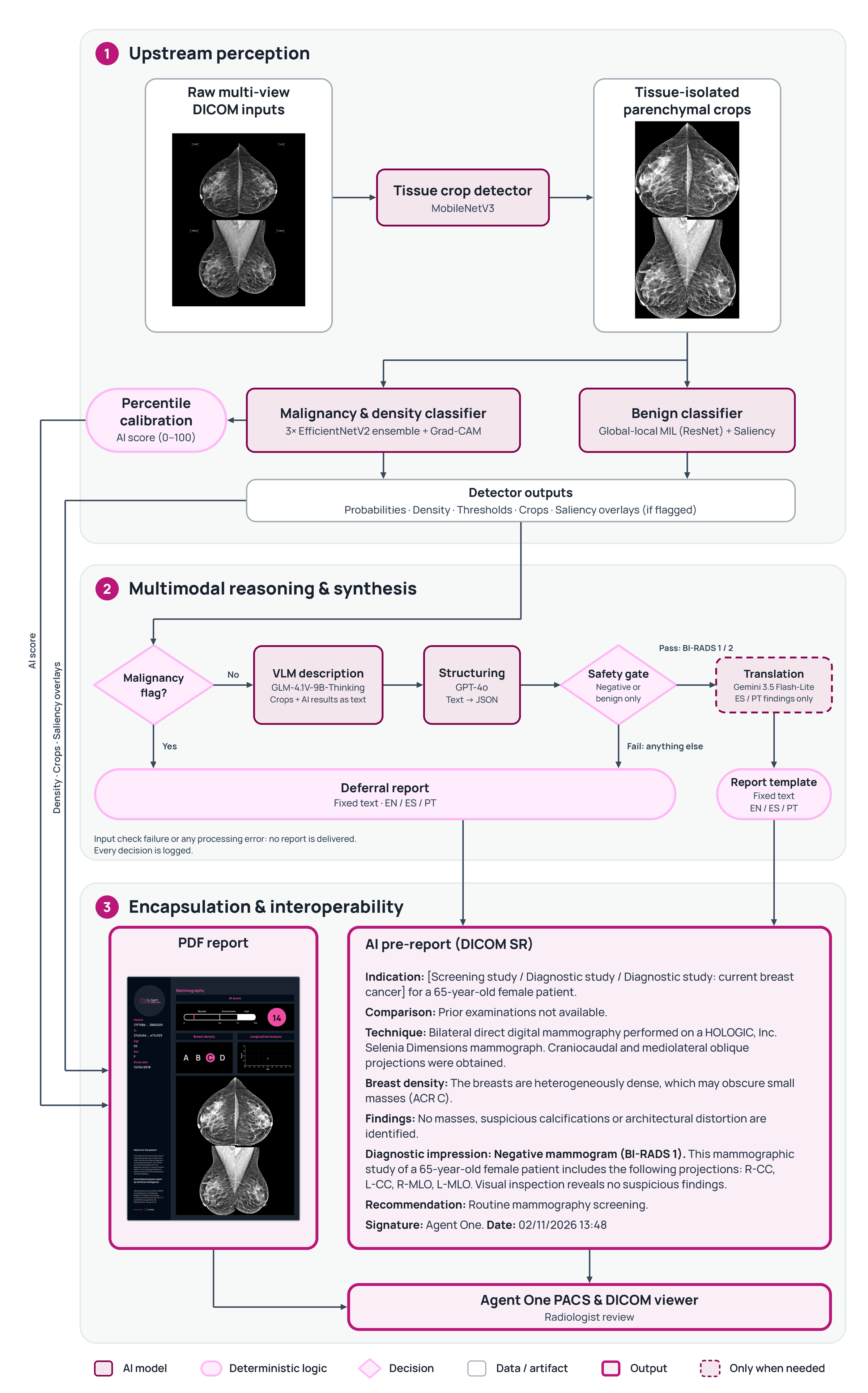}
\caption{Agent Mammo pipeline, from the raw multi-view DICOM inputs to the PDF report and the structured report, shown for one example study of a 65-year-old female subject.}
\label{fig:3_1_1}
\end{figure}

Screening mammography requires integrating spatial and morphologic features across two standard ipsilateral projections: the craniocaudal (CC) and mediolateral-oblique (MLO) views. To handle this multi-view complexity while maintaining clinical interpretability, Agent Mammo follows the decoupled perception-reasoning architecture described in Section~\ref{sec:2}. Feature extraction and spatial localization are performed by specialized upstream vision detectors, and a downstream reasoning stage then drafts a standardized report. Figure~\ref{fig:3_1_1} illustrates the full pipeline on a normal study in which no region was flagged, so no saliency overlays are drawn; Figure~\ref{fig:3_1_2} shows the overlays on a malignant case, and Figure~\ref{fig:3_1_4} shows the reports produced for a normal, a benign and a malignant case. The following subsections describe each component in detail.

\subsubsection*{Upstream Perception Modules}

The pipeline begins with an automated preprocessing module designed to eliminate non-tissue background, pectoral margins, and acquisition artifacts. The module uses a MobileNetV3 backbone~\cite{howard2019mobilenetv3} pretrained on ImageNet-1k~\cite{deng2009imagenet} to predict normalized x, y, width, and height pixel coordinates of the breast region~\cite{pan2025mammocrop}. It was trained and validated on a multi-institutional screening cohort of more than 50,000 mammography images and, on single-fold validation, achieved mean absolute errors (MAE) for the normalized coordinates of 0.003 (x), 0.003 (y), 0.005 (width), and 0.009 (height).

Following tissue isolation, the cropped views are routed to two perception models:

\begin{itemize}
\item
  \textbf{Benignancy classification.} Benign lesion detection is handled by a global-local multiple instance learning architecture~\cite{shen2021gmic}. This module uses a ResNet-based backbone~\cite{he2016resnet} to process both the global breast context and high-resolution local patches, capturing fine-grained structural alterations such as cysts or fibroadenomas. The network was optimized on a clinical screening cohort of approximately 230,000 exams (more than 1,000,000 individual images across 458,852 breasts) from female patients aged 16 to 99 years, excluding exams with breast implants or magnification views~\cite{wu2020nyu}. Studies were acquired on four mammography platforms: the Mammomat Inspiration and Mammomat Novation DR (Siemens), and the Lorad Selenia and Selenia Dimensions (Hologic). Within this cohort, 5,556 exams presented benign lesions confirmed by biopsy within 120 days of screening, 57\% of which were mammographically visible. Spatial labels were derived from retrospective expert radiologist segmentations. The classifier achieves an AUROC of 0.805 and generates high-resolution benign saliency maps, which the pipeline converts into dashed bounding circles.
\item
  \textbf{Malignancy classification and breast density assessment.} In parallel, an ensemble of three EfficientNetV2 convolutional neural networks (CNNs)~\cite{tan2021efficientnetv2} operates at distinct input resolutions, and predictions are averaged across both the individual networks and the available ipsilateral views~\cite{pan2025mammoscreen}. Initial weights were pretrained on the Curated Breast Imaging Subset of the Digital Database for Screening Mammography (CBIS-DDSM) using region-of-interest (ROI) bounding masks for benign and malignant masses and calcifications~\cite{lee2017cbisddsm}. The ensemble was then fine-tuned on a multi-institutional digital screening cohort of more than 19,000 examinations (patient ages 26 to 89 years)~\cite{trivedi2026rsna}. To ensure adequate representation of positive pathology, the dataset was enriched to a 4\% malignancy prevalence (approximately five times the standard population screening baseline), totaling 784 pathologically confirmed malignant exams. Exams with breast implants were not excluded, contributing approximately 1,470 individual projection views labeled with implant presence. The cohort includes scanners from major vendors, including Hologic (more than 7,700 studies), General Electric (more than 1,200 studies), and Fuji (more than 350 studies). Using an 80/10/10 train/validation/test split, the primary malignancy head achieved an AUROC of 0.945 on the 10\% internal holdout test set. Generalizability was then evaluated on the pooled external cohorts of Studies M-A to M-E (21,041 exams), acquired on Siemens (Mammomat Inspiration), Hologic (Selenia Dimensions), Lorad (Selenia), DRTECH (RSM 1824C), Planmed (Nuance) and Giotto (Class, Image 3DL) systems, yielding an overall AUROC of 0.800 (full results in Section~\ref{sec:4_1}).
\item
  The secondary head of the ensemble performs ordinal classification of ACR breast density (categories A through D). On the public VinDr-Mammo cohort (N = 4,999 exams), the density head agreed with the radiologists' ACR category in 83.0\% of exams (95\% CI 82.0 to 84.0) with a quadratic weighted Cohen's kappa (QWK) of 0.64 (0.62 to 0.66)~\cite{nguyen2023vindr}. Density results on the other cohorts are reported in Section~\ref{sec:4_1}. Every assignment was within one ACR category of the radiologists' category (4,999 of 4,999), so errors of two or more categories, such as calling category A as category D, did not occur.
\end{itemize}

Both heads support two operating modes, Triage and Second Reader. Agent Mammo is configured as a whole in one of these modes, which selects the corresponding decision threshold for each endpoint. Triage mode prioritizes sensitivity to minimize missed findings in worklist prioritization, whereas Second Reader trades sensitivity against specificity to support concurrent interpretation. The malignant balanced threshold was defined as the operating point maximizing Youden's J~\cite{youden1950} across the pooled 21,041 exams from Studies M-A to M-E (Section~\ref{sec:4_1}) (sensitivity 60.72\%, specificity 84.58\%), and the high-sensitivity threshold as the operating point achieving 90\% sensitivity across the same pooled cases (sensitivity 90.14\%, specificity 38.90\%). The performance of both modes is reported in Section~\ref{sec:4_1}.

\begin{figure}[!htbp]
\centering
\includegraphics[width=\linewidth,height=0.82\textheight,keepaspectratio]{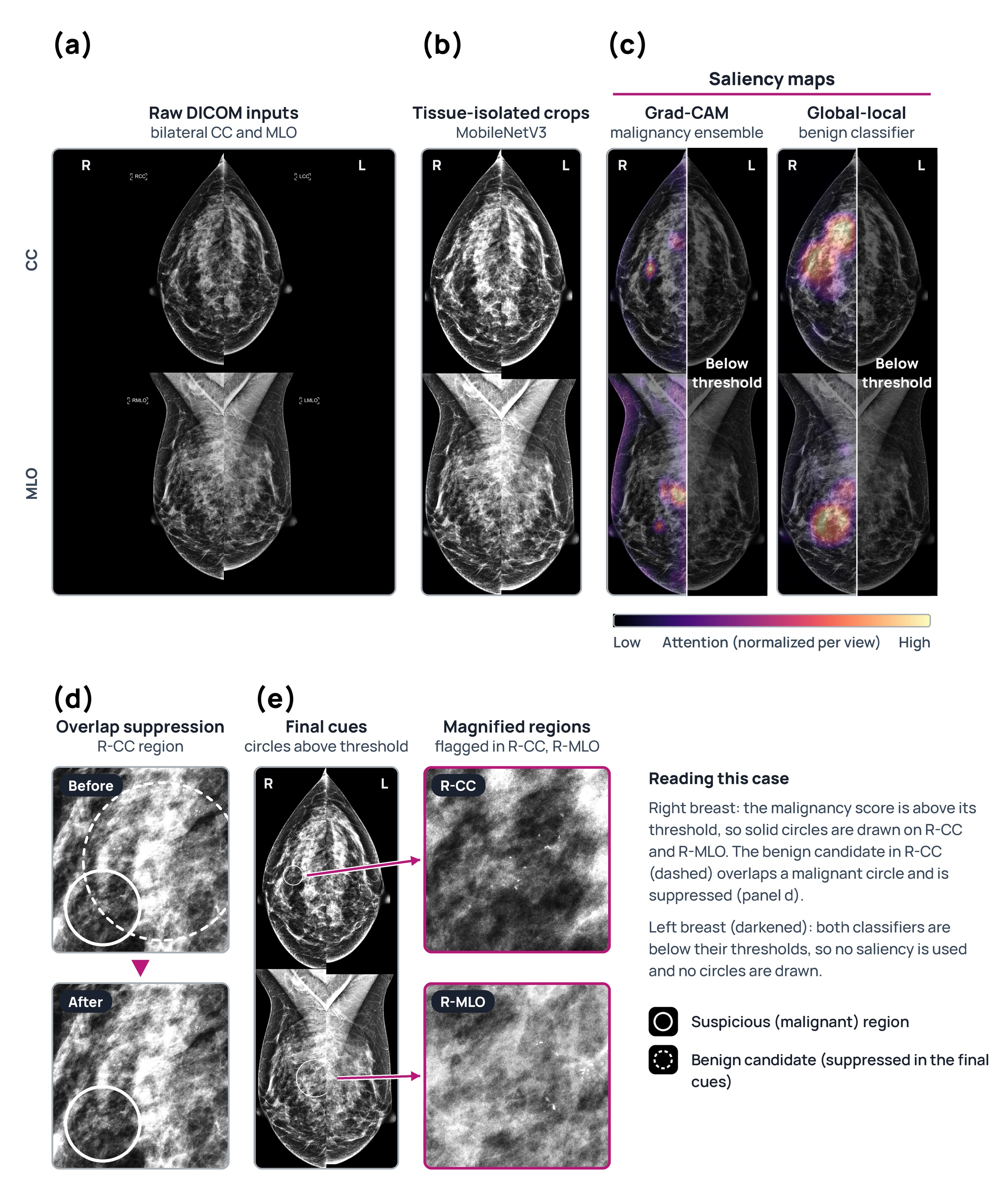}
\caption{Perception and saliency pipeline for a study with a suspicious right-breast finding. (A) Raw DICOM inputs across bilateral CC and MLO projections; (B) MobileNetV3 tissue isolation and background suppression; (C) saliency maps from Grad-CAM (malignancy ensemble) and the global-local benign classifier for the breast above threshold (the left breast, below threshold, is darkened); (D) overlap suppression: a benign candidate (dashed) that overlaps a malignant candidate (solid) is removed (R-CC region, before and after); (E) final visual cues overlaid on the crops (solid circles for suspicious malignant regions). Insets magnify the flagged regions in R-CC and R-MLO. The same study is shown in Figure~\ref{fig:3_1_4}.}
\label{fig:3_1_2}
\end{figure}

Beyond the risk scores, the malignancy head also provides spatial localization. Attention maps generated by the constituent CNNs are aggregated via Grad-CAM~\cite{selvaraju2017gradcam} to identify highly suspicious regions, and the benign classifier produces its own saliency map. These maps are thresholded and post-processed into solid bounding circles for suspicious malignant regions and dashed bounding circles for benign regions (drawn only for views whose benign score exceeds its threshold), and fused with the original input images. To avoid double-marking, a benign circle is suppressed when the area of its intersection with a malignant circle exceeds 40\% of the area of the smaller of the two circles. Figure~\ref{fig:3_1_2} illustrates these steps on a biopsy-proven case of ductal carcinoma in situ (DCIS) with grouped calcifications in the right breast, at the balanced operating point.

\subsubsection*{Percentile Calibration and Clinical Reporting Artifacts}

To translate the continuous ensemble probability into a calibrated 0--100 score, Agent Mammo applies a two-segment percentile calibration anchored at the configured operating threshold. The reference is a pooled, multi-center cohort of 21,041 mammography studies (639 malignant exams) from five datasets (Studies M-A to M-E, described in Section~\ref{sec:4_1}), acquired on full-field digital and retrofit digital radiography systems in Europe, Asia and Latin America. The patient-level raw score is the maximum of the left and right malignancy probabilities. A case at or below the operating threshold is placed at its empirical rank among the non-malignant reference studies that also score at or below the threshold and is mapped to 0--49. A case above the threshold is placed at its rank among the reference cancers that score above the threshold and is mapped to 50--100. A score of 50 therefore marks the operating threshold, and the score is a rank-based scale and not a probability. If a prior study of the same patient is supplied, the system computes the score delta ($\Delta\mathrm{Score}=\mathrm{Score}_t-\mathrm{Score}_{t-1}$) and labels the case ``Stable'' when ΔScore ≤ 0 and ``Increasing'' otherwise.

\subsubsection*{Perceptual Summary and PDF Report}

To provide immediate, at-a-glance triage before full narrative synthesis, the perceptual findings and calibration metrics are rendered into an encapsulated visual PDF report, which is stored in the PACS as a DICOM Encapsulated PDF and as Secondary Capture images. This visual summary aggregates the key upstream detector outputs:

\begin{itemize}
\item
  \textbf{Calibrated AI score and triage stratification.} The 0 to 100 percentile score.
\item
  \textbf{ACR breast density.} The predicted parenchymal density category (ACR A through D).
\item
  \textbf{Longitudinal trajectory analysis.} When prior mammographic studies are available, the system computes score deltas across time and plots a trajectory graph that classifies risk evolution as ``Stable'' or ``Increasing''.
\item
  \textbf{Annotated cropped views.} Tissue-isolated mammographic projections displaying localized saliency overlays: dashed circles for benign candidates and solid circles for suspicious malignant lesions.
\end{itemize}

\begin{figure}[!htbp]
\centering
\includegraphics[width=\linewidth,height=0.82\textheight,keepaspectratio]{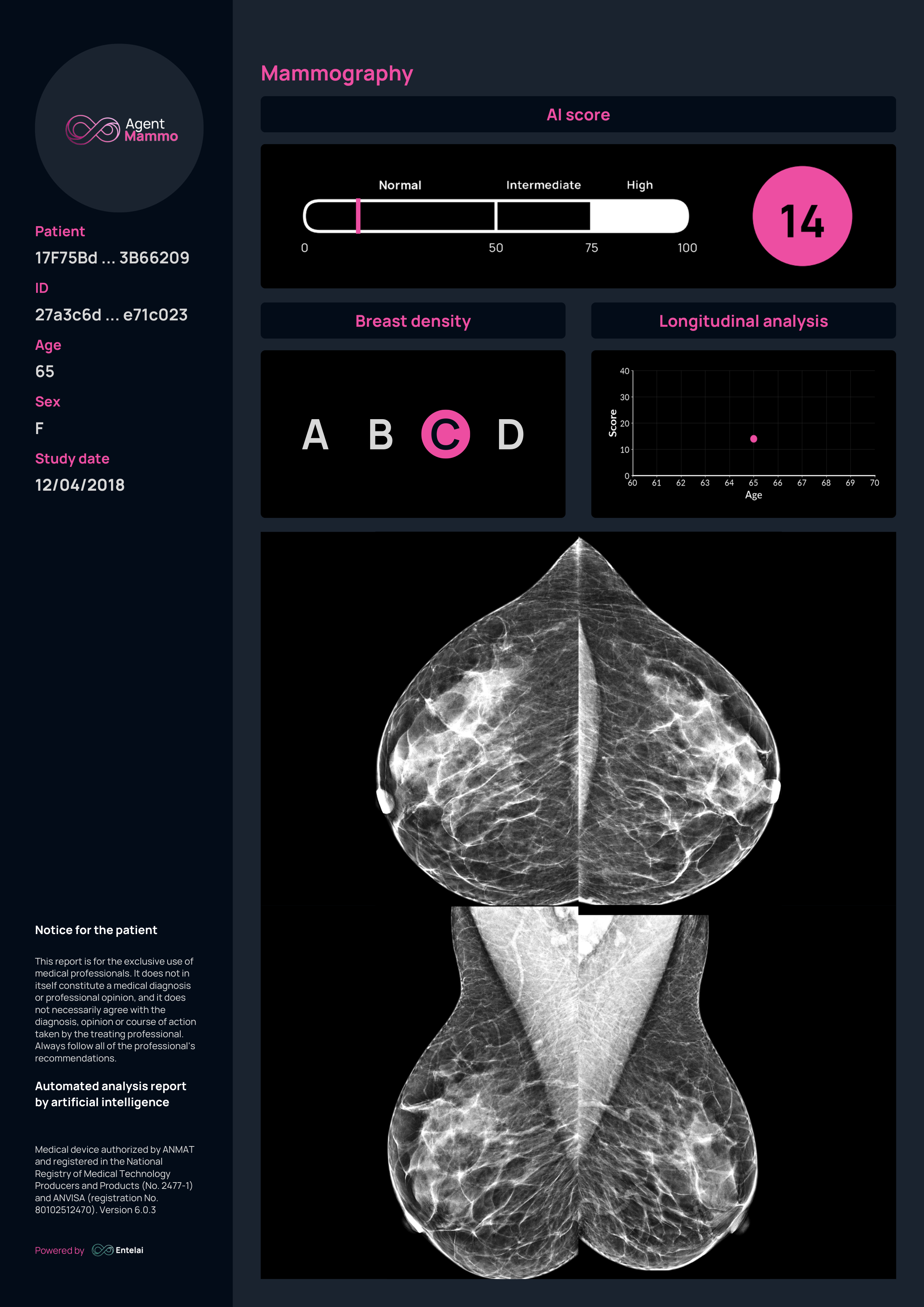}
\caption{Sample automated Agent One report for a 65-year-old female subject (ground-truth BI-RADS 1, ACR density C).}
\label{fig:3_1_3}
\end{figure}

\subsubsection*{Multimodal Reasoning}

Downstream report generation combines the GLM-4.1V-9B-Thinking vision-language model (VLM)~\cite{glmv2025} with deterministic safety rules. The design aims at the most useful report that can be delivered safely. Studies with no findings receive a complete negative report, and studies with only typically benign findings receive a report that describes them. Studies flagged by the malignancy classifier, and studies with any finding that the system cannot confidently classify as benign, receive a fixed deferral report, with no description of findings and no BI-RADS category, so that the radiologist interprets them. In this way, the system never describes a suspicious finding, whether real or produced by a model error.

The VLM receives the cropped multi-view mammograms, each labeled with its breast and projection, together with the upstream results as text: the malignancy and benign flags of each breast, the malignancy probability and the breast density category. The saliency overlays are kept for the radiologist in the PDF summary but are not shown to the VLM, a choice based on internal experiments in which the overlays led the model to over-call findings.

All models in the reporting stage use fixed decoding settings, so repeated runs on the same study are expected to produce the same report. Because the outputs of external language-model services are not guaranteed to be identical between calls, the BI-RADS category and the decision to deliver or defer a report are made only by the deterministic rules described below.

\textbf{Data protection}. The VLM is self-hosted on a Google Kubernetes Engine (GKE) cluster in an Entelai-controlled Google Cloud project, on g2-standard-24 nodes (NVIDIA L4 GPUs). No images are sent to external services: GPT-4o receives only the text of the VLM description, and Gemini only the text of accepted benign-finding descriptions, without patient identifiers.

\subsubsection*{BI-RADS Mammography Lexicon}

The VLM describes findings with the standardized terminology of the American College of Radiology (ACR) BI-RADS v2025 Manual~\cite{acr2025birads} (Table~\ref{tab:3_1_1}).

\begin{table}[htbp]
\centering
\footnotesize
\caption{ACR BI-RADS mammography lexicon used by the VLM}
\label{tab:3_1_1}
\begin{tabularx}{\linewidth}{>{\raggedright\arraybackslash\hsize=0.76\hsize}X>{\raggedright\arraybackslash\hsize=1.24\hsize}X}
\toprule
\textbf{Domain} & \textbf{Permitted descriptors} \\
\midrule
Masses: shape & Oval; round; irregular \\
Masses: margin & Circumscribed; obscured; indistinct; spiculated \\
Masses: density & Fat-containing; low; equal; high \\
Calcifications: typically benign & Skin; vascular; coarse; large rod-like; round; rim; dystrophic; layering; suture \\
Calcifications: suspicious morphology & Amorphous; coarse heterogeneous; fine pleomorphic; fine linear or fine-linear branching \\
Calcifications: distribution & Diffuse; regional; grouped; linear; segmental \\
Architectural distortion & Disruption of normal parenchymal architecture without a discrete mass \\
Asymmetry & Global asymmetry; asymmetry; focal asymmetry \\
Lymph nodes & Intramammary (normal or abnormal); axillary (normal or abnormal) \\
Skin lesions & Moles (nevi), keloids, epidermal inclusion cysts \\
Dilated ducts & Multiple or solitary \\
Associated features & Skin retraction; nipple retraction; skin thickening; trabecular thickening \\
Special cases & Implants; metallic clips or foreign bodies \\
Location of findings & Laterality; location in the breast; depth and/or distance from the nipple \\
\bottomrule
\end{tabularx}
\end{table}

\subsubsection*{Reasoning Guardrails}

The VLM prompt applies four constraints:

\begin{enumerate}
\def\labelenumi{\arabic{enumi}.}
\item
    Independent bilateral reading. Each breast is examined on both views, and a finding is reported for a breast only when it is seen in that breast. This counteracts the tendency of generative models to mirror findings across breasts.
\item
    Standardized description. Each finding is described with the BI-RADS lexicon (Table~\ref{tab:3_1_1}) and located by breast, quadrant or clock position, and depth.
\item
    No metric measurements. Projection mammography is subject to geometric magnification, and the VLM has no access to the pixel spacing of the images, so its size estimates would be unreliable. The model therefore reports the location of findings but not their dimensions.
\item
    Full BI-RADS scale. The model may assign any category from 0 to 6 and is asked to state plainly when a finding looks suspicious. Restricting it to the categories that can be delivered (1 and 2) would hide its uncertainty. Instead, any other category, or any suspicious description, is a signal that the safety gate uses to defer the study.
\end{enumerate}

\subsubsection*{Safety Gate}

Whether the VLM description can be used is decided by deterministic rules derived from the ACR BI-RADS v2025 Manual~\cite{acr2025birads} (Table~\ref{tab:3_1_2}). The rules are applied at two points: before the VLM, on the upstream malignancy flag, and after it, on the description. To apply them, an auxiliary language model (GPT-4o~\cite{openai2024gpt4o}) converts the VLM description into a structured list of findings, recording only what the description states. As a second safeguard, the VLM text itself is also checked for the assigned category and for suspicious terms, so that a finding lost in the conversion still leads to deferral. The BI-RADS category of the delivered report is assigned by these rules, never by a language model, and any output the rules cannot interpret leads to the deferral report.

\begin{table}[htbp]
\centering
\footnotesize
\caption{Safety gate: report delivered in each situation.}
\label{tab:3_1_2}
\begin{tabularx}{\linewidth}{>{\raggedright\arraybackslash\hsize=1.25\hsize}X>{\raggedright\arraybackslash\hsize=0.75\hsize}X}
\toprule
\textbf{Situation} & \textbf{Delivered Report} \\
\midrule
The malignancy classifier flags either breast & Deferral report (the VLM is not run) \\
The VLM assigns a category other than BI-RADS 1 or 2, or cannot assess the images & Deferral report \\
The description includes a suspicious feature, such as an irregular or spiculated mass, suspicious calcification morphology or distribution, or an abnormal lymph node & Deferral report \\
The description includes a finding that needs prior examinations, clinical history or additional views to be classified, such as an asymmetry, architectural distortion or skin changes & Deferral report \\
The benign classifier flags a breast, but the VLM describes no benign finding & Deferral report \\
No finding is described & BI-RADS 1 (negative) \\
Only typically benign findings are described, such as vascular, skin or coarse calcifications, scattered round calcifications in both breasts, a circumscribed fat-containing mass, an intact implant or a biopsy or surgical clip & BI-RADS 2 (benign) \\
\bottomrule
\end{tabularx}
\end{table}

\subsubsection*{Report Structure and Delivery}

The report follows the section order recommended by the BI-RADS Manual~\cite{acr2025birads} (Table~\ref{tab:3_1_3}). All of its text is fixed and pre-written in each supported language (English, Spanish and Portuguese), except the descriptions of accepted benign findings.

\begin{table}[htbp]
\centering
\footnotesize
\caption{Agent Mammo report sections.}
\label{tab:3_1_3}
\begin{tabularx}{\linewidth}{>{\raggedright\arraybackslash\hsize=0.55\hsize}X>{\raggedright\arraybackslash\hsize=1.45\hsize}X}
\toprule
\textbf{Section} & \textbf{Content} \\
\midrule
Indication & Study type, selected by the radiologist; patient age and sex \\
Comparison & States that prior examinations are not available \\
Technique & Laterality, mammography unit and projections, from the DICOM metadata \\
Breast density & ACR category from the upstream density classifier \\
Findings & BI-RADS 1: standard negative statement. BI-RADS 2: description of the benign findings. Deferral report: ``Not determinable.'' \\
Diagnostic impression & BI-RADS 1 or 2 with a standard summary of the study. Deferral report: no BI-RADS category; states that the study requires interpretation by a specialist physician \\
Recommendation & BI-RADS 1 or 2: routine mammography screening. Deferral report: review by a specialist physician \\
\bottomrule
\end{tabularx}
\end{table}

For non-English deployments, only the descriptions of accepted benign findings are translated, using Gemini 3.5 Flash-Lite~\cite{gemini2026flashlite} with a fixed glossary of local reporting terms. The report is serialized as a DICOM Structured Report (SR), attached to the original study and stored in the PACS. If any step fails, no report is delivered, and every decision is recorded in an audit log.

\begin{figure}[p]
\centering
\includegraphics[width=\linewidth,height=0.42\textheight,keepaspectratio]{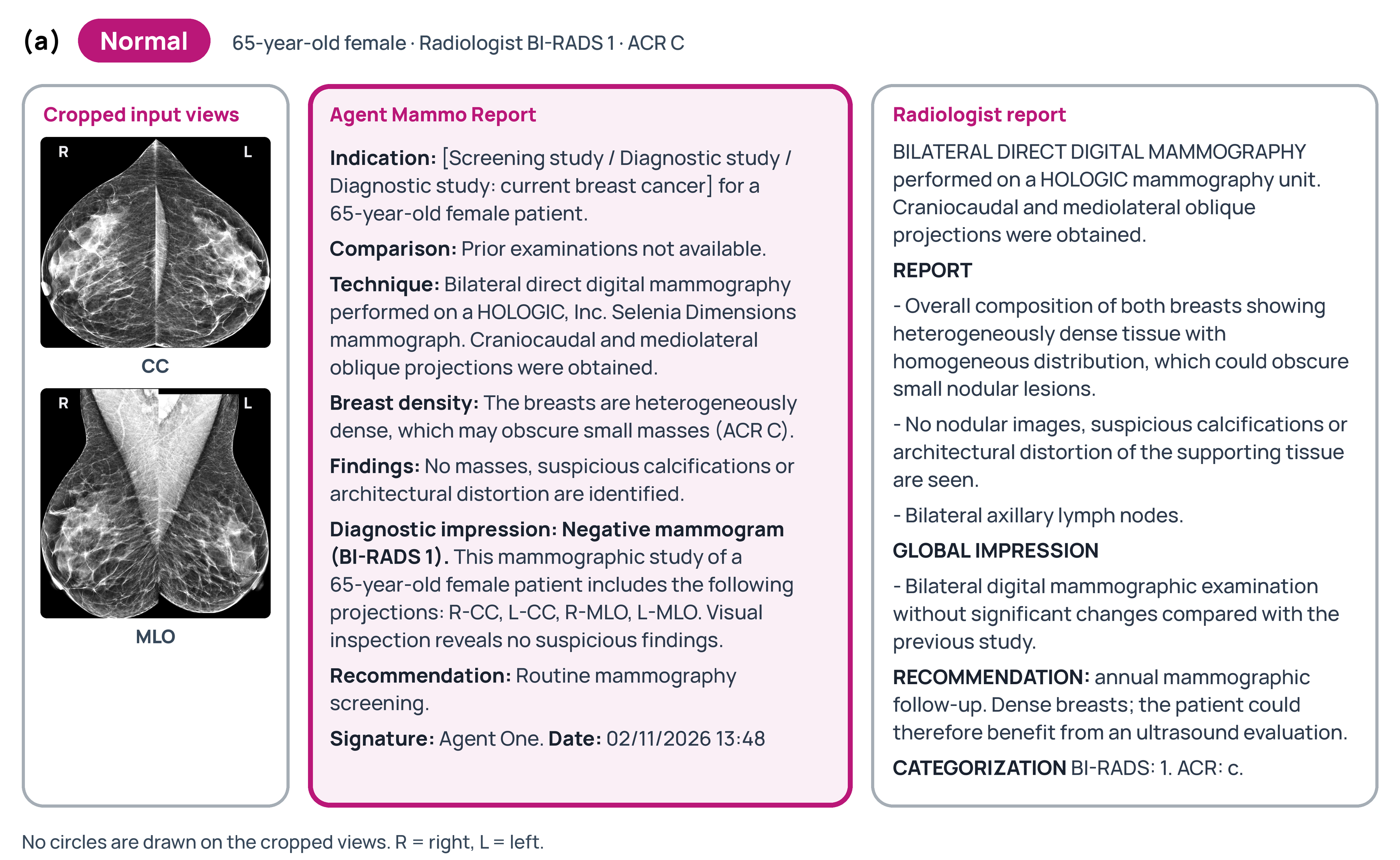}\\[6pt]
\includegraphics[width=\linewidth,height=0.42\textheight,keepaspectratio]{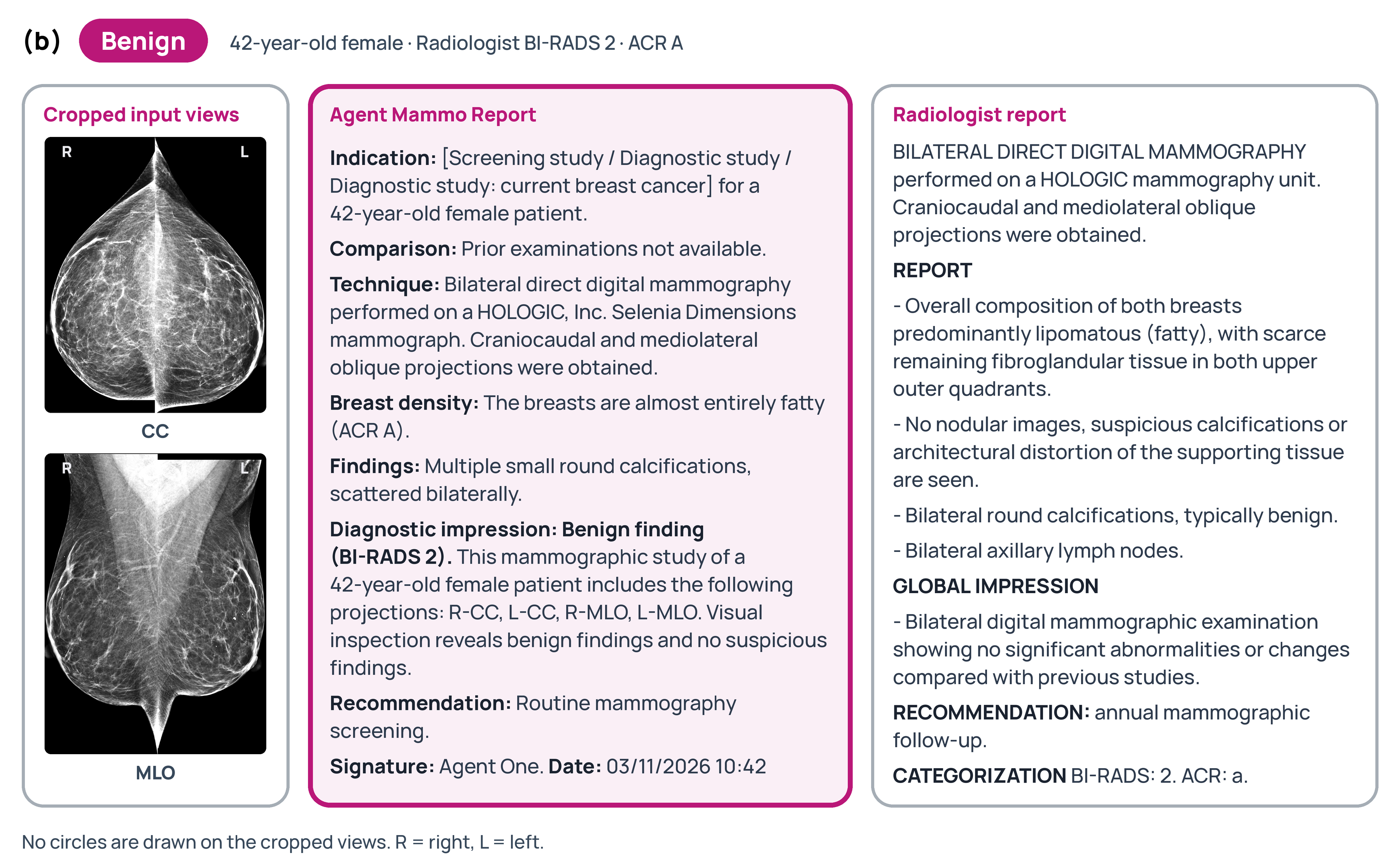}
\caption{End-to-end reporting on three representative screening cases from Study M-B (Section~\ref{sec:4_1_2}): a) normal, b) benign and c) malignant. For each case the figure shows the cropped input views (left; CC above MLO; R = right, L = left), the structured report issued by Agent Mammo (center) and the original radiologist report (right). The radiologist reports were written in Spanish and translated into English with Claude Sonnet 5.5 (Anthropic)~\cite{anthropic2026sonnet}. a) Normal case (radiologist BI-RADS 1, ACR C). b) Benign case with small round calcifications (radiologist BI-RADS 2, ACR A). c) Malignant case, biopsy-proven ductal carcinoma in situ (DCIS; radiologist BI-RADS 0, ACR C): the malignancy detector flags the right breast (solid circles), so a placeholder report for specialist review is issued without calling the vision-language model.}
\label{fig:3_1_4}
\end{figure}

\begin{figure}[p]
\ContinuedFloat
\centering
\includegraphics[width=\linewidth,height=0.42\textheight,keepaspectratio]{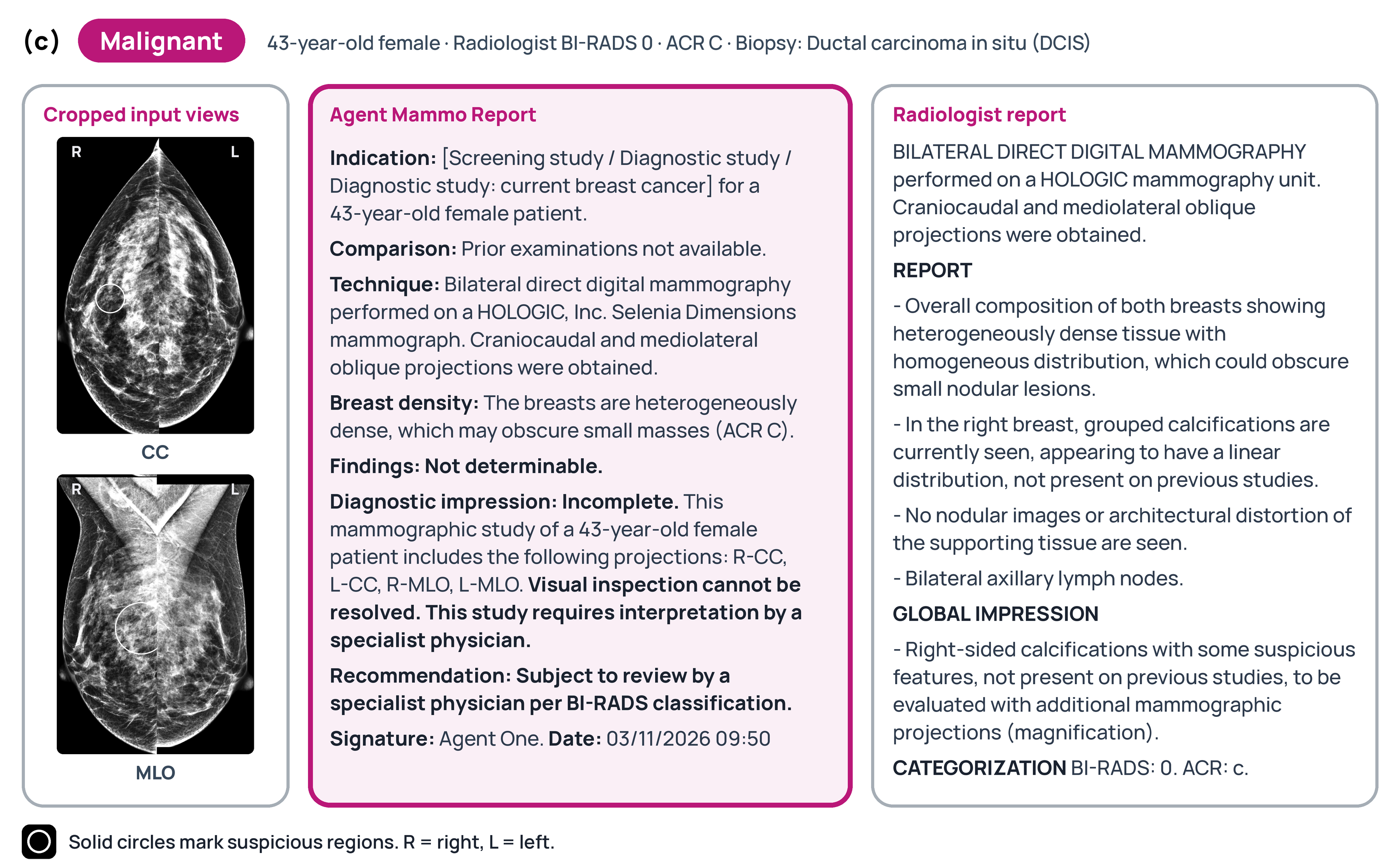}
\caption[]{(continued) End-to-end reporting: c) malignant case.}
\end{figure}
\afterpage{\clearpage}

\FloatBarrier
\subsection{Agent X-Ray}\label{sec:3_2}

Agent X-Ray is an automated deep learning support system designed to improve the predictive performance of entry-level physicians in the interpretation of posteroanterior (PA) and anteroposterior (AP) chest radiographs. By combining the rapid pattern recognition of machine learning with human clinical context, it facilitates faster and more accurate treatment pathways without requiring prohibitive clinical budgets. To ensure wide accessibility across hospital environments, the architecture is computationally efficient and evaluates radiograph instances on standard CPU hardware in less than a minute.

\subsubsection*{Upstream Perception}

The module uses an EfficientNet-B2 backbone~\cite{tan2019efficientnet} initialized with ImageNet pretraining~\cite{deng2009imagenet}, adapting an architecture originally developed for the CheXpert challenge~\cite{jfhealthcare2021chexpert}. To handle the high variance in radiographic acquisition, raw chest X-ray (CXR) images undergo an automated preprocessing sequence before feature extraction. Non-informative black borders are cropped by detecting rows and columns above a global minimum pixel value. Images then undergo histogram equalization for cross-device contrast normalization and a 3×3 Gaussian blur for noise reduction. Instances are converted to pseudo-RGB, resized so that the longest side is 260 pixels while preserving the aspect ratio, padded with the pixel mean (128.0) to a resolution of 260×260×3, and standardized via mean and standard deviation normalization.

The normalized 260×260 inputs are processed by the EfficientNet-B2 backbone to produce a 1,408-channel spatial feature map. The architecture integrates a Probabilistic Class Activation Map (PCAM) pooling mechanism~\cite{ye2020pcam}, which applies attention-weighted spatial aggregation through per-class 1×1 convolutional classifiers. This two-pass mechanism enables global image classification and provides fine-grained spatial localization of findings via visual heatmaps without requiring manual bounding-box annotations.

The training corpus aggregates three large-scale, multi-institutional public datasets and a curated internal cohort, which together provide predictive granularity across diverse clinical presentations:

\begin{itemize}
\item
  \textbf{PadChest.} A high-resolution dataset from San Juan Hospital (Spain) comprising more than 160,000 images from 67,000 patients (2009 to 2017). Approximately 27,593 instances were manually annotated by physicians across 193 possible labels, and the remainder were tagged via a neural network~\cite{bustos2020padchest}.
\item
  \textbf{CheXpert.} A dataset of 224,316 chest radiographs from 65,240 patients, automatically labeled by a natural language processing algorithm into 13 classes~\cite{irvin2019chexpert}.
\item
  \textbf{MIMIC-CXR.} A dataset of 377,110 CXR images associated with 227,827 imaging studies, labeled with the same automated tagger as CheXpert~\cite{johnson2019mimic}.
\item
  \textbf{Internal validation dataset.} A curated set of 99 clinical images independently reviewed and annotated by two expert radiologists to establish a consensus ground truth.
\end{itemize}

The perception engine operates as a two-stage cascade that uses soft-voting ensembles. All constituent models were optimized on an AWS g4dn.xlarge instance (16 GB NVIDIA T4 GPU) over 20 epochs using the AdamW optimizer~\cite{loshchilov2019adamw} (weight decay = 0.01) and a OneCycleLR scheduler~\cite{smith2019superconvergence} with a starting learning rate of 0.001. Training data were augmented via random affine transformations (scaling 0.95 to 1.05, rotation ±15°, translation ±5\%), and the models used binary cross-entropy loss with logits and batch-level positive class weighting. The two-stage chain prediction is structured as follows:

\begin{itemize}
\item
  \textbf{Binary triage classification.} This stage differentiates ``Normal'' (No Finding) studies from those requiring specialist review. Three separate EfficientNet-B2 checkpoints (batch size = 32) were trained on the physician-revised PadChest, CheXpert, and MIMIC-CXR datasets, and the best-performing epochs of each (epochs 14, 19, and 13, respectively) were selected for the ensemble.
\item
  \textbf{Multilabel pathology classification.} This stage predicts 14 specific radiological labels (Enlarged Cardiomediastinum, Cardiomegaly, Lung Opacity, Lung Lesion, Edema, Consolidation, Pneumonia, Atelectasis, Pneumothorax, Pleural Effusion, Pleural Other, Fracture, and Support Devices, in addition to No Finding). Two separate EfficientNet-B2 checkpoints (batch size = 64) were trained on CheXpert and MIMIC-CXR data, and epochs 13 and 16 were selected for the final ensemble.
\end{itemize}

To generate the final diagnostic output, the system merges the binary and multilabel ensembles. The binary ensemble output is averaged with the inverse probability (1 − output) of the ``No Finding'' label of the multilabel ensemble. This combined ``Finding'' score acts as a primary pre-filter and is evaluated against a threshold calibrated for high sensitivity. The remaining pathologies are evaluated only if this pre-filter threshold is exceeded.

Model generalization was evaluated on the consensus internal validation dataset of 99 images, where the combined binary and multilabel cascade achieved an AUROC of 0.942 for the binary task of detecting any abnormality. The multilabel ensemble was evaluated on the external CheXpert test set, achieving an average AUROC of 0.810. The discriminative performance across all tracked pathologies is provided in Table~\ref{tab:3_2_1}.

\begin{table}[htbp]
\centering
\footnotesize
\caption{Multilabel ensemble performance (AUROC) on the external CheXpert test set.}
\label{tab:3_2_1}
\begin{tabularx}{\linewidth}{>{\raggedright\arraybackslash\hsize=1.48\hsize}X>{\raggedright\arraybackslash\hsize=0.52\hsize}X}
\toprule
\textbf{Pathology / target label} & \textbf{AUROC} \\
\midrule
No Finding (Normal) & 0.875 \\
Pleural Effusion & 0.900 \\
Cardiomegaly & 0.880 \\
Pneumothorax & 0.860 \\
Support Devices & 0.860 \\
Edema & 0.850 \\
Pleural Other & 0.820 \\
Pneumonia & 0.820 \\
Lung Lesion & 0.800 \\
Fracture & 0.780 \\
Consolidation & 0.770 \\
Lung Opacity & 0.760 \\
Atelectasis & 0.700 \\
Enlarged Cardiomediastinum & 0.650 \\
Average across all labels & 0.810 \\
\bottomrule
\end{tabularx}
\end{table}

\subsubsection*{COVID-19 Dedicated Pipeline}

In parallel to the main cascade, Agent X-Ray incorporates a dedicated, independent diagnostic endpoint for acute viral pneumonia screening. This endpoint bypasses the primary 14-class cascade and classifies frontal radiographs directly into three categories: COVID-19 pneumonia, non-COVID-19 pneumonia, and normal or other non-pneumonia findings~\cite{dorr2020covid}.

The underlying architecture is a DenseNet-121 backbone~\cite{huang2017densenet}. The model leverages transfer learning from a feature extractor initially trained on more than 200,000 radiographs from the CheXpert corpus across common thoracic abnormalities (for example, pneumonia, cardiomegaly, consolidation, and pleural effusion). To specialize the network for viral triage, the original terminal linear layer was replaced with a three-unit fully connected classification head preceded by dropout. All feature extraction layers in the dense blocks were frozen, leaving only the final dense block and the new output head unfrozen during transfer learning. The network was optimized over 20 epochs using binary cross-entropy loss with sigmoid activation on a curated multi-database cohort of 302 adult chest radiographs (102 RT-PCR confirmed COVID-19 cases, 100 non-COVID-19 pneumonia cases, and 100 normal or other non-pneumonia radiographs) sourced from nine clinical archives~\cite{dorr2020covid}.

During inference, rather than using an uncalibrated softmax layer, which was observed during development to induce positive prediction bias in small-sample regimes, the model converts the multi-label sigmoid outputs into a discrete three-class classification via an argmax over the raw class scores: \begin{equation}
\hat{y}=\operatorname*{arg\,max}_{c\in\{1,2,3\}}\sigma(z_c).
\end{equation}

The model achieved an AUROC of 0.96 ± 0.02 in 5-fold cross-validation and 0.83 on an independent external test set, with a sensitivity of 80\% and a specificity of 80\% for COVID-19. Spatial interpretability for this endpoint is provided via class activation maps generated by taking the mean across channel dimensions of the final average pooling layer, which project heatmaps that emphasize peripheral and basilar lung zones~\cite{dorr2020covid}. The multi-reader observer study and reader performance metrics for this module are presented in Section~\ref{sec:4_2}.

\subsubsection*{Spatial Explainability via PCAM Heatmaps}

To mitigate the opaque nature of deep neural networks and provide clinicians with transparent diagnostic evidence, Agent X-Ray provides inherent spatial explainability through its PCAM pooling mechanism. Rather than outputting only a global probability score, the PCAM architecture projects the spatial attention of the model directly onto the anatomical structures of the chest.

Specifically, the intermediate spatial logit maps generated for each of the 14 pathology classes are passed through a sigmoid activation to yield probability maps. To translate these arrays into clinically interpretable visual artifacts, the maps are upsampled to the original radiographic resolution and smoothed with a configurable Gaussian blur kernel. For visual clarity, the maps are thresholded to eliminate low-confidence background noise, power-scaled, and overlaid onto the original image using a semi-transparent colormap. In the resulting overlays, areas rendered in dark red represent the regions of highest network activation, indicating the anatomical features that drive the predictions.

\subsubsection*{Perceptual Summary and PDF Report}

To provide immediate, at-a-glance triage prior to deeper clinical review, the deterministic textual findings and spatial heatmaps are rendered into an encapsulated visual PDF report, which is stored in the PACS as a DICOM Encapsulated PDF and as Secondary Capture images. This visual summary aggregates the key upstream detector outputs into a structured format:

\begin{itemize}
\item
  \textbf{Pathology confidence scores and triage status.} The report features a tabular checklist aligned with the 14-class pathology taxonomy. The overall binary triage prediction is stated at the top of the table (``Yes'' if any radiological finding is flagged for specialist review). For individual conditions (such as pneumothorax, atelectasis, or cardiomegaly), the system displays the respective model probability only when a pathology crosses the positive detection threshold. If a condition is not detected, its field is marked with a negative indicator (a dash).
\item
  \textbf{Probabilistic activation heatmaps (areas of interest).} The lower section of the report embeds the original PA or AP projection alongside the corresponding PCAM heatmap overlays, which highlight the anatomical regions contributing to the positively flagged pathologies and provide visual interpretability for the algorithmic decisions.
\end{itemize}

\begin{figure}[!htbp]
\centering
\includegraphics[width=\linewidth,height=0.82\textheight,keepaspectratio]{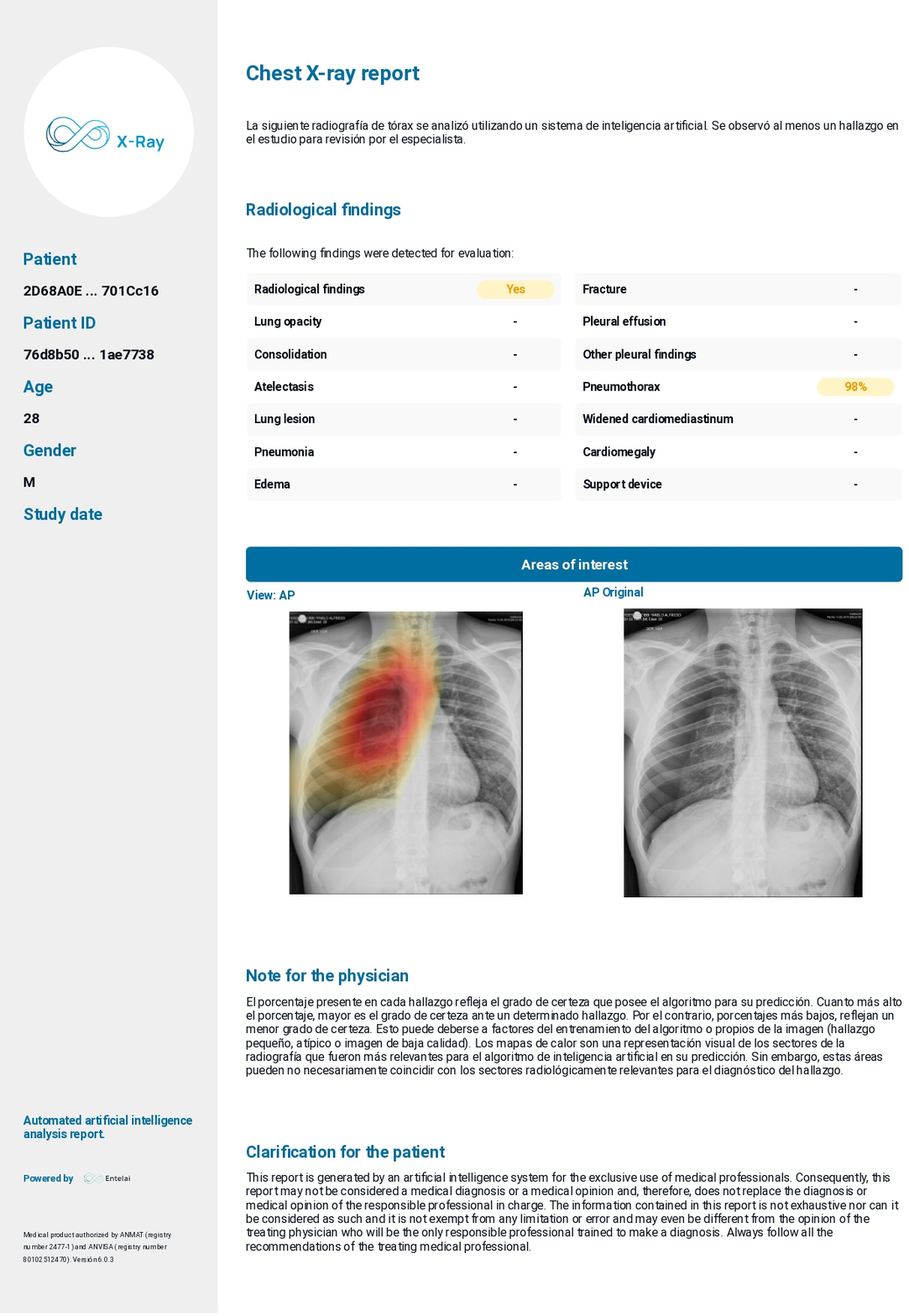}
\caption{Sample automated Agent One report for a 28-year-old male patient presenting with pneumothorax.}
\label{fig:3_2_1}
\end{figure}

\subsubsection*{Structured Reporting Synthesis}

Agent X-Ray employs a deterministic, template-based narrative architecture. The outputs of the two-stage model cascade are mapped via predetermined logic into standardized radiological prose. By systematically evaluating each of the 14 targets, the system assembles a complete report whose text is generated from fixed templates, without generative language models, and which is stored in the PACS as a DICOM Structured Report (SR).

\begin{figure}[!htbp]
\centering
\includegraphics[width=\linewidth,height=0.82\textheight,keepaspectratio]{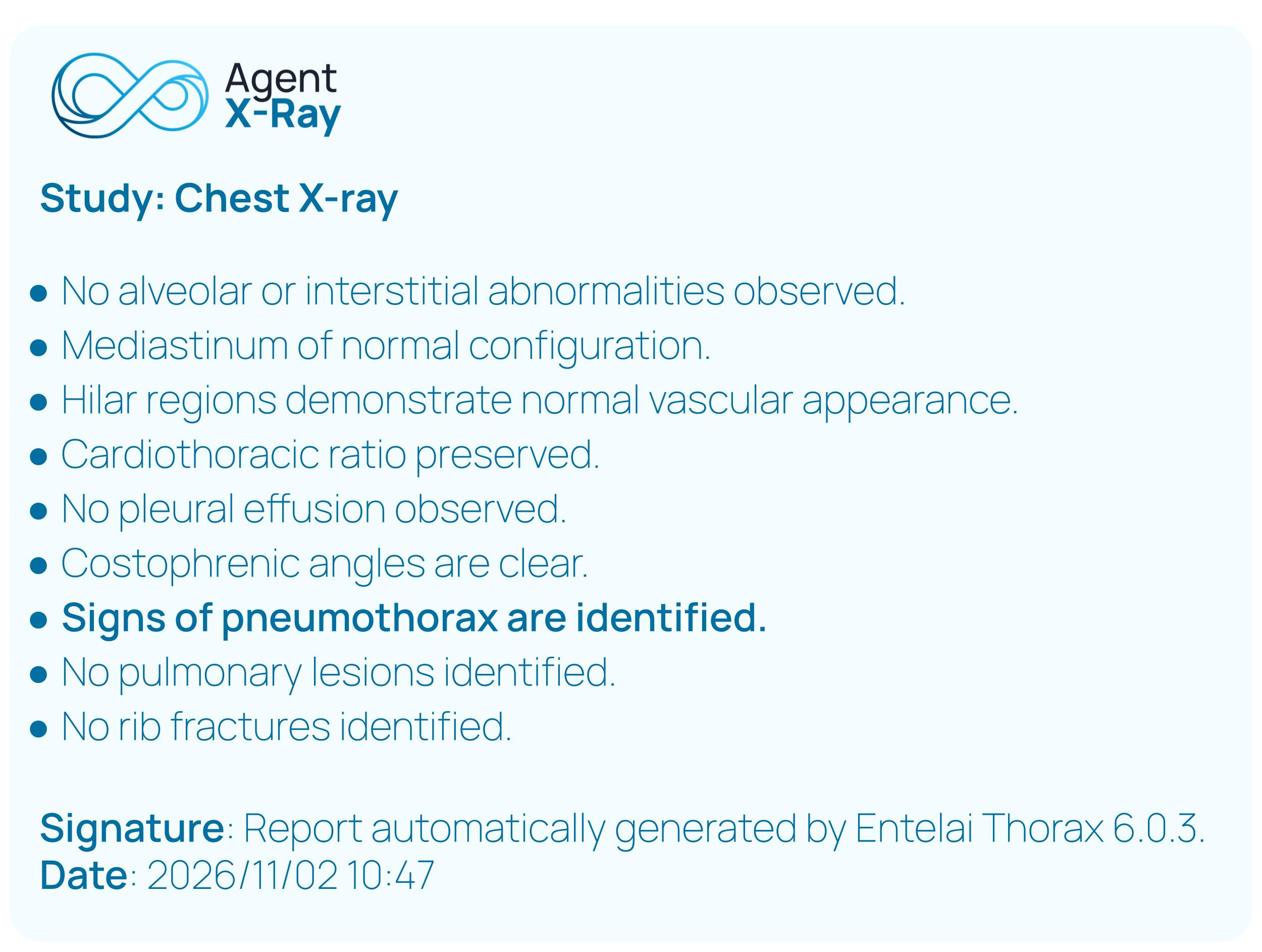}
\caption{Sample automated Agent One structured report for a 28-year-old male patient presenting with pneumothorax.}
\label{fig:3_2_2}
\end{figure}

\FloatBarrier
\subsection{Agent Neuro}\label{sec:3_3}

Agent Neuro is an automated deep learning pipeline that provides quantitative neuroimaging analysis for the management of neurological diseases accompanied by focal or generalized atrophy and demyelinating lesions. The system performs the successive extraction of the brain, hyperintense lesions, tissues, and specific brain areas from volumetric 3D T1-weighted and 3D FLAIR magnetic resonance sequences. This capability supports several clinical pathways. For neurodegenerative conditions such as Alzheimer's disease and other dementias, the pipeline facilitates the early identification of generalized volume loss and of focal atrophy patterns that suggest specific differential diagnoses. In epilepsy management, particularly temporal lobe epilepsy, it supports the detection of focal atrophy, especially at the hippocampal level. For multiple sclerosis (MS) and other demyelinating diseases, the pipeline quantifies total lesion volume, which provides a more precise metric of disease impact than traditional lesion counting, alongside cerebral atrophy, a recognized predictor of disability progression and a key variable for evaluating and modifying therapeutic strategies. To ensure clinical accessibility and integration into routine workflows, inference is efficient: whole-brain segmentations are generated in approximately 5 ± 0.5 min and lesion segmentations in 2.3 ± 0.08 min, compared with the multi-hour processing times of traditional normative software pipelines~\cite{chaves2021brain,chaves2024lesion}.

\subsubsection*{Upstream Perception}

The perception engine operates via two independent CNN pipelines, one for structural tissue parcellation and one for pathological lesion delineation. To handle the high variance in MRI acquisitions across multi-vendor scanners, raw volumetric inputs undergo a standardized preprocessing sequence. It begins with B1-field radiofrequency inhomogeneity correction using the Advanced Normalization Tools (ANTs) N4BiasFieldCorrection routine~\cite{tustison2010n4}. Images are then normalized to zero mean and unit standard deviation and resampled to an isotropic 1×1×1 mm³ voxel resolution~\cite{chaves2021brain,chaves2024atrophy}.

Following standardization, the volumetric data are routed to specialized perception models according to the clinical indication. The tool has two versions: the default version used for cognitive and epilepsy assessments (Volumetry Protocol) and a demyelinating version used for MS subjects (Demyelinating Protocol), which takes both 3D T1 and 3D FLAIR sequences as inputs because it computes MS lesion segmentation and filling before tissue volume estimation~\cite{chaves2024lesion}.

\begin{itemize}
\item
  \textbf{Volumetry Protocol.} The tissue parcellation engine uses a 20-layer 3D CNN with residual connections, implemented in NiftyNet~\cite{gibson2018niftynet}, a deep learning framework for medical imaging. This type of architecture is well suited for the 3D parcellation of MRI images into a large number of classes (more than 100)~\cite{li2017compactness}. The network performs sequential brain extraction and multi-class 3D parcellation into distinct cortical and subcortical structures. The model was optimized using the Adam algorithm~\cite{kingma2015adam} with L2 regularization and trained on a corpus of more than 1,500 expertly inspected and manually corrected FreeSurfer multi-structure parcellations. During training, data augmentation was applied via 3D spatial scaling, rotations, flips, and synthetic quadratic bias field perturbations~\cite{chaves2021brain,chaves2024atrophy}.
\item
  \textbf{Demyelinating Protocol.} The demyelinating lesion segmentation module employs a 2.5D fully convolutional densely connected network adapted from the Tiramisu architecture~\cite{jegou2017tiramisu}, following the strategy of Zhang et al.~\cite{zhang2019tiramisu25d} for MS lesion quantification. In this protocol, 3D FLAIR volumes are rigidly co-registered to the native T1 space using translation and rotation operations only, which preserves parenchymal geometry without non-linear distortion. Implemented in PyTorch, the model processes 2.5D stacked inputs (three contiguous multi-channel slices) independently across the axial, sagittal, and coronal planes, balancing 3D spatial context and memory efficiency. The network consists of an initial 2D convolutional layer, followed by five dense blocks separated by transition-down modules, a central bottleneck, and five corresponding transition-up blocks linked via dense skip connections. This module was trained on a multi-center cohort of 275 patients with MS (80\% training, 10\% validation, 10\% test), using standard grid-search algorithms for hyperparameter tuning. Prior to final tissue volumetry, segmented hyperintense lesions are automatically inpainted with normal-appearing white matter (NAWM) intensities on the T1 sequence to prevent tissue misclassification~\cite{chaves2024lesion}.
\end{itemize}

Model generalization and benchmarking were established on independent internal holdout sets by comparing both perception modules against established clinical gold standards and widely used neuroimaging software.

For tissue parcellation, Agent Neuro was benchmarked against FreeSurfer (clinical gold standard)~\cite{fischl2002freesurfer}, the Computational Anatomy Toolbox 12 (CAT12)~\cite{gaser2024cat}, and the FMRIB Software Library (FSL)~\cite{jenkinson2012fsl}. Whole-brain volume estimation showed an intraclass correlation coefficient (ICC) of 0.96 (95\% CI 0.94 to 0.97) against FreeSurfer, which was higher than the ICC of both legacy tools~\cite{chaves2021brain}. Voxel-level spatial agreement against FreeSurfer was also evaluated, and the model approximated manual expert segmentations on key neurodegenerative biomarkers, with a mean Dice coefficient of 0.80 for the right thalamus and 0.71 for the right hippocampus.

The demyelinating lesion segmentation module was evaluated against expert manual segmentations and alternative algorithms, including nicMSlesions~\cite{valverde2019oneshot}, the Lesion Prediction Algorithm (LPA)~\cite{schmidt2017lpa}, and the Lesion Growth Algorithm (LGA)~\cite{schmidt2012lga}. On the internal real-world cohort, Agent Neuro achieved a median Dice coefficient of 0.73 (IQR 0.65 to 0.76), which was significantly higher than that of the alternative methods~\cite{chaves2024lesion}. Detailed spatial agreement, volumetric correlation, and hardware robustness results across all datasets are reported in Section~\ref{sec:4_3}.

\subsubsection*{Perceptual Summary and PDF Report}

To provide immediate, at-a-glance triage prior to deeper clinical review, the statistical analytics and spatial segmentation masks are rendered into an encapsulated visual PDF report (Figures 3.3.1 and 3.3.2). This visual summary is stored in the PACS as a DICOM Encapsulated PDF and as Secondary Capture images, where it is available alongside the original native sequences.

\begin{figure}[!htbp]
\centering
\includegraphics[width=\linewidth,height=0.82\textheight,keepaspectratio]{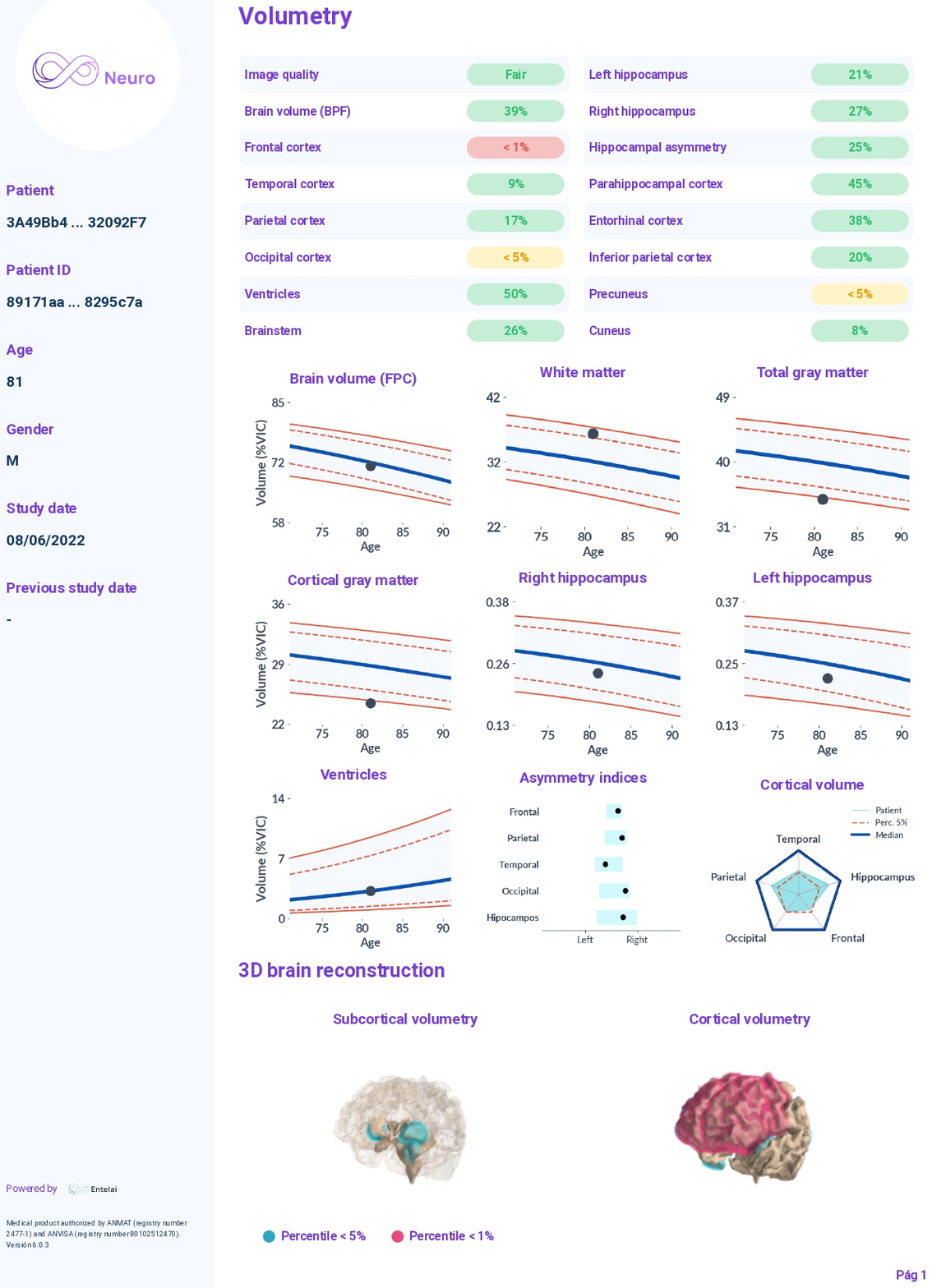}
\caption{Sample automated Agent One report for an 81-year-old male subject using the Volumetry Protocol.}
\label{fig:3_3_1}
\end{figure}

\begin{figure}[!htbp]
\centering
\includegraphics[width=\linewidth,height=0.82\textheight,keepaspectratio]{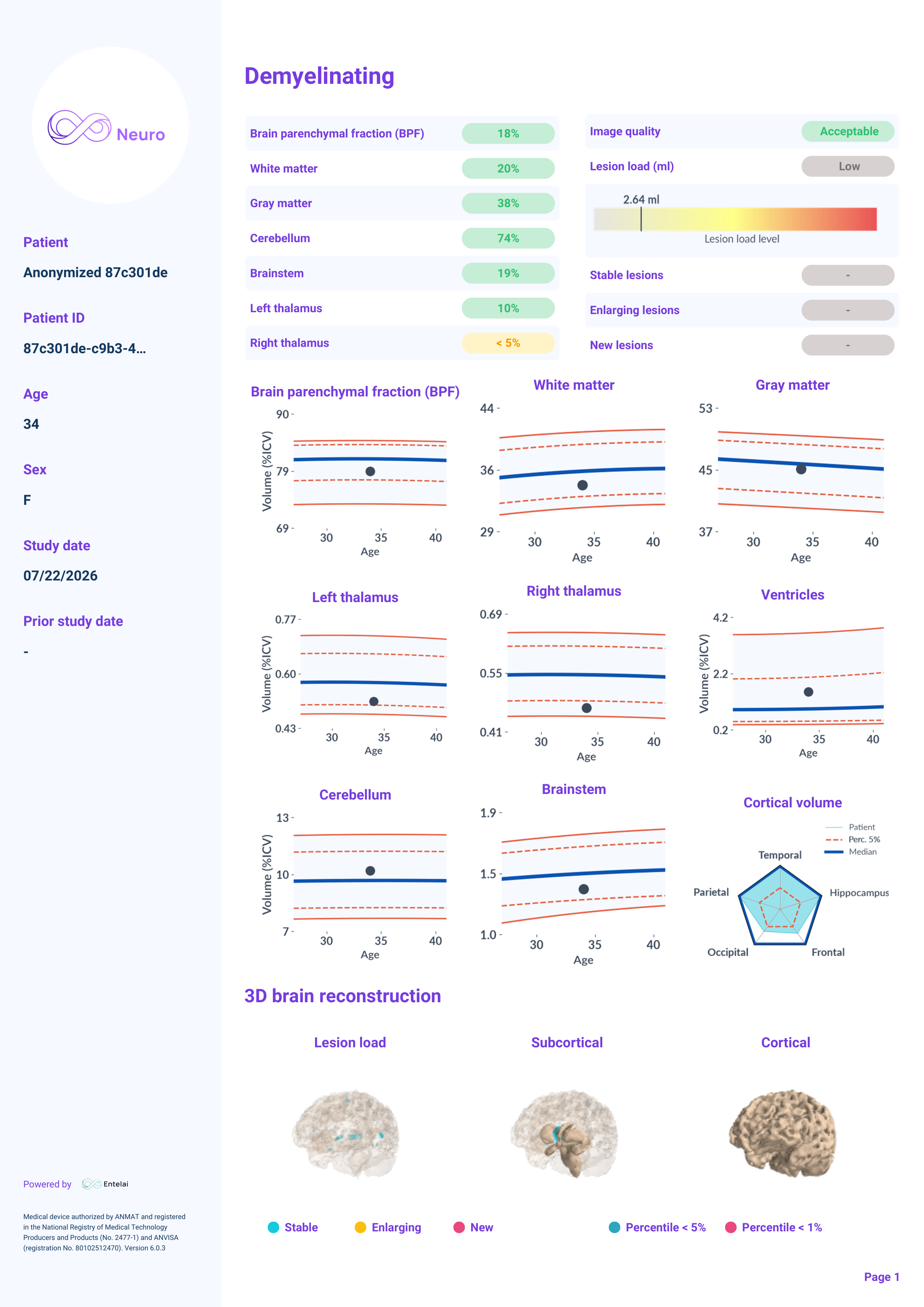}
\caption{Sample automated Agent One report for a 34-year-old female subject using the Demyelinating Protocol.}
\label{fig:3_3_2}
\end{figure}

\begin{figure}[!htbp]
\centering
\includegraphics[width=\linewidth,height=0.82\textheight,keepaspectratio]{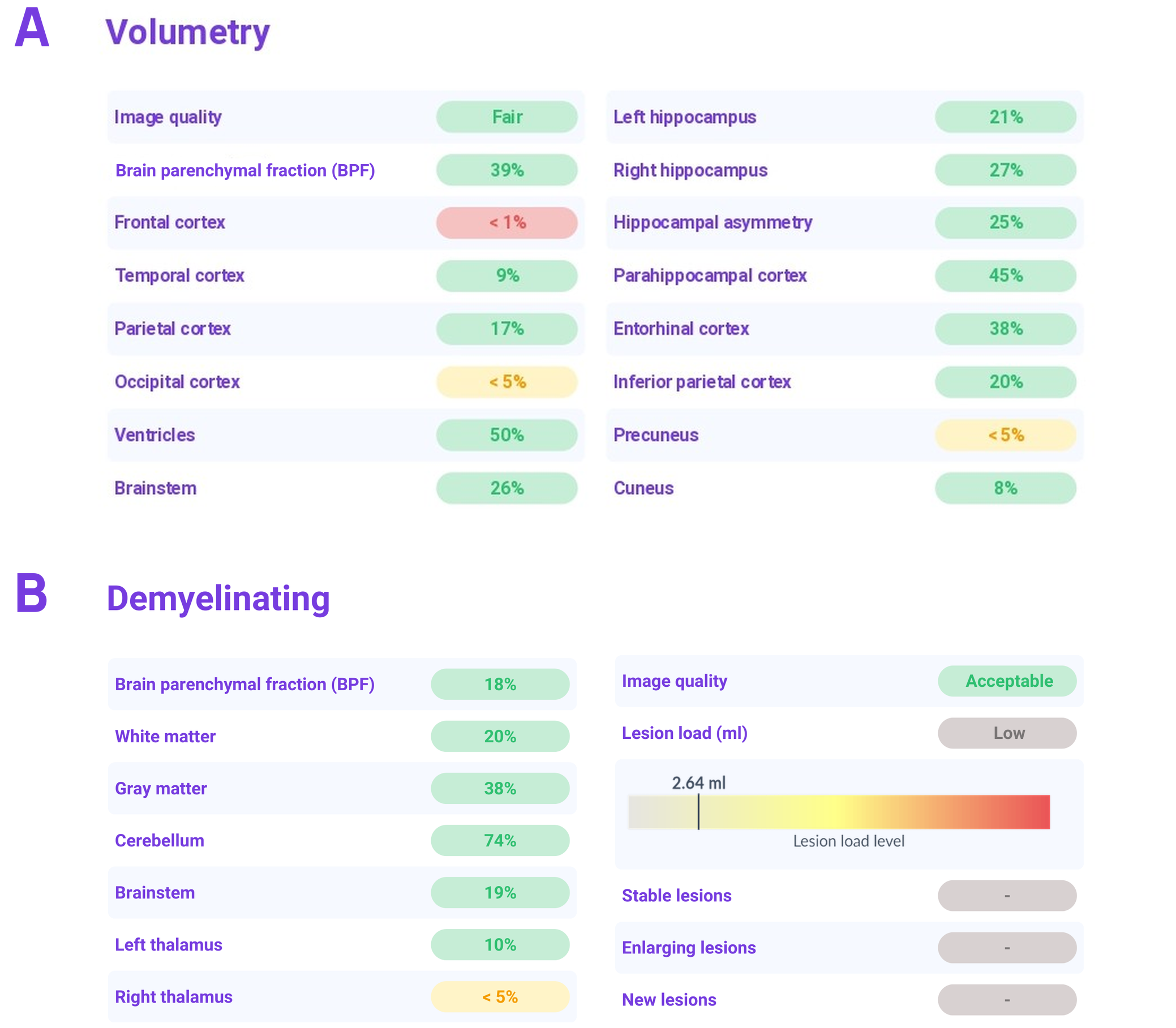}
\caption{Sample token blocks created by the Agent One report for (A) an 81-year-old male subject using the Volumetry Protocol and (B) a 34-year-old female subject using the Demyelinating Protocol.}
\label{fig:3_3_3}
\end{figure}

The diagnostic report is organized into analytical regions that support a rapid hierarchical evaluation, from high-level global metrics to localized morphometric data. It synthesizes the upstream detector outputs into the following components:

\begin{itemize}
\item
  \textbf{Quantitative token block (rapid triage segment).} The uppermost section highlights global metrics using color-coded token indicators that flag out-of-range values. The displayed metrics depend on the selected clinical protocol. For the Volumetry Protocol, tokens evaluate image quality, Brain Parenchymal Fraction (BPF, a global index of cerebral atrophy), and structural percentiles including the lobar cortices (frontal, temporal, parietal, occipital), ventricles, brainstem, bilateral hippocampi, hippocampal asymmetry, parahippocampal cortex, entorhinal cortex, inferior parietal cortex, precuneus, and cuneus. For the Demyelinating Protocol, tokens evaluate image quality, BPF, white matter, gray matter, cerebellum, brainstem, and bilateral thalami, and this block also quantifies the total hyperintense lesion load (in mL). For longitudinal studies, a dedicated dynamic assessment section categorizes lesion evolution into counts of stable, enlarging, and newly appearing lesions (Figure~\ref{fig:3_3_3}).
\end{itemize}

\begin{figure}[!htbp]
\centering
\includegraphics[width=\linewidth,height=0.82\textheight,keepaspectratio]{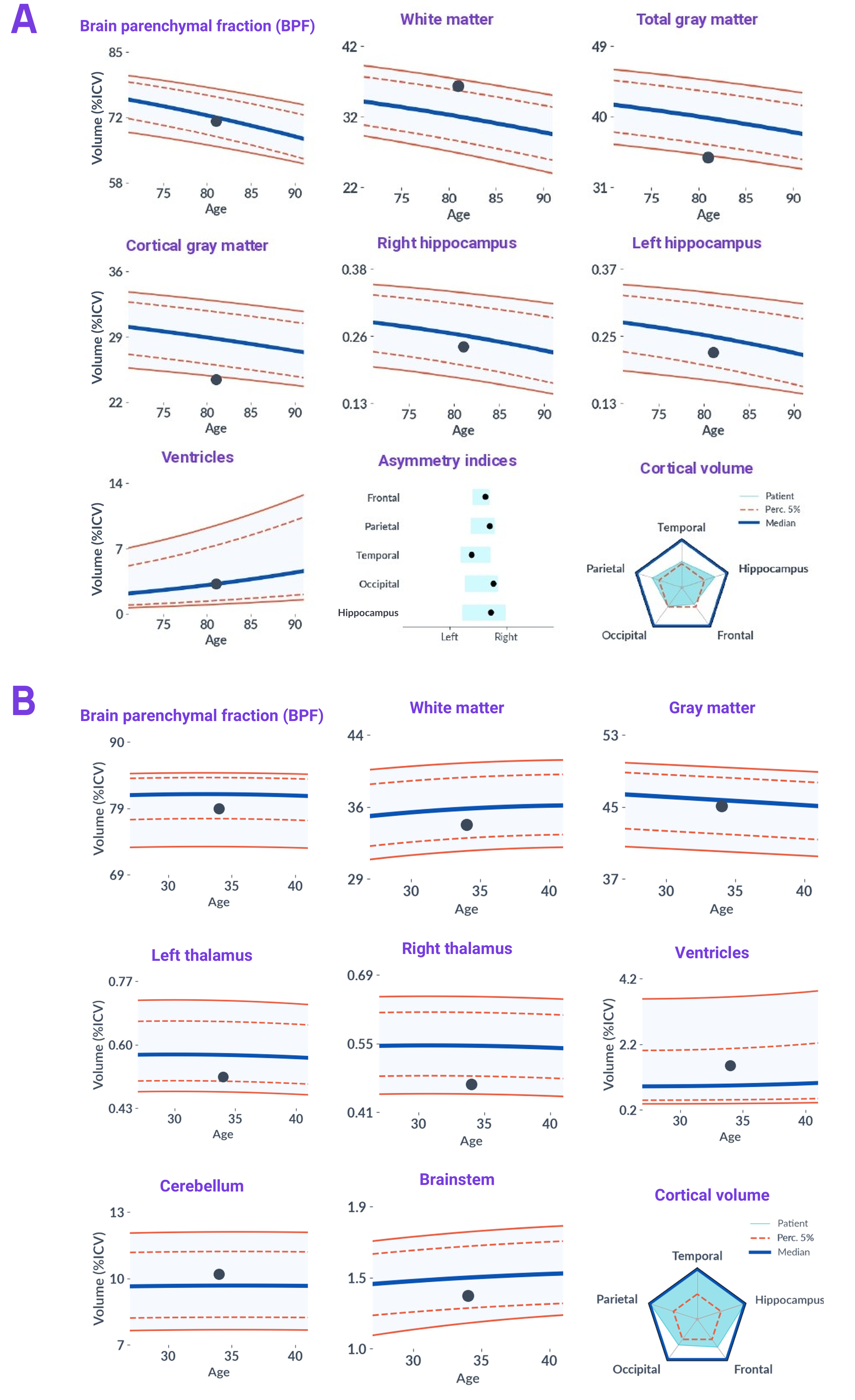}
\caption{Sample normative distribution curves and lobar polar synthesis created by the Agent One report for (A) an 81-year-old male subject using the Volumetry Protocol and (B) a 34-year-old female subject using the Demyelinating Protocol.}
\label{fig:3_3_4}
\end{figure}

\begin{itemize}
\item
  \textbf{Normative distribution curves, asymmetry analytics, and lobar polar synthesis.} Beneath the token block, the report plots the morphometric volumes of the patient against age- and sex-stratified normative distribution curves. To reduce inter-patient anatomical variability and enable population-level comparisons, absolute structural measurements are normalized as a percentage of intracranial volume (\%ICV), calculated by dividing the absolute volume of a parcellated structure by the total intracranial volume (the combined volume of the brain parenchyma and cerebrospinal fluid) and multiplying by 100: 
\begin{equation}
\%\mathrm{ICV}=\frac{V_{\mathrm{structure}}}{V_{\mathrm{brain}}+V_{\mathrm{CSF}}}\times 100.
\end{equation}
 The x-axis of these curves represents patient age (5 to 96 years) and the y-axis represents \%ICV. The volume of the patient is plotted against predefined physiological boundaries: the median (solid blue line), the borderline 5th and 95th percentiles (dashed red lines), and the pathological 1st and 99th percentiles (solid red lines). In addition, to identify focal neurodegenerative signatures, the system synthesizes lobar cortical volumes (frontal, temporal, parietal, occipital) and bilateral hippocampi into a radar plot for both protocols. The volumetric profile of the patient is rendered as a filled polygon overlaid on the normative median and the 5th percentile lower limit, which supports visual identification of asymmetric or multi-lobar parenchymal loss. For the Volumetry Protocol, the report includes plots for BPF, white matter, total gray matter, cortical gray matter, right hippocampus, left hippocampus, and ventricles. A dedicated scatter plot shows asymmetry indices for frontal, parietal, temporal, occipital, and hippocampal lateralization. The asymmetry index is computed across all subjects in the normative database as 
\begin{equation}
\mathrm{AI}=\frac{V_L-V_R}{(V_L+V_R)/2}\times 100,
\end{equation}
where $V_L$ is the left-sided volume and $V_R$ is the right-sided volume. Negative values therefore denote a larger right-sided volume, and positive values denote left-sided predominance. From these distributions, a normative asymmetry baseline is established and shown as a cyan bounding box whose left and right limits delimit the 1st and 99th percentiles, respectively, on which the patient is plotted as a coordinate point. For the Demyelinating Protocol, the report includes plots for BPF, white matter, gray matter, left thalamus, right thalamus, ventricles, cerebellum, and brainstem, together with the cortical volume radar plot (Figure~\ref{fig:3_3_4}).
\end{itemize}

\begin{figure}[!htbp]
\centering
\includegraphics[width=\linewidth,height=0.82\textheight,keepaspectratio]{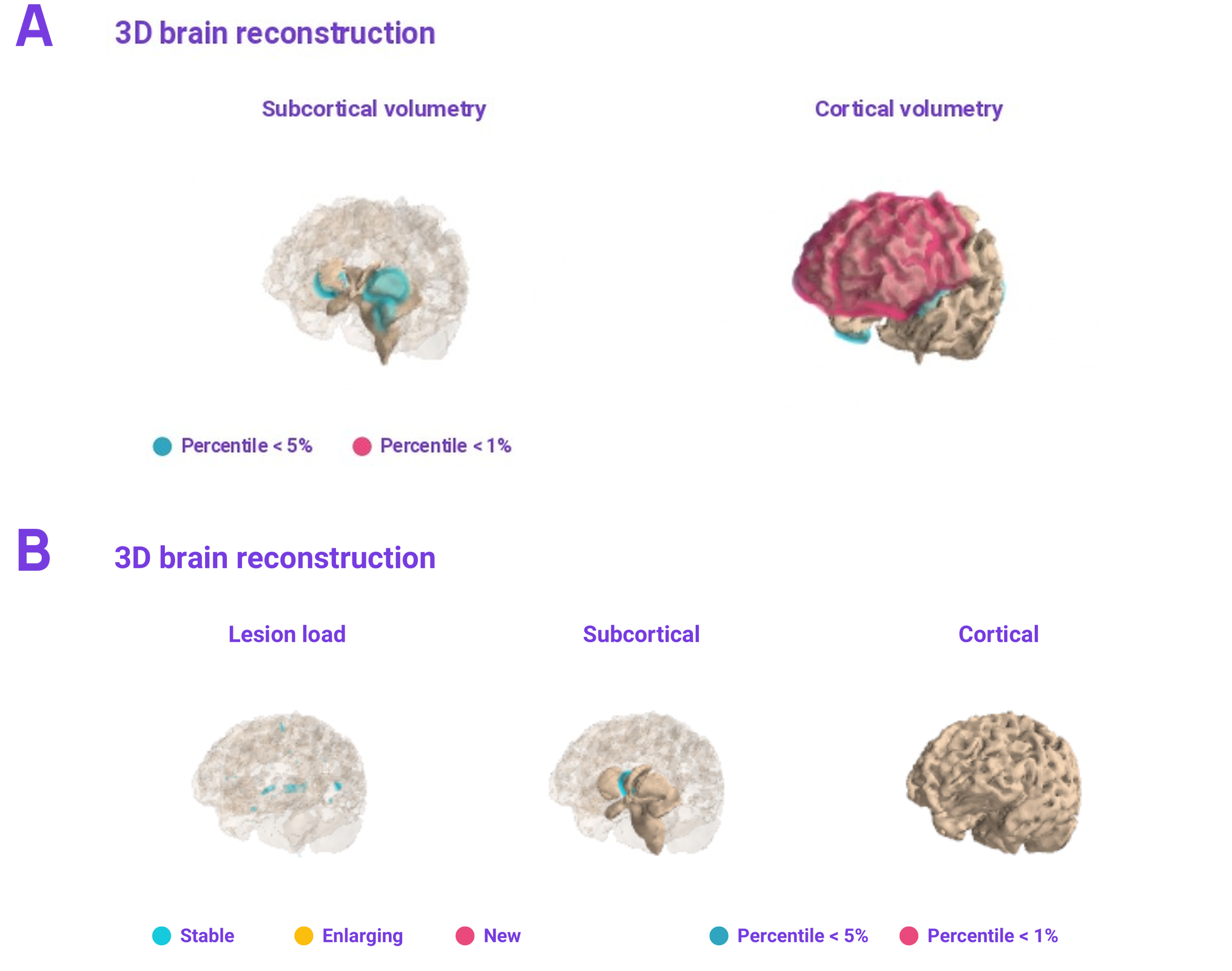}
\caption{Sample 3D brain reconstruction showing areas with values below the 1st percentile in magenta and areas below the 5th percentile in cyan, created by the Agent One report for (A) an 81-year-old male subject using the Volumetry Protocol and (B) a 34-year-old female subject using the Demyelinating Protocol, which also includes a brain reconstruction showing the identified lesions.}
\label{fig:3_3_5}
\end{figure}

\begin{itemize}
\item
  \textbf{3D anatomical vertex overlays.} The report embeds 3D surface mesh reconstructions of the cerebral cortex and subcortical nuclei to map the spatial topology of detected abnormalities. Parcellated anatomical regions below the 5th percentile are flagged in cyan, and regions below the 1st percentile are rendered in magenta. In demyelinating reports, an independent 3D rendering shows the spatial distribution of the segmented hyperintense lesion clusters across the brain (Figure~\ref{fig:3_3_5}).
\end{itemize}

\begin{figure}[!htbp]
\centering
\includegraphics[width=\linewidth,height=0.82\textheight,keepaspectratio]{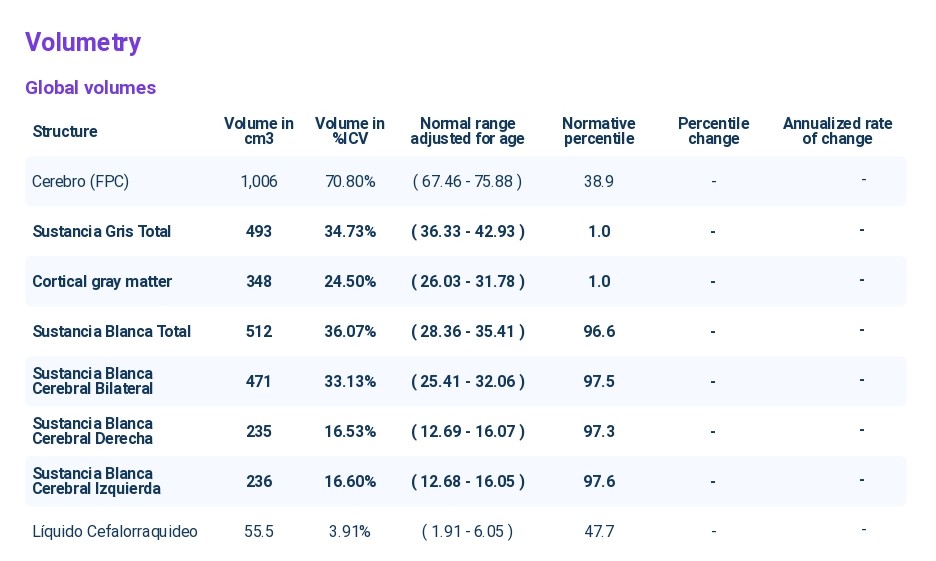}
\caption{Sample detailed table of global volumes created by the Agent One report for an 81-year-old male subject using the Volumetry Protocol.}
\label{fig:3_3_6}
\end{figure}

\begin{itemize}
\item
  \textbf{Comprehensive tabular parcellation.} The final pages of the report provide tabular breakdowns of all segmented structures grouped by global anatomical categories. The tables present the raw extracted volume (cm³), the normalized volume (\%ICV), the age-adjusted normative range, and the normative percentile. Any structure below the 5th percentile is emphasized in bold typography to streamline radiologist review. If the patient has a prior study (more than six months earlier) processed with the pipeline, the system co-registers the exams and adds a column with the annualized percentage volume change to track longitudinal progression (Figure~\ref{fig:3_3_6}).
\end{itemize}

\subsubsection*{Structured Reporting Synthesis}

\begin{figure}[!htbp]
\centering
\includegraphics[width=\linewidth,height=0.82\textheight,keepaspectratio]{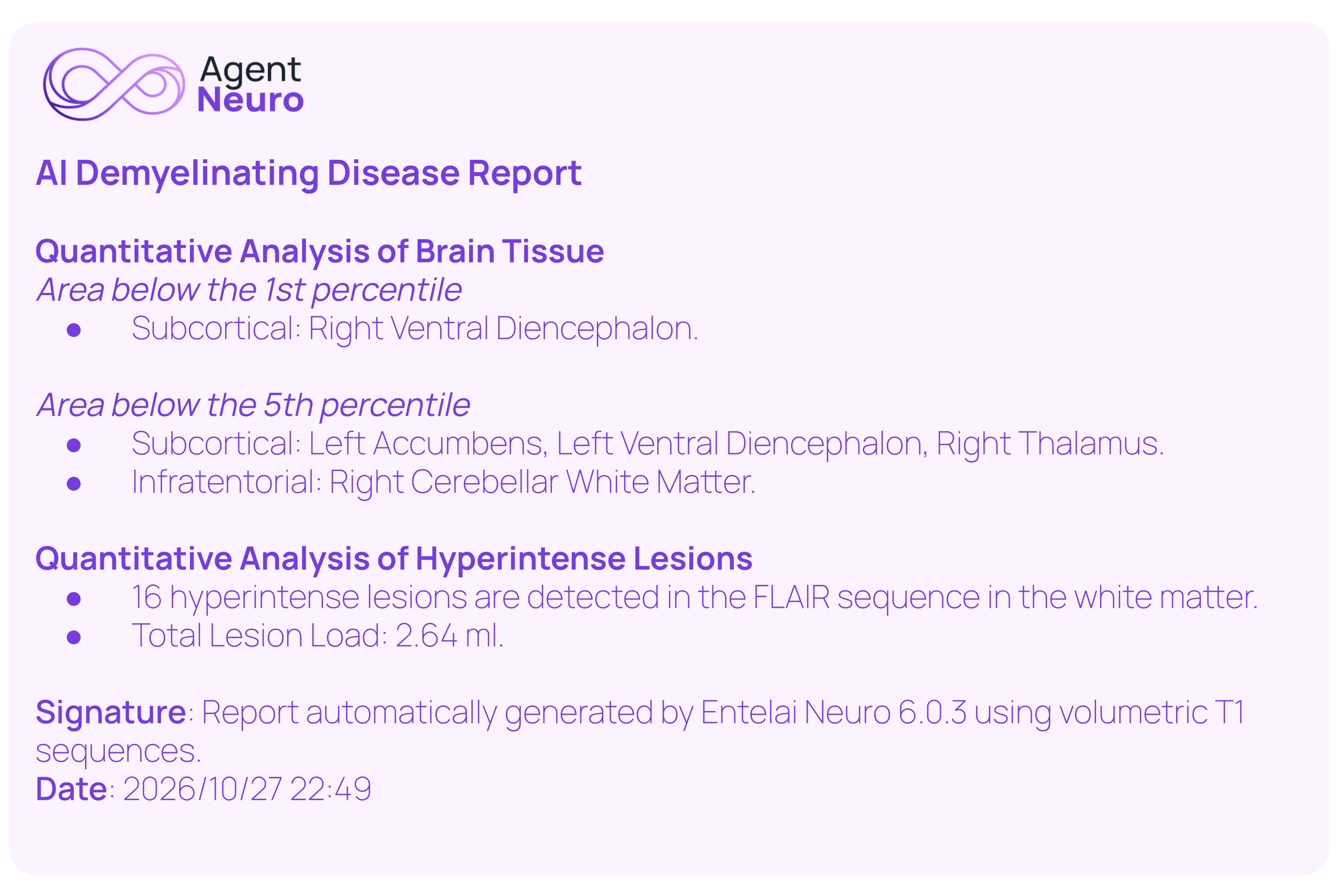}
\caption{Sample automated Agent One structured report for a 34-year-old female subject using the Demyelinating Protocol.}
\label{fig:3_3_7}
\end{figure}

Agent Neuro employs a deterministic, template-based narrative architecture to synthesize the quantitative outputs into standardized radiological prose. By evaluating the percentile thresholds across all parcellated structures and lesion burdens, the system maps predefined statistical triggers into specific clinical narrative templates. For example, if a patient presents with temporal structures below the 1st percentile, the system populates the corresponding diagnostic statement (for example, ``bilateral hippocampal atrophy''). The generated text is serialized and stored in the PACS as a DICOM Structured Report (SR) (Figure~\ref{fig:3_3_7}).

\section{Clinical Evaluation and Validation}\label{sec:4}

\FloatBarrier
\subsection{Agent Mammo}\label{sec:4_1}

This section reports the evaluation of Agent Mammo on five independent cohorts that differ in geography, acquisition equipment, disease prevalence and reference standard (Table~\ref{tab:4_1_1}). Study M-A is a population screening cohort, M-B a biopsy-confirmed diagnostic cohort, M-C a head-to-head comparison with a commercial solution, M-D a public-health deployment, and M-E a finding-level localization audit on a public, multi-reader annotated dataset. BI-RADS categories and ACR breast density follow the ACR BI-RADS v2025 Manual~\cite{acr2025birads}; the reference categories in Studies M-B to M-E were assigned in routine practice before its release. Confidence intervals for proportions are Wilson score intervals~\cite{wilson1927} and confidence intervals for AUROC are percentile bootstrap intervals~\cite{efron1979}. Paired AUROCs are compared with a paired bootstrap or DeLong's test~\cite{delong1988}, paired proportions with the exact McNemar test~\cite{mcnemar1947}, and agreement with Cohen's kappa~\cite{cohen1960} and its quadratic-weighted form~\cite{cohen1968}.

\begin{table}[htbp]
\centering
\scriptsize
\caption{Mammography studies. The reference standard determines what ``malignant'' means in each study and therefore how results should be compared.}
\label{tab:4_1_1}
\begin{tabularx}{\linewidth}{>{\raggedright\arraybackslash\hsize=0.52\hsize}X>{\raggedright\arraybackslash\hsize=0.96\hsize}X>{\raggedright\arraybackslash\hsize=0.52\hsize}X>{\raggedright\arraybackslash\hsize=1.38\hsize}X>{\raggedright\arraybackslash\hsize=0.99\hsize}X>{\raggedright\arraybackslash\hsize=1.26\hsize}X>{\raggedright\arraybackslash\hsize=1.38\hsize}X}
\toprule
\textbf{Study} & \textbf{Origin} & \textbf{Acquisition} & \textbf{System} & \textbf{Dataset size} & \textbf{Analyzed (N)} & \textbf{Reference standard} \\
\midrule
M-A & Malmö, Sweden (MBTST) & 2010--2015 & Siemens Mammomat Inspiration & 14,848 women (139 cancers in 137 women) & 14,344 exams (92 malignant, 14,252 non-malignant) & Patient-level malignancy label (malignant vs normal/benign) \\
M-B & Córdoba, Argentina & 2018--2021 & Hologic Selenia Dimensions; Lorad Selenia & 155 patients & 155 patients (19 malignant, 22 benign, 114 normal) & Biopsy-confirmed malignant and benign; normal = expert-radiologist BI-RADS 1--2; ACR density; BI-RADS; PACS report \\
M-C & Córdoba, Argentina & 2018--2021 & Hologic Selenia Dimensions; Lorad Selenia & 388 exams processed by both systems (573 recruited) & 382 exams (25 biopsy-confirmed: 17 malignant, 8 benign) & Biopsy available for 25 exams only (17 malignant, 8 benign); ACR density; BI-RADS; PACS report \\
M-D & Santa Fe, Argentina & 2019 & DRTECH RSM 1824C & 1,367 records & 1,330 exams (8 malignant, 1,322 benign/normal) & Patient-level malignancy label (malignant vs normal/benign) \\
M-E & Hanoi, Vietnam (VinDr-Mammo, multi-center) & 2018--2020 & Siemens Mammomat Inspiration; Planmed Nuance; Giotto Class, Giotto Image 3DL & 5,000 exams & 4,999 exams (481 suspicious, 4,518 other) & BI-RADS per patient and breast (suspicious = 4--5; no pathology); ACR density; finding descriptions and bounding boxes \\
\bottomrule
\end{tabularx}
\end{table}

\emph{Dataset size} is the total of the source dataset as released or collected; \emph{Analyzed (N)} is what entered the evaluation, after the exclusions stated in each study. Counting units (women or exams) are stated in the table.

Throughout this section, an exam ``classified as negative'' is one the system did not flag. Under the intended use (Section~\ref{sec:5_4}), every exam is still read by a radiologist, so these proportions indicate the potential for worklist prioritization, not exams removed from reading.

\textbf{Operating points.} Agent Mammo is evaluated at its Triage and Second Reader operating points, which are defined in Section~\ref{sec:3_1}. Both were fixed once, using data pooled from Studies M-A to M-E, and were not tuned per study. Sensitivity and specificity at these points are therefore apparent (in-sample) estimates; AUROC does not depend on them. Because the points are fixed, sensitivity varies between cohorts.

\subsubsection{Study M-A: Population Screening Cohort (MBTST)}\label{sec:4_1_1}

To assess generalization to a European screening population, Agent Mammo was evaluated on the Malmö Breast Tomosynthesis Screening Trial (MBTST), obtained through the Analytic Imaging Diagnostics Arena (AIDA) repository~\cite{zackrisson2018mbtst}. The parent trial enrolled 14,848 women aged 40--74 in biennial screening. The evaluable digital mammography cohort comprised 14,344 complete two-view (CC and MLO) exams, of which 92 had biopsy-confirmed cancer (0.64\% prevalence) and 14,252 were normal or benign. The previous commercial version, Entelai Pic, was run on the same exams.

\begin{figure}[!htbp]
\centering
\includegraphics[width=\linewidth,height=0.82\textheight,keepaspectratio]{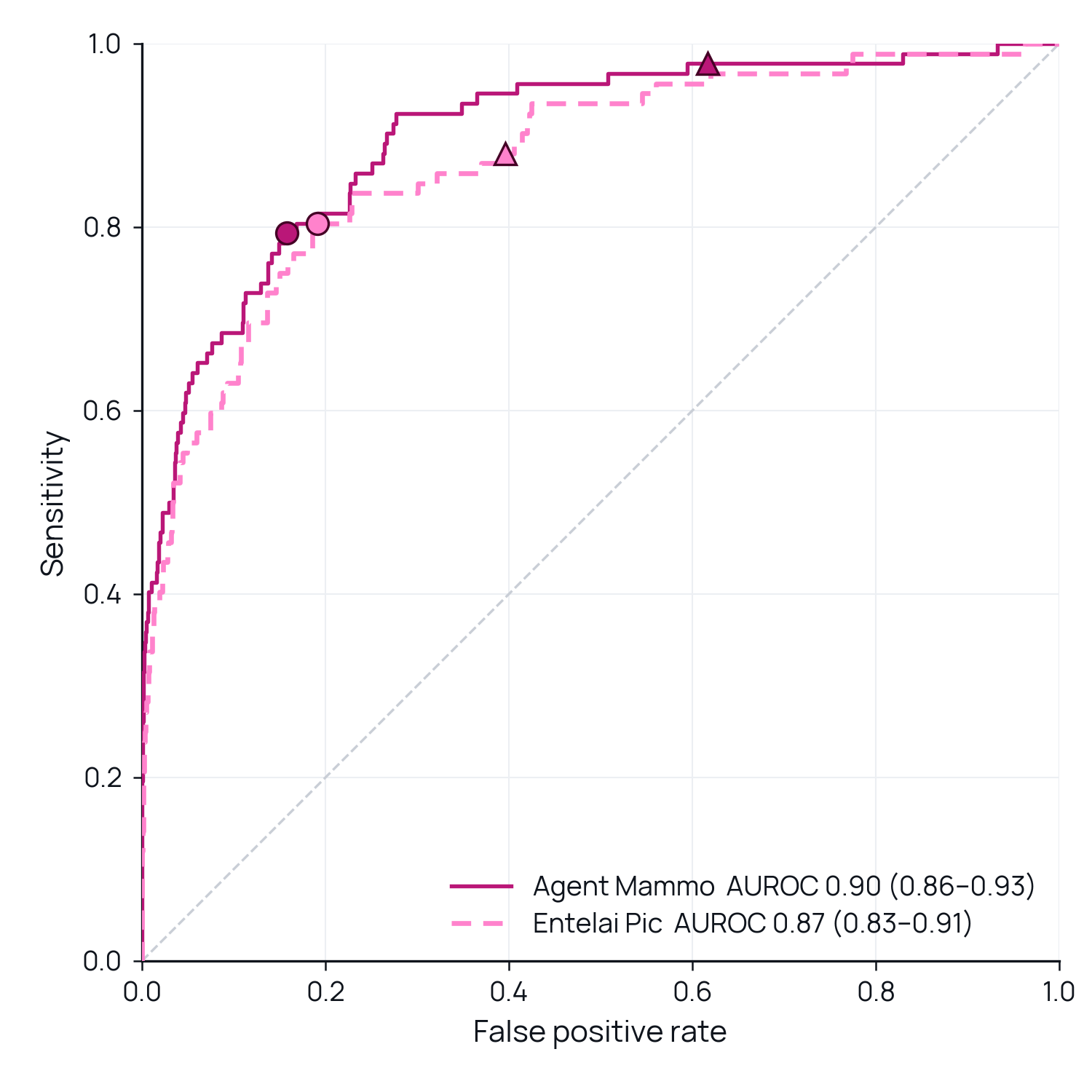}
\caption{ROC curves for Agent Mammo and Entelai Pic on Study M-A (N = 14,344). AUROC with 95\% CI in parentheses. Circles mark the Second Reader point and triangles the Triage point of each system.}
\label{fig:4_1_1}
\end{figure}

Agent Mammo reached an AUROC of 0.90 (95\% CI 0.86 to 0.93) against 0.87 (0.83 to 0.91) for Entelai Pic (Figure~\ref{fig:4_1_1}). The paired bootstrap difference was +0.03 (95\% CI −0.01 to 0.06; p = 0.11, DeLong p = 0.12).

\textbf{Triage.} At its Triage point, Agent Mammo detected 90 of 92 cancers (sensitivity 97.8\%) with a negative predictive value above 99.9\%, and classified 38.3\% of the normal exams as negative (38.1\% of all exams) (Table~\ref{tab:4_1_2}). Entelai Pic has a lower sensitivity (88.0\%) and a higher specificity (60.4\%) at its own Triage point, so the two points are not directly comparable. When the Entelai Pic threshold is set post hoc on this cohort to the sensitivity of Agent Mammo, its specificity is 23.3\% at 97.8\% sensitivity, against 38.3\%. Conversely, at 88.0\% sensitivity Agent Mammo reaches a specificity of 73.8\%, against 60.4\%.

\textbf{Second Reader.} At its Second Reader point, Agent Mammo had a sensitivity of 79.4\% (73/92) and a specificity of 84.2\%, against 80.4\% (74/92) and 80.9\% for Entelai Pic (Table~\ref{tab:4_1_2}). Agent Mammo therefore produced 469 fewer false-positive exams, at the cost of one detected cancer.

\begin{table}[htbp]
\centering
\footnotesize
\caption{Study M-A: Agent Mammo and Entelai Pic at their own fixed points (92 cancers, 14,252 non-cancers). Second Reader and Triage points of each system, with 95\% Wilson CIs for sensitivity and specificity; classified negative is the share of the 14,344 exams that the system did not flag.}
\label{tab:4_1_2}
\begin{tabularx}{\linewidth}{>{\raggedright\arraybackslash\hsize=0.88\hsize}X>{\raggedright\arraybackslash\hsize=0.66\hsize}X>{\raggedright\arraybackslash\hsize=1.17\hsize}X>{\raggedright\arraybackslash\hsize=1.17\hsize}X>{\raggedright\arraybackslash\hsize=1.12\hsize}X}
\toprule
\textbf{Operating point} & \textbf{System} & \textbf{Sensitivity (95\% CI)} & \textbf{Specificity (95\% CI)} & \textbf{Classified negative} \\
\midrule
Second Reader & Agent Mammo & 79.4\% (70.0 to 86.4) & 84.2\% (83.6 to 84.8) & 83.8\% \\
Second Reader & Entelai Pic & 80.4\% (71.2 to 87.3) & 80.9\% (80.2 to 81.5) & 80.5\% \\
Triage & Agent Mammo & 97.8\% (92.4 to 99.4) & 38.3\% (37.5 to 39.1) & 38.1\% \\
Triage & Entelai Pic & 88.0\% (79.9 to 93.2) & 60.4\% (59.6 to 61.2) & 60.1\% \\
\bottomrule
\end{tabularx}
\end{table}

\textbf{Laterality.} Among the 92 cancers, the malignancy was assigned to the correct breast in 96.7\% (89/92) at the Triage point and 77.2\% (71/92) at the Second Reader point, against 88.0\% (81/92) and 76.1\% (70/92) for Entelai Pic. Assigning the higher continuous score to the affected breast was correct in 93.5\% (86/92) versus 88.0\% (81/92).

\subsubsection{Study M-B: Biopsy-Confirmed Diagnostic Cohort}\label{sec:4_1_2}

To evaluate performance in an independent clinical setting, Agent Mammo was run on a consecutive cohort of 155 patients from a private diagnostic center in Córdoba, Argentina. Forty-one patients underwent percutaneous core-needle or vacuum-assisted stereotactic biopsy, which confirmed 19 carcinomas and 22 benign lesions; the remaining 114 exams were read by expert radiologists as BI-RADS 1 or 2 (normal). Malignant prevalence was 12.3\% (19/155). This is a diagnostic population with a higher proportion of suspicious findings than a screening program, so predictive values, which depend on prevalence, should not be compared with those of other cohorts.

\textbf{Discrimination.} Table~\ref{tab:4_1_3} gives the sensitivity and specificity of each system at its Second Reader and Triage points against the reference standard.

The AUROC was 0.86 (95\% CI 0.76 to 0.95) for Agent Mammo and 0.88 (0.80 to 0.95) for Entelai Pic; the paired difference was −0.02 (95\% CI −0.13 to 0.08; bootstrap p = 0.77, DeLong p = 0.73), so the data do not show a difference in discrimination between the two systems. With 19 malignant cases every sensitivity interval is wide. At the Triage point both systems detected all 19 cancers, with a specificity of 16.2\% for Agent Mammo and 33.1\% for Entelai Pic. In an analysis restricted to the 41 biopsied patients (19 malignant, 22 benign), the AUROC was 0.74 (0.57 to 0.89) for Agent Mammo and 0.68 (0.50 to 0.85) for Entelai Pic (difference +0.06, 95\% CI −0.14 to 0.25; p = 0.56).

\begin{table}[htbp]
\centering
\footnotesize
\caption{Study M-B: malignancy detection (19 malignant, 136 non-malignant exams). Each system is shown at its own fixed Second Reader and Triage points, with 95\% Wilson CIs.}
\label{tab:4_1_3}
\begin{tabularx}{\linewidth}{>{\raggedright\arraybackslash\hsize=0.76\hsize}X>{\raggedright\arraybackslash\hsize=0.57\hsize}X>{\raggedright\arraybackslash\hsize=1.36\hsize}X>{\raggedright\arraybackslash\hsize=1.31\hsize}X}
\toprule
\textbf{Operating point} & \textbf{System} & \textbf{Sensitivity (95\% CI)} & \textbf{Specificity (95\% CI)} \\
\midrule
Second Reader & Agent Mammo & 84.2\% (16/19) (62.4 to 94.5) & 64.7\% (88/136) (56.4 to 72.2) \\
Second Reader & Entelai Pic & 89.5\% (17/19) (68.6 to 97.1) & 62.5\% (85/136) (54.1 to 70.2) \\
Triage & Agent Mammo & 100.0\% (19/19) (83.2 to 100.0) & 16.2\% (22/136) (10.9 to 23.3) \\
Triage & Entelai Pic & 100.0\% (19/19) (83.2 to 100.0) & 33.1\% (45/136) (25.7 to 41.4) \\
\bottomrule
\end{tabularx}
\end{table}

\begin{figure}[!htbp]
\centering
\includegraphics[width=\linewidth,height=0.82\textheight,keepaspectratio]{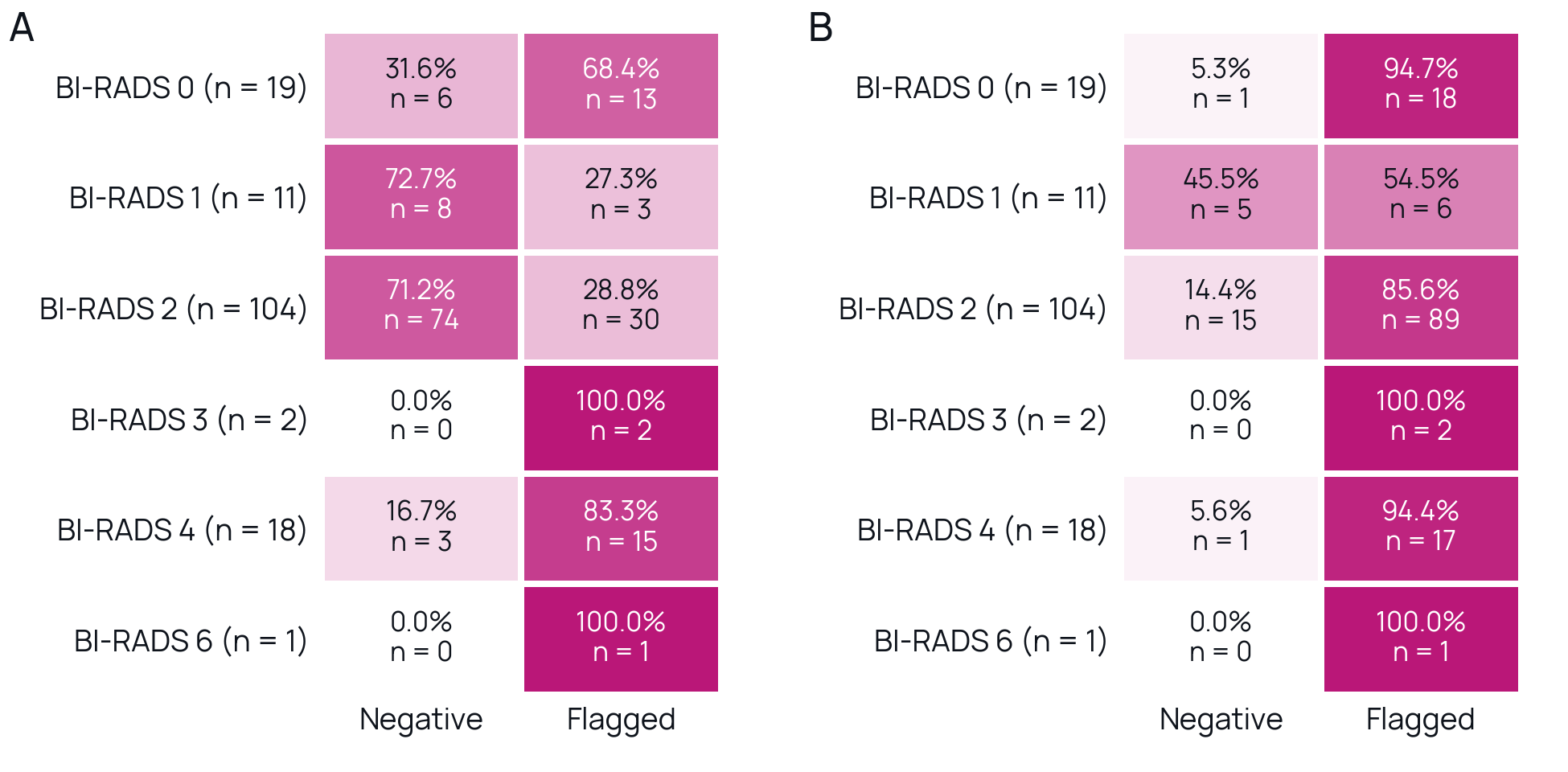}
\caption{Study M-B: Agent Mammo decision against radiologist BI-RADS category at the Second Reader (A) and Triage (B) points. Each cell shows the row percentage and the count; there were no BI-RADS 5 exams and a single BI-RADS 6 exam was included in the cohort; the BI-RADS 5 and 6 categories are not distinguished in the study tables.}
\label{fig:4_1_2}
\end{figure}

\textbf{Agreement with BI-RADS.} Figure~\ref{fig:4_1_2} cross-tabulates the Agent Mammo decision with the BI-RADS category assigned by the reporting radiologist. At the Second Reader point, Agent Mammo classified 72.7\% (8/11) of BI-RADS 1 and 71.2\% (74/104) of BI-RADS 2 exams as negative, and flagged 83.3\% (15/18) of BI-RADS 4 exams. At the Triage point, 94.4\% (17/18) of BI-RADS 4 exams were flagged, but so were 85.6\% (89/104) of BI-RADS 2 exams, consistent with the lower specificity of this point. All biopsy-proven malignancies that had a non-actionable initial radiologist read, including BI-RADS 3 and post-treatment recurrences, were flagged.

\begin{figure}[!htbp]
\centering
\includegraphics[width=\linewidth,height=0.82\textheight,keepaspectratio]{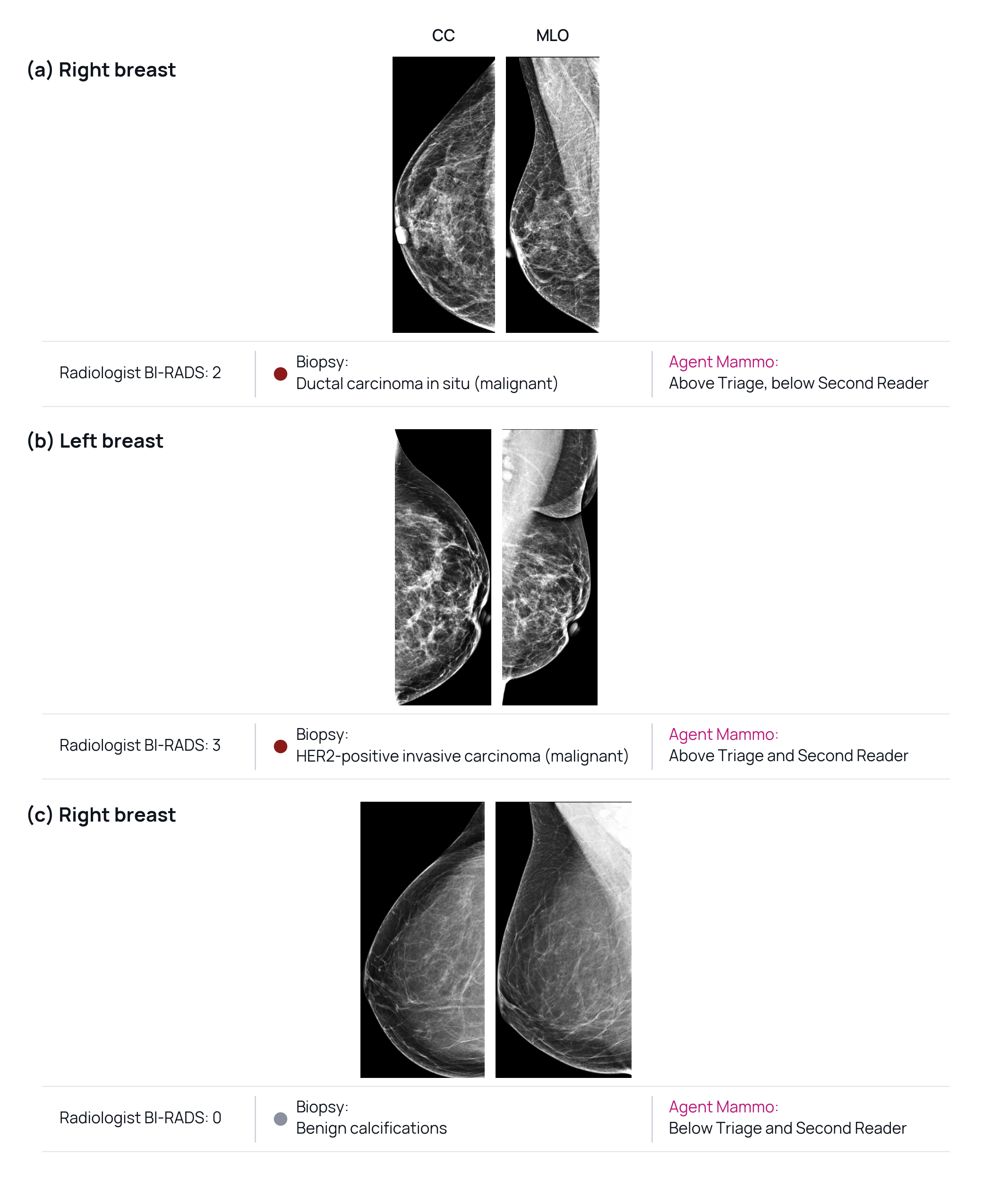}
\caption{Illustrative cases from Study M-B, with CC and MLO views. Each row gives the radiologist's BI-RADS category, the biopsy result (red dot, malignant; gray dot, benign) and Agent Mammo's result relative to its two operating points.}
\label{fig:4_1_3}
\end{figure}

\textbf{Illustrative cases.} Figure~\ref{fig:4_1_3} shows three cases. For cases (a) and (b), the BI-RADS category was assigned on the index exam, and the biopsy took place one year later, at the follow-up exam. In case (a), a 57-year-old woman had a routine screening exam read as BI-RADS 2 (benign), with the standard 12-month recall. At the annual follow-up, progressive microcalcifications led to BI-RADS 4 and stereotactic biopsy, which confirmed high-grade ductal carcinoma in situ with comedonecrosis, a lesion with high risk of microinvasion and recurrence. Agent Mammo scored the index exam above the Triage point and below the Second Reader point, so in Triage mode it could have flagged the right breast a year earlier, advancing diagnosis and local excision by 12 months. In case (b), a focal density in the left breast was read as BI-RADS 3 (probably benign, malignancy risk of 2\% or less), which calls for short-interval follow-up. One year later the lesion had grown, leading to BI-RADS 4 and core needle biopsy, which confirmed HER2-positive (3+) invasive carcinoma. Agent Mammo scored the index exam above both operating points, so as a second reader it could have flagged these subtle features a year earlier in an aggressive molecular subtype. In case ( c), biopsy followed the same exam. A patient with a prior left mastectomy was recalled (BI-RADS 0) for suspicious calcifications in the right breast, and stereotactic biopsy showed benign calcifications without atypia or malignancy. Agent Mammo scored the exam below both operating points, so it could have helped spare a patient in post-treatment surveillance an unnecessary biopsy.

\subsubsection{Study M-C: Comparison with an FDA-Cleared Commercial Tool}\label{sec:4_1_3}

To benchmark Agent Mammo against a commercial product, we used 388 exams from a private diagnostic center in Córdoba, Argentina, acquired on Hologic systems, and compared it with an FDA-cleared commercial breast AI tool integrated through the center's PACS. BI-RADS categories, breast density and, where a biopsy was performed, histology were taken from the clinical report. Six exams were excluded, leaving 382: three without a BI-RADS reference, and three that were missing a projection of one breast, so Agent Mammo could not process them. Two reference standards are used. The biopsy cohort has 25 exams with histology (17 malignant, 8 benign) and is the only pathology-based reference. The radiologist label is derived from BI-RADS: our primary definition is BI-RADS ≥ 4, which we call radiologist-suspicious (9 of 382 exams), and the secondary definition adds BI-RADS 0 and 3 (87 exams, of which 66 are BI-RADS 0 recalls). However, neither is histology-confirmed for exams outside the biopsy cohort. The commercial tool outputs only a categorical flag, so we compare the systems with decision matrices and do not draw ROC curves for it. For the biopsy cohort (17 malignant and 8 benign exams) we likewise report classification at fixed operating points and do not estimate ROC curves or AUROC: with so few cases the empirical curve rests on a small number of ranked pairs, and its confidence interval would be too wide to be informative.

\textbf{Biopsy cohort.} Table~\ref{tab:4_1_4} gives the decision matrices. At the Triage point, Agent Mammo detected 16 of the 17 malignant exams (94.1\%; 95\% CI 73.0 to 99.0), against 8 of 17 (47.1\%; 26.2 to 69.0) for the commercial tool. At the more balanced Second Reader point, Agent Mammo detected 11 of 17 malignant exams (64.7\%; 41.3 to 82.7) and classified 5 of 8 benign biopsies as negative (62.5\%; 30.6 to 86.3); both values were numerically higher than those of the commercial tool, although the confidence intervals overlap. Paired comparison with the exact McNemar test showed that, at the Triage point, Agent Mammo flagged 8 malignant exams that the commercial tool did not, whereas the tool flagged none that Agent Mammo missed (p = 0.008). By contrast, none of the other paired comparisons reached significance (Triage on benign cases p = 0.25; Second Reader on malignant cases 4 vs 1, p = 0.38; Second Reader on benign cases p = 1.0). It is important to consider that, with only 25 biopsies, these comparisons are exploratory and the confidence intervals are correspondingly wide.

\begin{table}[htbp]
\centering
\footnotesize
\caption{Study M-C, biopsy cohort (N = 25: 17 malignant, 8 benign): decision matrices at each system's fixed point. Counts are TP / FN / TN / FP; 95\% Wilson CIs in parentheses.}
\label{tab:4_1_4}
\begin{tabularx}{\linewidth}{>{\raggedright\arraybackslash\hsize=1.27\hsize}X>{\raggedright\arraybackslash\hsize=0.83\hsize}X>{\raggedright\arraybackslash\hsize=0.98\hsize}X>{\raggedright\arraybackslash\hsize=0.98\hsize}X>{\raggedright\arraybackslash\hsize=0.98\hsize}X>{\raggedright\arraybackslash\hsize=0.98\hsize}X}
\toprule
\textbf{System} & \textbf{TP / FN / TN / FP} & \textbf{Sensitivity} & \textbf{Specificity} & \textbf{PPV} & \textbf{NPV} \\
\midrule
Agent Mammo, Triage & 16 / 1 / 1 / 7 & 94.1\% (73.0 to 99.0) & 12.5\% (2.2 to 47.1) & 69.6\% (49.1 to 84.4) & 50.0\% (9.5 to 90.5) \\
Agent Mammo, Second Reader & 11 / 6 / 5 / 3 & 64.7\% (41.3 to 82.7) & 62.5\% (30.6 to 86.3) & 78.6\% (52.4 to 92.4) & 45.5\% (21.3 to 72.0) \\
Commercial tool & 8 / 9 / 4 / 4 & 47.1\% (26.2 to 69.0) & 50.0\% (21.5 to 78.5) & 66.7\% (39.1 to 86.2) & 30.8\% (12.7 to 57.6) \\
\bottomrule
\end{tabularx}
\end{table}

\textbf{Radiologist-suspicious label (BI-RADS ≥ 4).} Table~\ref{tab:4_1_5} gives the results on the whole cohort (382 exams, prevalence 2.4\%). It is worth noting that only 9 exams were BI-RADS ≥ 4, so every estimate has a wide interval. Agent Mammo at Triage flagged all 9 (100.0\%; 70.1 to 100.0), at Second Reader 8 of 9 (88.9\%; 56.5 to 98.0), and the commercial tool 5 of 9 (55.6\%; 26.7 to 81.1). Conversely, the commercial tool flagged fewer exams overall and therefore showed the higher specificity (72.9\%, against 59.5\% for Agent Mammo at Second Reader and 14.7\% at Triage). Predictive values were low for all systems, as expected at this prevalence. Considering the ranking of exams independently of any operating point, Agent Mammo's AUROC was 0.81 (0.66 to 0.93). In addition, five exams read as BI-RADS 0 were later upgraded to BI-RADS 4, and the initial-read definition counts them as negatives. When the later category was used instead (13 positives), Triage detected 13 of 13 (100.0\%; 77.2 to 100.0), Second Reader 10 of 13 (76.9\%; 49.7 to 91.8), the commercial tool 7 of 13 (53.8\%; 29.1 to 76.8), and the AUROC was 0.77 (0.64 to 0.88).

\begin{table}[htbp]
\centering
\footnotesize
\caption{Study M-C, radiologist-suspicious label (BI-RADS ≥ 4 on the initial read; 9 positive, 373 negative). Counts are TP / FN / TN / FP; 95\% Wilson CIs in parentheses.}
\label{tab:4_1_5}
\begin{tabularx}{\linewidth}{>{\raggedright\arraybackslash\hsize=1.25\hsize}X>{\raggedright\arraybackslash\hsize=0.82\hsize}X>{\raggedright\arraybackslash\hsize=1.06\hsize}X>{\raggedright\arraybackslash\hsize=0.96\hsize}X>{\raggedright\arraybackslash\hsize=0.86\hsize}X>{\raggedright\arraybackslash\hsize=1.06\hsize}X}
\toprule
\textbf{System} & \textbf{TP / FN / TN / FP} & \textbf{Sensitivity} & \textbf{Specificity} & \textbf{PPV} & \textbf{NPV} \\
\midrule
Agent Mammo, Triage & 9 / 0 / 55 / 318 & 100.0\% (70.1 to 100.0) & 14.7\% (11.5 to 18.7) & 2.8\% (1.5 to 5.1) & 100.0\% (93.5 to 100.0) \\
Agent Mammo, Second Reader & 8 / 1 / 222 / 151 & 88.9\% (56.5 to 98.0) & 59.5\% (54.5 to 64.4) & 5.0\% (2.6 to 9.6) & 99.6\% (97.5 to 99.9) \\
Commercial tool & 5 / 4 / 272 / 101 & 55.6\% (26.7 to 81.1) & 72.9\% (68.2 to 77.2) & 4.7\% (2.0 to 10.6) & 98.6\% (96.3 to 99.4) \\
\bottomrule
\end{tabularx}
\end{table}

On the secondary label (BI-RADS 0, 3 or 4; 87 positives), which mixes recall decisions with suspicion, Agent Mammo at Triage flagged 85 of 87 (97.7\%; 92.0 to 99.4) and at Second Reader 53 of 87 (60.9\%; 50.4 to 70.5), against 39 of 87 (44.8\%; 34.8 to 55.3) for the commercial tool. Specificity was 18.0\% (14.0 to 22.7), 64.1\% (58.4 to 69.3) and 77.3\% (72.2 to 81.7), and the AUROC for Agent Mammo was 0.69 (0.63 to 0.75). Of the 87 positives, 66 are BI-RADS 0 exams, that is, recalls for additional imaging, which do not in themselves indicate suspicion of malignancy. This label therefore partly reflects recall decisions and should be interpreted with caution.

\textbf{Workload.} Across the 382 exams, the commercial tool classified 276 (72.3\%; 67.6 to 76.5) as negative, Agent Mammo at Second Reader 223 (58.4\%; 53.4 to 63.2) and at Triage 55 (14.4\%; 11.2 to 18.3). However, the exams that each system classified as negative differ in what they contain. Among the 17 malignant exams in the biopsy cohort, 1 was classified as negative by Agent Mammo at the Triage point, 6 by Agent Mammo at the Second Reader point and 9 by the commercial tool. Among the 9 exams with BI-RADS ≥ 4, Agent Mammo at the Triage point classified as negative 0, Agent Mammo at the Second Reader point classified as negative 1 and the commercial tool classified as negative 4.

\textbf{Breast density.} Breast density matters in screening because it affects how likely a cancer is to be masked and which women are offered supplemental imaging. We compared the 4-tier ACR density assigned by Agent Mammo and by the commercial tool with the density in the radiologist's report. The analysis included the exams that have a valid density value in the report (N = 374). The radiologist's density and BI-RADS category come from the same report, so they are not independent reads. The distribution was A/B/C/D = 28/137/188/21, which makes 209 dense (C/D) and 165 non-dense (A/B) exams.

As shown in Table~\ref{tab:4_1_6}, Agent Mammo assigned the same category as the radiologist in 299 of 374 exams (79.9\%; 95\% CI 75.6 to 83.7), against 276 (73.8\%; 69.1 to 78.0) for the commercial tool. Unweighted Cohen's kappa was 0.66 (0.59 to 0.73) for Agent Mammo and 0.59 (0.52 to 0.66) for the commercial tool. Quadratic-weighted kappa was 0.78 (0.73 to 0.83) and 0.77 (0.72 to 0.81); the difference of 0.01 (−0.03 to 0.06; p = 0.55, paired bootstrap) shows that the two systems are not distinguishable on this measure. Agent Mammo made no error of two or more tiers, so every disagreement was with the adjacent category. The commercial tool made two such errors (0.5\%). On the dense versus non-dense decision that drives supplemental-screening notification, both systems performed well. Agent Mammo identified 90.9\% of dense exams (190 of 209; 86.2 to 94.1), against 81.8\% (171 of 209; 76.0 to 86.5) for the commercial tool. In a paired exact McNemar test, Agent Mammo was correct on 22 dense exams on which the commercial tool was not, and the commercial tool on 3 on which Agent Mammo was not (p \textless{} 0.001). Conversely, the commercial tool identified more non-dense exams (92.7\%; 87.7 to 95.8, against 86.1\%; 80.0 to 90.5 for Agent Mammo): it was correct on 14 exams on which Agent Mammo was not, and Agent Mammo on 3 on which the commercial tool was not (p = 0.013). Both tests are uncorrected for multiplicity, and both remain below 0.05 after Bonferroni correction for two comparisons. Balanced accuracy was 0.88 (0.85 to 0.92) for Agent Mammo and 0.87 (0.84 to 0.90) for the commercial tool, and kappa was 0.77 (0.70 to 0.83) and 0.73 (0.67 to 0.80).

The direction of the errors differed. The commercial tool mostly underestimated density (73 exams under, 25 over), most often calling radiologist-B exams A (28 of 137 B exams). Agent Mammo was designed to avoid underestimating density, which is the more consequential error because it can withhold supplemental imaging from women with dense breasts, and accordingly its errors leaned towards overestimation (31 under, 44 over). This explains the trade-off seen in the paired tests: Agent Mammo identified dense breasts more often at the cost of more non-dense breasts called dense, which is consistent with the equivalent weighted kappa of the two systems (p = 0.55). Because the reference is a single clinical report read, kappa measures agreement with that reader and not accuracy against a truth, and the small ACR A (28) and D (21) classes make the per-class figures imprecise.

\begin{table}[htbp]
\centering
\footnotesize
\caption{Study M-C, breast density (N = 374; radiologist ACR A/B/C/D = 28/137/188/21): agreement of each system with the ACR category in the radiologist's report. Dense = C/D, non-dense = A/B. Kappa and balanced accuracy have 95\% bootstrap CIs (2,000 resamples); proportions have 95\% Wilson CIs.}
\label{tab:4_1_6}
\begin{tabularx}{\linewidth}{>{\raggedright\arraybackslash\hsize=1.45\hsize}X>{\raggedright\arraybackslash\hsize=0.78\hsize}X>{\raggedright\arraybackslash\hsize=0.78\hsize}X}
\toprule
\textbf{Metric} & \textbf{Agent Mammo} & \textbf{Commercial tool} \\
\midrule
Four-tier ACR agreement &  &  \\
Exact agreement & 299/374, 79.9\% (75.6 to 83.7) & 276/374, 73.8\% (69.1 to 78.0) \\
Cohen's kappa, unweighted & 0.66 (0.59 to 0.73) & 0.59 (0.52 to 0.66) \\
Cohen's kappa, quadratic-weighted & 0.78 (0.73 to 0.83) & 0.77 (0.72 to 0.81) \\
Gross errors (2 or more tiers) & 0/374, 0.0\% & 2/374, 0.5\% \\
Density underestimated (system lower than radiologist) & 31/374, 8.3\% & 73/374, 19.5\% \\
Density overestimated (system higher than radiologist) & 44/374, 11.8\% & 25/374, 6.7\% \\
Dense (C/D) vs non-dense (A/B) &  &  \\
Dense exams correctly identified (sensitivity) & 190/209, 90.9\% (86.2 to 94.1) & 171/209, 81.8\% (76.0 to 86.5) \\
Non-dense exams correctly identified (specificity) & 142/165, 86.1\% (80.0 to 90.5) & 153/165, 92.7\% (87.7 to 95.8) \\
Balanced accuracy & 0.88 (0.85 to 0.92) & 0.87 (0.84 to 0.90) \\
Cohen's kappa (two categories) & 0.77 (0.70 to 0.83) & 0.73 (0.67 to 0.80) \\
\bottomrule
\end{tabularx}
\end{table}

\textbf{Limitations of Study M-C.} Histological confirmation is available for only 25 exams (17 malignant and 8 benign), so the biopsy-based estimates have wide confidence intervals and the comparisons between systems are exploratory. All other exams are labeled from the radiologist's BI-RADS category, which is not pathology: only 9 exams are BI-RADS ≥ 4, and 66 of the 87 exams in the broader label are BI-RADS 0 recalls. Because biopsy is performed selectively, the biopsy cohort is subject to verification bias and does not represent the screening population, and predictive values depend on the prevalence of each cohort. The commercial tool provides a single binary output, so the systems are compared at different operating points and not at matched sensitivity. The density reference is a single clinical report, in which density and BI-RADS were assigned together, so agreement reflects concordance with that reader and not accuracy against a truth. Finally, as in the other studies, Agent Mammo's operating points were fixed in advance on pooled data, so sensitivity and specificity are apparent estimates, whereas AUROC is unaffected.

\subsubsection{Study M-D: Regional Public-Health Screening Program}\label{sec:4_1_4}

Study M-D evaluates Agent Mammo in a regional screening program run by the Agencia Provincial de Control del Cáncer (ACC) in Santa Fe, Argentina. The initial extract contained 1,367 screening mammograms. After removing 29 duplicate patient records and 8 exams that lacked a craniocaudal or mediolateral oblique projection, 1,330 complete bilateral exams remained, of which 8 were malignant and 1,322 were not (prevalence 0.60\%). The reference standard is patient-level histopathology: exams with a biopsy-confirmed malignancy are labeled malignant and all others non-malignant. No BI-RADS categories, density values, laterality or reports were available for this cohort, so only the malignancy label is analyzed.

The exams were acquired on the DRTECH RSM 1824C, a cassette-sized indirect-conversion flat-panel detector (CsI scintillator, 76 µm pixels) that retrofits existing analog mammography units for digital imaging~\cite{fda2017k162670}. Such retrofit systems have image-noise and boundary characteristics that differ from dedicated digital mammography units, so this cohort also tests robustness to acquisition hardware.

Given the low prevalence and the small number of malignant exams (n = 8), ROC analysis has limited value in this cohort: each malignant exam detected or missed changes the sensitivity by 12.5 percentage points, and an empirical ROC curve would rest on only eight positive cases. We therefore report performance at the fixed operating points, with 95\% Wilson confidence intervals, together with the number of false positives per 1,000 exams, which relates the malignant exams detected to the recall burden.

\textbf{Operating points.} Table~\ref{tab:4_1_7} reports the Triage and Second Reader points. At the Triage point, Agent Mammo detected 7 of the 8 malignant exams (87.5\%; 95\% CI 52.9 to 97.8) and classified 268 of 1,322 exams without cancer as negative (20.3\%; 18.2 to 22.5), about one exam in five. At the Second Reader point, Agent Mammo detected 5 of 8 malignant exams (62.5\%; 30.6 to 86.3) and classified as negative 894 of 1,322 (67.6\%; 65.1 to 70.1), with 321.8 false positives per 1,000 exams. Because the prevalence is 0.60\%, positive predictive values are low at both points (0.7\% at Triage and 1.2\% at Second Reader), whereas negative predictive values exceed 99\% (99.6\%; 97.9 to 99.9 and 99.7\%; 99.0 to 99.9). It is important to note that, with 8 malignant exams, the sensitivity intervals of the two points overlap widely, so the difference between them should not be over-interpreted. Entelai Pic, the predecessor system, was evaluated on the same exams at its own fixed points. At its Second Reader point it detected all 8 malignant exams (100.0\%; 67.6 to 100.0) but classified as negative 623 of 1,322 exams without cancer (47.1\%; 44.4 to 49.8), which corresponds to 525.6 false positives per 1,000 exams, against 321.8 for Agent Mammo at the same point. In practice, Entelai Pic would recall 699 women without cancer and Agent Mammo 428, a difference of 271. With only 8 malignant exams, the data do not allow the higher sensitivity of Entelai Pic to be distinguished from that of Agent Mammo, whereas the specificity intervals do not overlap.

\begin{table}[htbp]
\centering
\scriptsize
\caption{Study M-D, regional screening cohort (N = 1,330: 8 malignant, 1,322 non-malignant): decision matrices at each system's fixed points. Counts are TP / FN / TN / FP; 95\% Wilson CIs in parentheses.}
\label{tab:4_1_7}
\begin{tabularx}{\linewidth}{>{\raggedright\arraybackslash\hsize=1.16\hsize}X>{\raggedright\arraybackslash\hsize=0.85\hsize}X>{\raggedright\arraybackslash\hsize=0.98\hsize}X>{\raggedright\arraybackslash\hsize=0.89\hsize}X>{\raggedright\arraybackslash\hsize=0.76\hsize}X>{\raggedright\arraybackslash\hsize=0.98\hsize}X>{\raggedright\arraybackslash\hsize=1.38\hsize}X}
\toprule
\textbf{Operating point} & \textbf{TP / FN / TN / FP} & \textbf{Sensitivity} & \textbf{Specificity} & \textbf{PPV} & \textbf{NPV} & \textbf{False positives per 1,000 exams} \\
\midrule
Agent Mammo, Triage & 7 / 1 / 268 / 1,054 & 87.5\% (52.9 to 97.8) & 20.3\% (18.2 to 22.5) & 0.7\% (0.3 to 1.4) & 99.6\% (97.9 to 99.9) & 792.5 \\
Agent Mammo, Second Reader & 5 / 3 / 894 / 428 & 62.5\% (30.6 to 86.3) & 67.6\% (65.1 to 70.1) & 1.2\% (0.5 to 2.7) & 99.7\% (99.0 to 99.9) & 321.8 \\
Entelai Pic, Second Reader & 8 / 0 / 623 / 699 & 100.0\% (67.6 to 100.0) & 47.1\% (44.4 to 49.8) & 1.1\% (0.6 to 2.2) & 100.0\% (99.4 to 100.0) & 525.6 \\
\bottomrule
\end{tabularx}
\end{table}

\textbf{Limitations of Study M-D.} Only 8 malignant exams were biopsy-confirmed, so every sensitivity estimate has a wide confidence interval. The label records biopsy-confirmed cancer only, so non-malignant exams may include malignancies that were not biopsied or that appeared after the exam, and no follow-up information was available. The cohort comes from a single program and a single detector model, and the operating points were fixed in advance, so sensitivity and specificity are apparent estimates.

\subsubsection{Study M-E: Public Multi-Vendor Benchmark (VinDr-Mammo)}\label{sec:4_1_5}

Study M-E uses the public VinDr-Mammo dataset~\cite{nguyen2023vindr}, which comprises 5,000 screening digital mammography exams (20,000 projections) acquired at two tertiary centers in Hanoi, Vietnam, on Siemens (76.22\%), Planmed (15.86\%) and Giotto (7.92\%) systems, with patient- and breast-level BI-RADS categories assigned by consensus of expert breast radiologists and no pathology available; following common screening-evaluation practice, BI-RADS 4 and 5 exams were labeled as suspicious (481 exams, 9.62\%), BI-RADS 1 and 2 as negative (4,082 exams), and BI-RADS 3 exams (436) were kept for the ordinal analyses. However, because Agent Mammo and Entelai Pic require four complete screening views, one exam with a missing left MLO was excluded (4,999 exams and 19,996 images remain), and the cohort is strongly skewed towards dense tissue, with 90.14\% of exams (4,506) classified as ACR C or D and only 9.86\% (493) as A or B, which makes it a demanding test of performance in dense breasts.

\begin{figure}[!htbp]
\centering
\includegraphics[width=\linewidth,height=0.82\textheight,keepaspectratio]{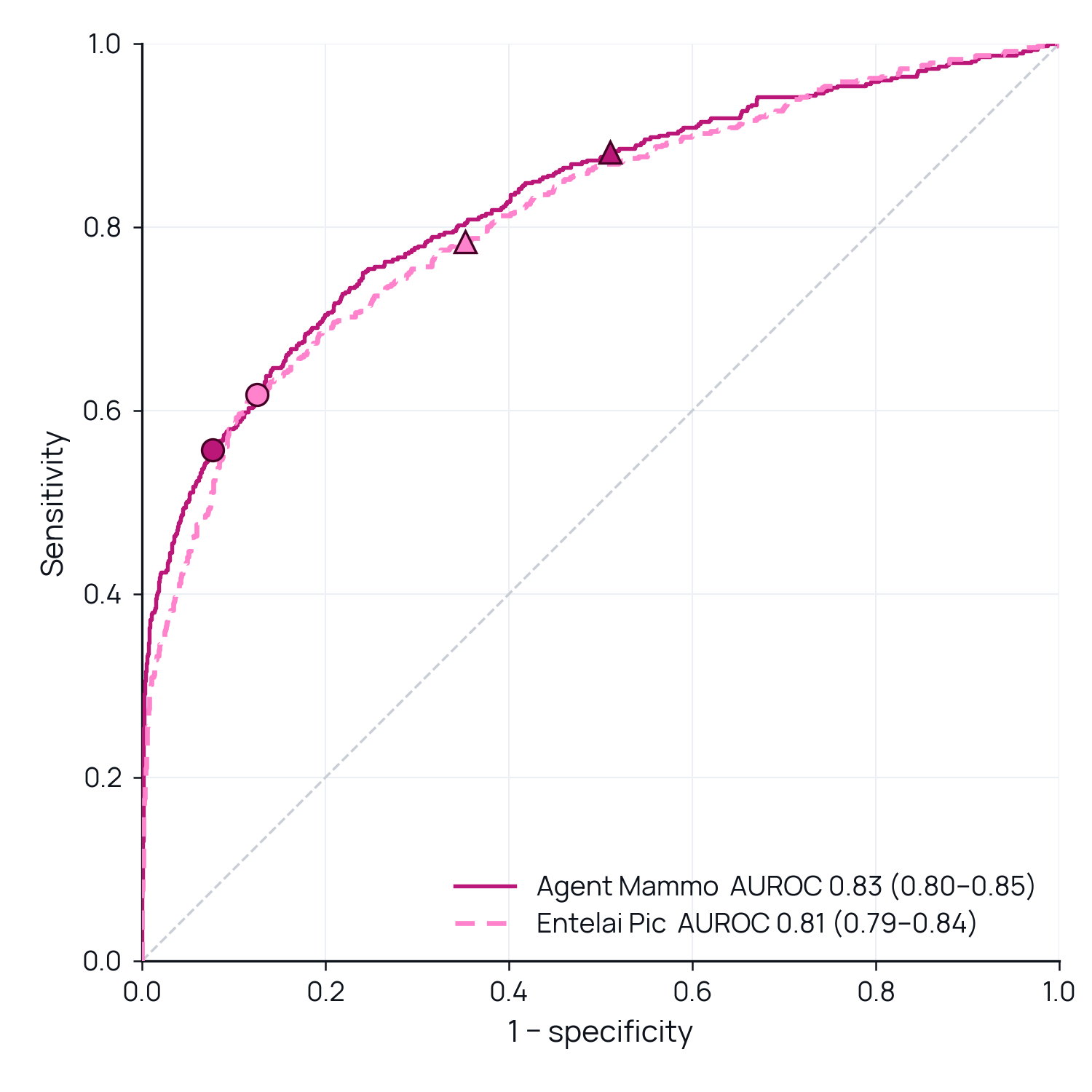}
\caption{Study M-E, VinDr-Mammo (N = 4,563: 481 suspicious, 4,082 negative; BI-RADS 3 exams excluded): ROC curves for Agent Mammo and Entelai Pic for the suspicious label (BI-RADS 4--5). AUROC with 95\% CI in parentheses. Circles mark the Second Reader point and triangles the Triage point of each system.}
\label{fig:4_1_4}
\end{figure}

\textbf{Discrimination.} Figure~\ref{fig:4_1_4} shows the ROC curves of both systems on the primary cohort (481 suspicious and 4,082 negative exams). The AUROC for the suspicious label was 0.83 (95\% CI 0.80 to 0.85, DeLong) for Agent Mammo and 0.81 (0.79 to 0.84) for Entelai Pic, and the paired difference of 0.01 (−0.01 to 0.03) was not significant (paired DeLong p = 0.17). When the BI-RADS 3 exams were counted as non-suspicious (4,999 exams), the AUROC was 0.82 (0.79 to 0.84) for Agent Mammo and 0.80 (0.78 to 0.82) for Entelai Pic (p = 0.12). In the dense exams (ACR C or D; 4,095 exams, 418 suspicious), the AUROC was 0.81 (0.79 to 0.84) for Agent Mammo and 0.80 (0.77 to 0.82) for Entelai Pic (p = 0.15), and in women younger than 50 years (2,802 exams, 277 suspicious) it was 0.81 (0.78 to 0.84) and 0.78 (0.75 to 0.81), respectively (difference 0.03, −0.00 to 0.05; p = 0.07). The subgroup analyses were not specified in advance, so they should be regarded as exploratory. Because only about 10\% of the exams are suspicious, we also computed the area under the precision-recall curve, which was 0.57 (0.53 to 0.61) for Agent Mammo and 0.52 (0.47 to 0.56) for Entelai Pic (bootstrap CIs from 2,000 resamples), with overlapping intervals.

\textbf{Operating points.} Table~\ref{tab:4_1_8} gives the performance at the Second Reader and Triage points on the 481 suspicious exams and the 4,082 BI-RADS 1 and 2 exams, so that every row uses the same cohort. At the Second Reader point, Agent Mammo had a specificity of 92.3\% (3,769 of 4,082; 91.5 to 93.1) and a sensitivity of 55.7\% (268 of 481; 51.3 to 60.1), with a positive predictive value of 46.1\% and a negative predictive value of 94.7\%. At the Triage point, its sensitivity rose to 88.1\% (424 of 481; 85.0 to 90.7) with a negative predictive value of 97.2\%, while 48.9\% of the negative exams were classified as negative. At its Triage point, Entelai Pic had a sensitivity of 78.4\% (74.5 to 81.8) and a specificity of 64.8\% (63.3 to 66.2), whereas at its Second Reader point the sensitivity was 61.7\% (57.3 to 66.0) and the specificity 87.4\% (86.4 to 88.4). Consequently, the two systems differ in their trade-offs. At the Triage point, Agent Mammo had a higher sensitivity (88.1\% versus 78.4\%; exact McNemar p \textless{} 0.001) and a lower specificity (48.9\% versus 64.8\%; p \textless{} 0.001), whereas at the Second Reader point Entelai Pic had a higher sensitivity (61.7\% versus 55.7\%; p = 0.003) and a lower specificity (87.4\% versus 92.3\%; p \textless{} 0.001).

\begin{table}[htbp]
\centering
\footnotesize
\caption{Study M-E, VinDr-Mammo (N = 4,563: 481 suspicious, BI-RADS 4--5; 4,082 negative, BI-RADS 1--2; the 436 BI-RADS 3 exams are excluded): performance at each system's fixed points for the suspicious label. Counts are TP / FN / TN / FP; 95\% Wilson CIs in parentheses.}
\label{tab:4_1_8}
\begin{tabularx}{\linewidth}{>{\raggedright\arraybackslash\hsize=1.19\hsize}X>{\raggedright\arraybackslash\hsize=1.15\hsize}X>{\raggedright\arraybackslash\hsize=0.92\hsize}X>{\raggedright\arraybackslash\hsize=0.92\hsize}X>{\raggedright\arraybackslash\hsize=0.92\hsize}X>{\raggedright\arraybackslash\hsize=0.92\hsize}X}
\toprule
\textbf{System} & \textbf{TP / FN / TN / FP} & \textbf{Sensitivity} & \textbf{Specificity} & \textbf{PPV} & \textbf{NPV} \\
\midrule
Agent Mammo, Second Reader & 268 / 213 / 3,769 / 313 & 55.7\% (51.3 to 60.1) & 92.3\% (91.5 to 93.1) & 46.1\% (42.1 to 50.2) & 94.7\% (93.9 to 95.3) \\
Agent Mammo, Triage & 424 / 57 / 1,998 / 2,084 & 88.1\% (85.0 to 90.7) & 48.9\% (47.4 to 50.5) & 16.9\% (15.5 to 18.4) & 97.2\% (96.4 to 97.9) \\
Entelai Pic, Second Reader & 297 / 184 / 3,569 / 513 & 61.7\% (57.3 to 66.0) & 87.4\% (86.4 to 88.4) & 36.7\% (33.4 to 40.0) & 95.1\% (94.4 to 95.7) \\
Entelai Pic, Triage & 377 / 104 / 2,644 / 1,438 & 78.4\% (74.5 to 81.8) & 64.8\% (63.3 to 66.2) & 20.8\% (19.0 to 22.7) & 96.2\% (95.4 to 96.9) \\
\bottomrule
\end{tabularx}
\end{table}

\textbf{Agreement with BI-RADS category.} Detection rose with the radiologists' level of suspicion. At the Second Reader point, Agent Mammo detected 44.6\% of the BI-RADS 4 exams (164 of 368; 39.6 to 49.7) and 92.0\% of the BI-RADS 5 exams (104 of 113; 85.6 to 95.8). At the Triage point, it detected 85.3\% of the BI-RADS 4 exams (314 of 368; 81.3 to 88.6) and 97.3\% of the BI-RADS 5 exams (110 of 113; 92.5 to 99.1). Entelai Pic detected 53.5\% of the BI-RADS 4 exams (197 of 368; 48.4 to 58.6) and 88.5\% of the BI-RADS 5 exams (100 of 113; 81.3 to 93.2) at its Second Reader point, and 73.4\% (270 of 368; 68.6 to 77.6) and 94.7\% (107 of 113; 88.9 to 97.5), respectively, at its Triage point. Table~\ref{tab:4_1_9} gives the proportion of exams flagged in each BI-RADS category, which increased with the radiologists' level of suspicion for both systems at both points.

\begin{table}[htbp]
\centering
\footnotesize
\caption{Study M-E, VinDr-Mammo: proportion of exams flagged by each system, by the radiologists' BI-RADS category; \% (95\% Wilson CI).}
\label{tab:4_1_9}
\begin{tabularx}{\linewidth}{>{\raggedright\arraybackslash\hsize=0.71\hsize}X>{\raggedright\arraybackslash\hsize=0.90\hsize}X>{\raggedright\arraybackslash\hsize=1.24\hsize}X>{\raggedright\arraybackslash\hsize=0.90\hsize}X>{\raggedright\arraybackslash\hsize=1.24\hsize}X}
\toprule
\textbf{BI-RADS (exams)} & \textbf{Agent Mammo, Triage} & \textbf{Agent Mammo, Second Reader} & \textbf{Entelai Pic, Triage} & \textbf{Entelai Pic, Second Reader} \\
\midrule
1 (2,515) & 44.5 (42.6 to 46.4) & 4.4 (3.7 to 5.3) & 28.9 (27.2 to 30.7) & 8.5 (7.5 to 9.7) \\
2 (1,567) & 61.6 (59.1 to 64.0) & 12.9 (11.3 to 14.6) & 45.3 (42.9 to 47.8) & 19.1 (17.2 to 21.1) \\
3 (436) & 72.2 (67.9 to 76.2) & 18.8 (15.4 to 22.7) & 58.9 (54.3 to 63.5) & 31.4 (27.2 to 35.9) \\
4 (368) & 85.3 (81.3 to 88.6) & 44.6 (39.6 to 49.7) & 73.4 (68.6 to 77.6) & 53.5 (48.4 to 58.6) \\
5 (113) & 97.3 (92.5 to 99.1) & 92.0 (85.6 to 95.8) & 94.7 (88.9 to 97.5) & 88.5 (81.3 to 93.2) \\
\bottomrule
\end{tabularx}
\end{table}

\begin{figure}[!htbp]
\centering
\includegraphics[width=\linewidth,height=0.82\textheight,keepaspectratio]{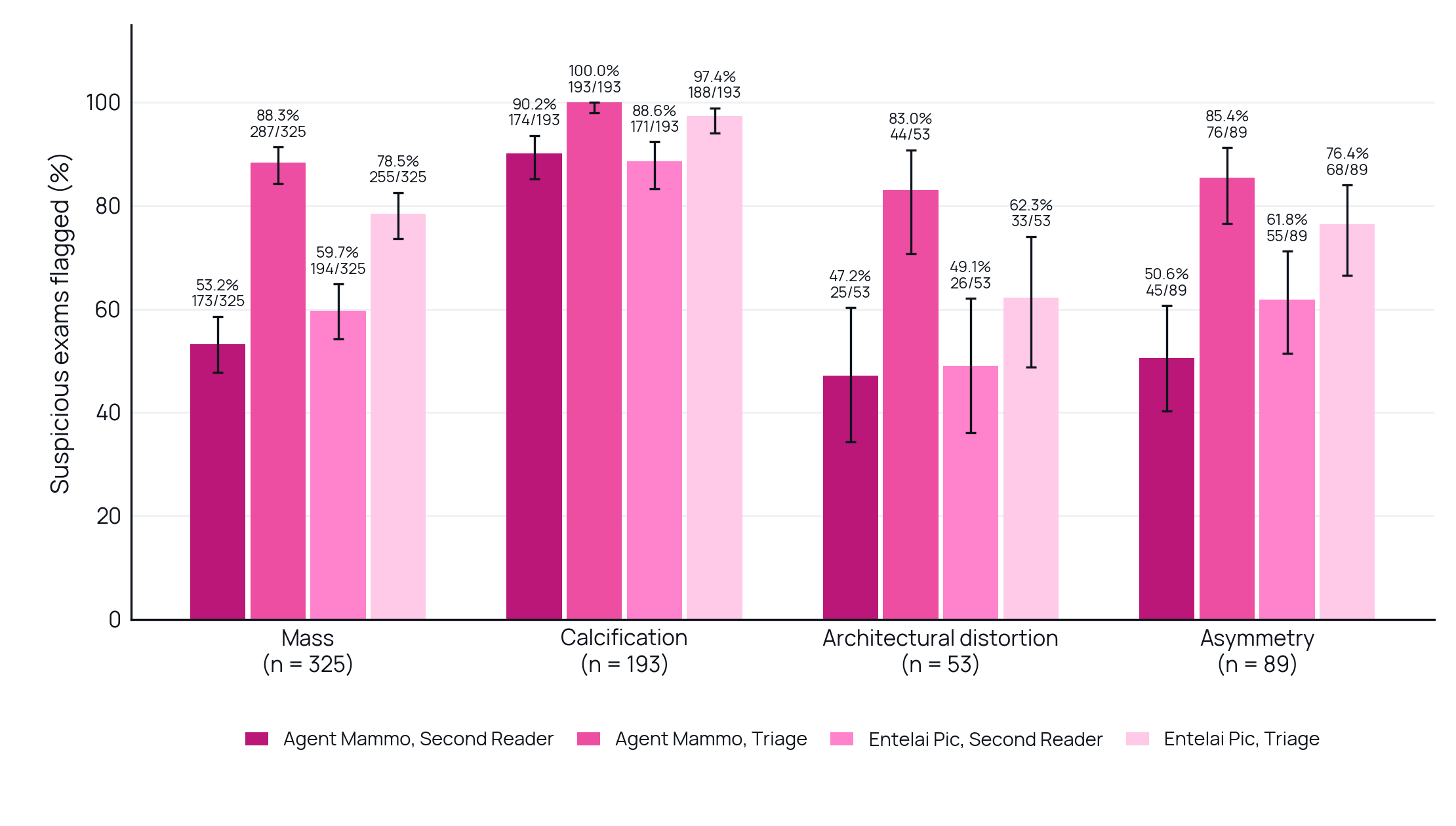}
\caption{Study M-E, VinDr-Mammo: proportion of the 481 suspicious exams (BI-RADS 4--5) flagged by each system at its Second Reader and Triage points, by the finding type annotated by the radiologists (mass, n = 325; calcification, n = 193; architectural distortion, n = 53; asymmetry, n = 89). Error bars are 95\% Wilson CIs. Exams may contain more than one finding type.}
\label{fig:4_1_5}
\end{figure}

\begin{figure}[!htbp]
\centering
\includegraphics[width=\linewidth,height=0.82\textheight,keepaspectratio]{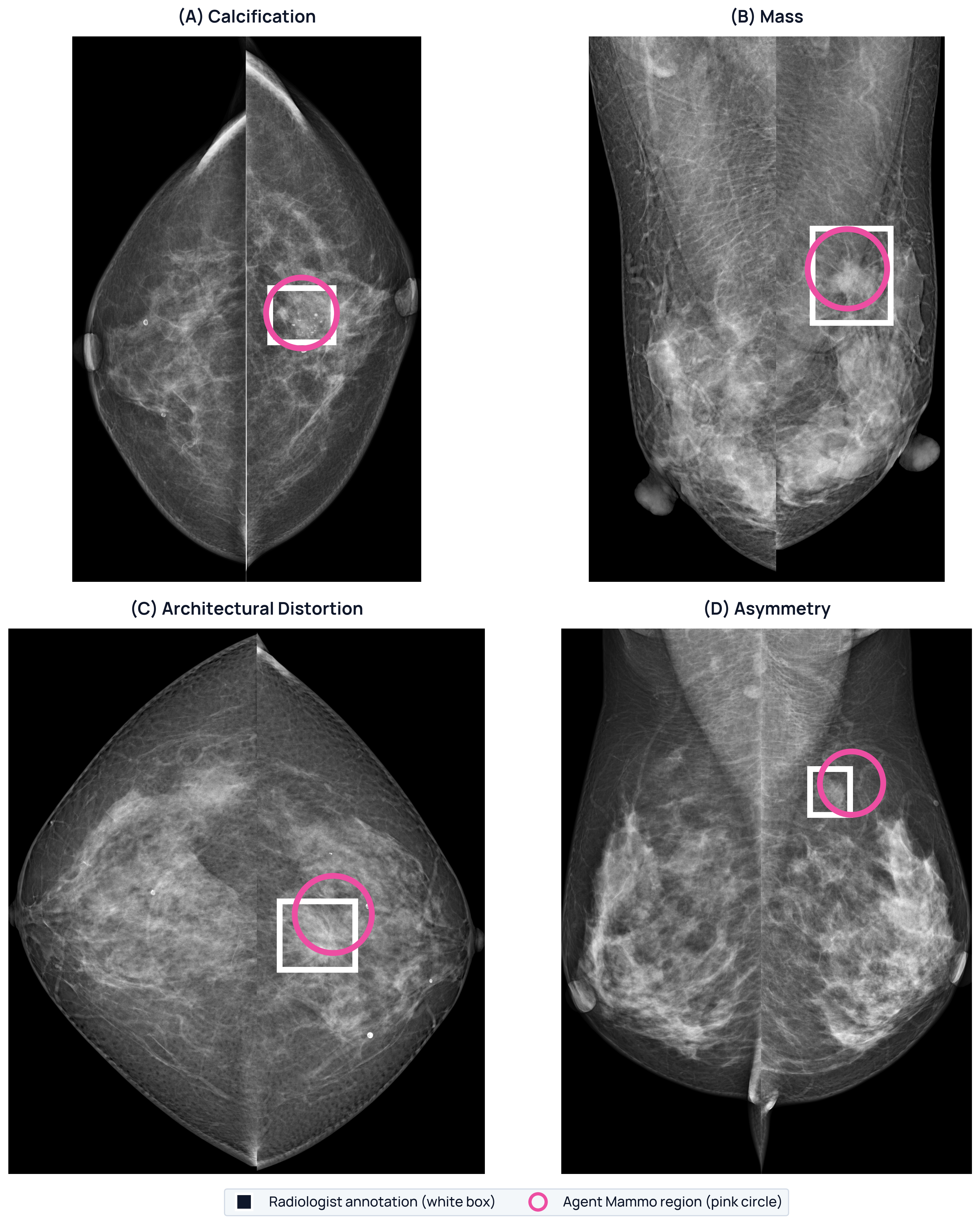}
\caption{Study M-E, VinDr-Mammo: illustrative examples of each finding type, (A) calcification, (B) mass, (C) architectural distortion and (D) asymmetry. The white box is the radiologist annotation and the pink circle is the region returned by Agent Mammo. The examples are shown for illustration only, and no spatial agreement metric was computed.}
\label{fig:4_1_6}
\end{figure}

\textbf{Detection by finding type.} Among the 481 suspicious exams, we assessed the proportion flagged by each system according to the type of finding annotated by the radiologists (mass, calcification, architectural distortion or asymmetry, including focal and global asymmetry). An exam was assigned to every type present among its annotated findings, so the categories are not mutually exclusive (325, 193, 53 and 89 exams, respectively) and a flagged exam does not imply that the region of that finding was identified. At the Triage point, Agent Mammo flagged a higher proportion of exams than Entelai Pic for every finding type, including all 193 exams with calcifications (Figure~\ref{fig:4_1_5} and Table~\ref{tab:4_1_10}). However, at the Second Reader point Entelai Pic flagged a higher proportion of exams with masses, architectural distortions and asymmetries, whereas Agent Mammo flagged a higher proportion of exams with calcifications. The confidence intervals of the architectural distortion and asymmetry groups are wide because of the small number of exams. Figure~\ref{fig:4_1_6} shows one example of each finding type for illustration; no spatial agreement metric was computed, because Agent Mammo is an exam-level classifier.

\begin{table}[htbp]
\centering
\footnotesize
\caption{Study M-E, VinDr-Mammo: exams flagged among the 481 suspicious exams, by finding type annotated by the radiologists; n/N, \% (95\% Wilson CI). Exams may contain more than one finding type.}
\label{tab:4_1_10}
\begin{tabularx}{\linewidth}{>{\raggedright\arraybackslash\hsize=0.85\hsize}X>{\raggedright\arraybackslash\hsize=1.09\hsize}X>{\raggedright\arraybackslash\hsize=1.02\hsize}X>{\raggedright\arraybackslash\hsize=1.02\hsize}X>{\raggedright\arraybackslash\hsize=1.02\hsize}X}
\toprule
\textbf{Finding type} & \textbf{Agent Mammo, Triage} & \textbf{Agent Mammo, Second Reader} & \textbf{Entelai Pic, Triage} & \textbf{Entelai Pic, Second Reader} \\
\midrule
Mass & 287/325, 88.3\% (84.4 to 91.4) & 173/325, 53.2\% (47.8 to 58.6) & 255/325, 78.5\% (73.7 to 82.6) & 194/325, 59.7\% (54.3 to 64.9) \\
Calcification & 193/193, 100.0\% (98.0 to 100.0) & 174/193, 90.2\% (85.1 to 93.6) & 188/193, 97.4\% (94.1 to 98.9) & 171/193, 88.6\% (83.3 to 92.4) \\
Architectural distortion & 44/53, 83.0\% (70.8 to 90.8) & 25/53, 47.2\% (34.4 to 60.3) & 33/53, 62.3\% (48.8 to 74.1) & 26/53, 49.1\% (36.1 to 62.1) \\
Asymmetry & 76/89, 85.4\% (76.6 to 91.3) & 45/89, 50.6\% (40.4 to 60.7) & 68/89, 76.4\% (66.6 to 84.0) & 55/89, 61.8\% (51.4 to 71.2) \\
All suspicious exams & 424/481, 88.1\% (85.0 to 90.7) & 268/481, 55.7\% (51.3 to 60.1) & 377/481, 78.4\% (74.5 to 81.8) & 297/481, 61.7\% (57.3 to 66.0) \\
\bottomrule
\end{tabularx}
\end{table}

\begin{figure}[!htbp]
\centering
\includegraphics[width=\linewidth,height=0.82\textheight,keepaspectratio]{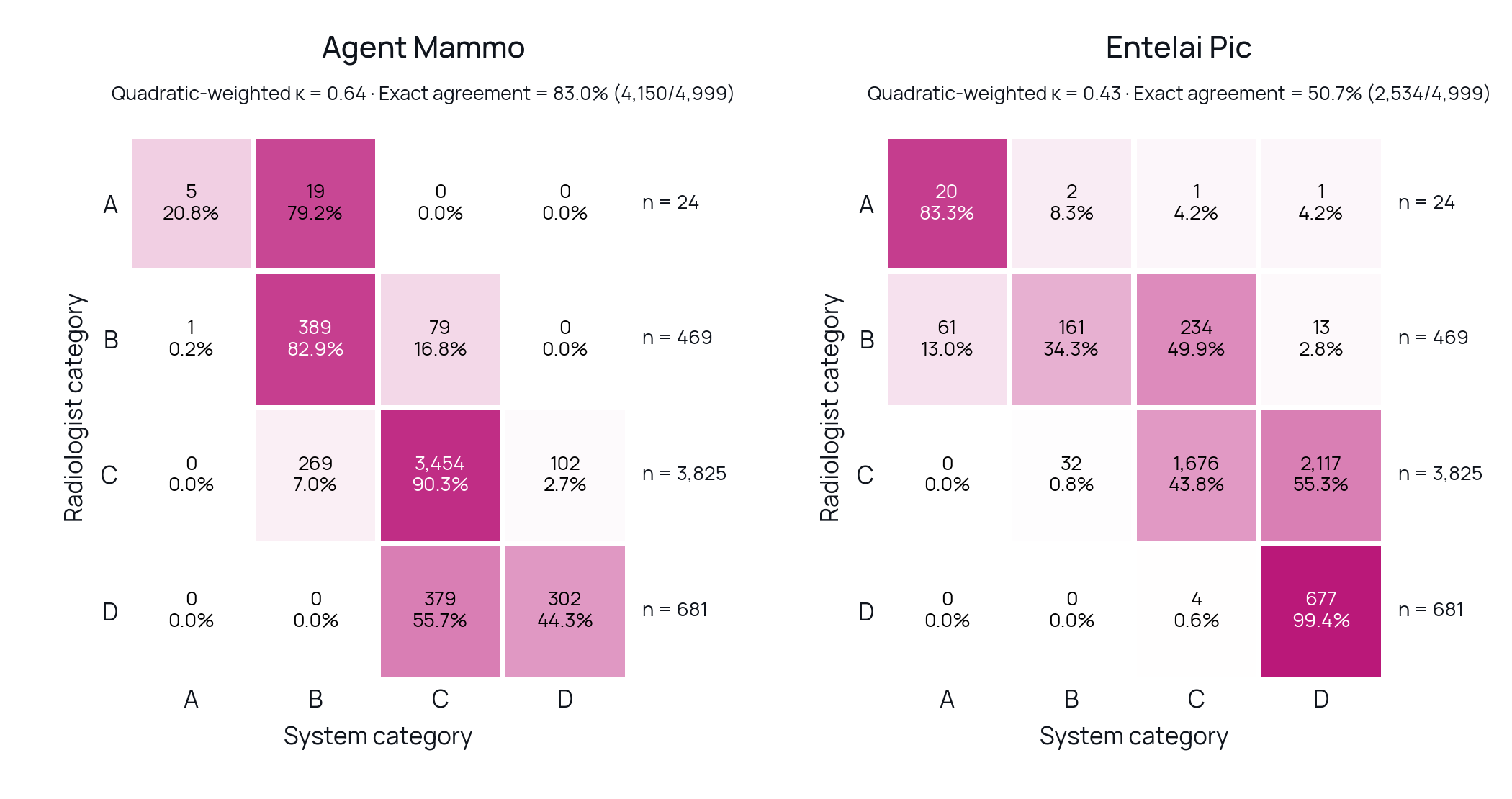}
\caption{Study M-E, VinDr-Mammo (N = 4,999): confusion matrices of the 4-tier ACR breast density category for Agent Mammo (left) and Entelai Pic (right) against the radiologists' category. Cells show counts and row percentages, and n is the number of exams in each radiologist category.}
\label{fig:4_1_7}
\end{figure}

\textbf{Breast density.} In this cohort, 4-tier ACR density agreed with the radiologists' category in 4,150 of 4,999 exams (83.0\%; 82.0 to 84.0) for Agent Mammo, against 2,534 (50.7\%; 49.3 to 52.1) for Entelai Pic. The quadratic-weighted Cohen's kappa was 0.64 (0.62 to 0.66) for Agent Mammo and 0.43 (0.41 to 0.45) for Entelai Pic (difference 0.21; 0.19 to 0.24; paired bootstrap p \textless{} 0.001), and the unweighted Cohen's kappa was 0.55 (0.52 to 0.58) and 0.21 (0.20 to 0.23), respectively. Every Agent Mammo assignment was within one ACR category of the radiologists' category (4,999 of 4,999), against 4,984 (99.7\%) for Entelai Pic. For the dense versus non-dense decision, Agent Mammo identified 94.0\% of dense exams (4,237 of 4,506; 93.3 to 94.7) and 84.0\% of non-dense exams (414 of 493; 80.5 to 86.9), whereas Entelai Pic identified 99.3\% of dense exams (4,474 of 4,506; 99.0 to 99.5) and 49.5\% of non-dense exams (244 of 493; 45.1 to 53.9). Figure~\ref{fig:4_1_7} shows the corresponding confusion matrices. It is important to consider that only 493 exams are non-dense, so the non-dense estimates are less precise than the dense ones.

\textbf{Limitations of Study M-E.} The reference is a radiologist consensus on BI-RADS, not pathology, so sensitivity and specificity measure agreement with the radiologists' suspicion and not cancer detection. The cohort comes from two hospitals in a single country and has a strong dense-tissue skew, which limits generalization to populations with different density distributions. As in the other studies, the operating points were fixed in advance, so the sensitivity and specificity values are apparent estimates, whereas the AUROC is unaffected. Furthermore, the analysis by finding type assigns each exam to every type annotated in it, so the categories overlap, and flagging an exam does not demonstrate that the specific finding was identified. The subgroup analyses by age and breast density are exploratory, and the BI-RADS 3 exams were excluded from the operating-point analysis, which should be considered when comparing these values with those of other studies.

\FloatBarrier
\subsection{Agent X-Ray}\label{sec:4_2}

This section presents the clinical validation of Agent X-Ray. Study X-A evaluates the dedicated COVID-19 pneumonia pathway in a multi-reader study with 54 physicians, and Study X-B benchmarks the 14-class cascade against three radiologists on a held-out set of CheXpert studies.

\subsubsection{Study X-A: Multi-Reader Observer Study for COVID-19 Pneumonia Triage}\label{sec:4_2_1}

Study X-A was designed to benchmark the standalone discriminative capacity of the dedicated COVID-19 pathway on an independent test set and to quantify the effect of human-machine collaboration on physician performance in acute triage scenarios~\cite{dorr2020covid}. The external test set comprised 60 chest radiographs curated for adequate quality: 20 from patients with RT-PCR confirmed COVID-19 pneumonia, 20 with non-COVID-19 pneumonia, and 20 with normal or other non-pneumonia findings. The patients were aged 20 to 80 years (29 females, 25 males, and 6 with no recorded sex). To mirror emergency department conditions, 54 physicians from referral centers in South America (49 from Argentina, 4 from Chile and 1 from Colombia) participated as readers: 23 board-certified radiologists and 31 emergency care physicians.

\begin{figure}[!htbp]
\centering
\includegraphics[width=\linewidth,height=0.82\textheight,keepaspectratio]{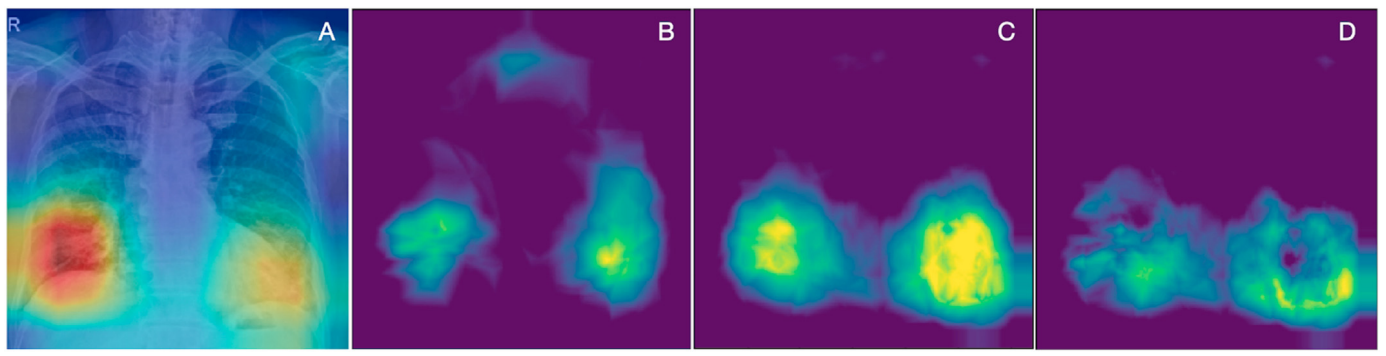}
\caption{Study X-A: class activation maps of Agent X-Ray for COVID-19 pneumonia. (A) Example activation map on a chest radiograph of the COVID-19 group. (B) Mean activation map of the non-COVID-19 pneumonia category. (C) Mean activation map of the COVID-19 pneumonia category. (D) Difference map between the COVID-19 and non-COVID-19 pneumonia categories, which depicts the lower and peripheral lung regions as the most relevant for the differentiation. Reproduced from Dorr et al. (2020).}
\label{fig:4_2_1}
\end{figure}

\textbf{Standalone performance.} On the independent test set, Agent X-Ray reached an AUROC of 0.83 for COVID-19 pneumonia, with a sensitivity of 80\% and a specificity of 80\% at its operating point (Table~\ref{tab:4_2_1}). The class activation maps indicated that the network relied mainly on the lower and peripheral lung regions, which is consistent with the radiological presentation of SARS-CoV-2 pneumonia, and did not indicate reliance on background artifacts (Figure~\ref{fig:4_2_1}).

\begin{table}[htbp]
\centering
\scriptsize
\caption{Study X-A: performance of Agent X-Ray in the independent external test set (60 chest radiographs). AUROC, area under the receiver operating characteristic curve; MAE, mean absolute error.}
\label{tab:4_2_1}
\begin{tabularx}{\linewidth}{>{\raggedright\arraybackslash\hsize=1.81\hsize}X>{\raggedright\arraybackslash\hsize=0.53\hsize}X>{\raggedright\arraybackslash\hsize=1.45\hsize}X>{\raggedright\arraybackslash\hsize=1.45\hsize}X>{\raggedright\arraybackslash\hsize=0.66\hsize}X>{\raggedright\arraybackslash\hsize=0.66\hsize}X>{\raggedright\arraybackslash\hsize=0.91\hsize}X>{\raggedright\arraybackslash\hsize=0.53\hsize}X}
\toprule
\textbf{Diagnosis} & \textbf{n} & \textbf{Sensitivity} & \textbf{Specificity} & \textbf{AUROC} & \textbf{F1 score} & \textbf{Brier score} & \textbf{MAE} \\
\midrule
COVID-19 pneumonia & 20 & 80\% & 80\% & 0.83 & 0.73 & 0.16 & 0.28 \\
Non-COVID-19 pneumonia & 20 & 60\% & 90\% & 0.88 & 0.67 & 0.14 & 0.26 \\
Other & 20 & 65\% & 83\% & 0.86 & 0.65 & 0.15 & 0.26 \\
\bottomrule
\end{tabularx}
\end{table}

\begin{figure}[!htbp]
\centering
\includegraphics[width=\linewidth,height=0.82\textheight,keepaspectratio]{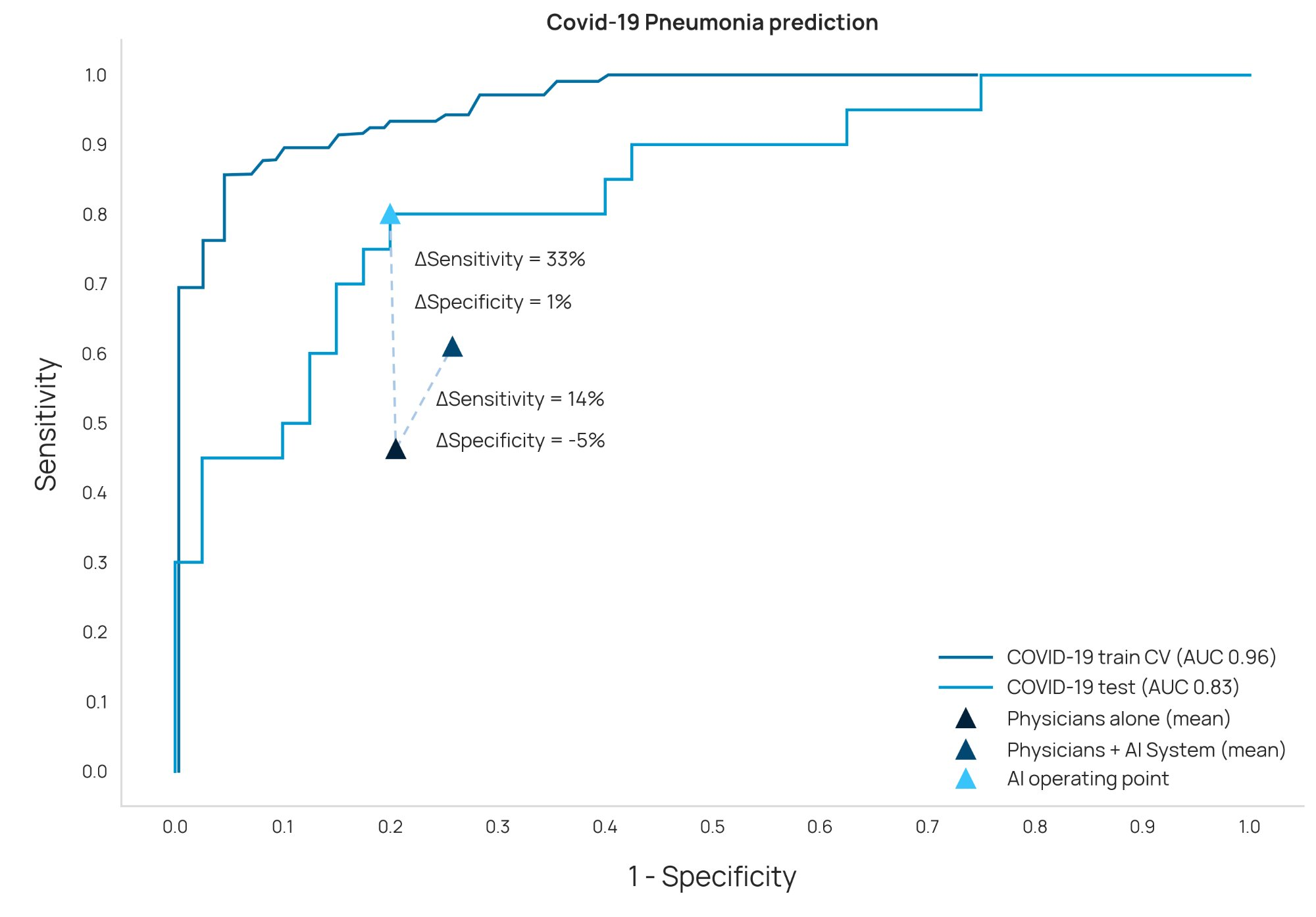}
\caption{Study X-A: ROC curves of Agent X-Ray for COVID-19 pneumonia on the training set (cross-validation) and on the independent test set. The triangles mark the operating point of Agent X-Ray and the mean sensitivity and specificity of the physicians without and with the support of Agent X-Ray. The annotated differences are absolute changes in percentage points: Agent X-Ray versus the physicians alone (sensitivity +33, specificity +1) and physicians with versus without Agent X-Ray (sensitivity +14, specificity −5). Adapted from Dorr et al. (2020).}
\label{fig:4_2_2}
\end{figure}

\textbf{Reader study.} The readers evaluated the 60 cases independently under a time limit of 20 minutes, to simulate emergency triage, and half of the cases, selected at random, were presented together with the probabilistic predictions of Agent X-Ray. Without support, the physicians had a sensitivity of 47\% and a specificity of 79\% for COVID-19 pneumonia. With the support of Agent X-Ray, the sensitivity increased to 61\% (p \textless{} 0.001), an absolute gain of 14 percentage points, whereas the specificity decreased to 74\% (p = 0.007) (Figure~\ref{fig:4_2_2}). The changes in performance did not differ significantly between radiologists and emergency care physicians, and they were not modified by the years of clinical practice of the readers~\cite{dorr2020covid}.

\textbf{Limitations of Study X-A.} The test set was small (60 radiographs, 20 per category), so the estimates of the standalone performance are imprecise, and the readers were drawn from South American referral centers, which may limit the generalization of the reader results to other settings. Furthermore, the study was conducted on a dedicated COVID-19 pathway, and the cases were curated for image quality, so the results do not describe performance on unselected radiographs.

\subsubsection{Study X-B: Held-Out CheXpert Benchmark Against Radiologists}\label{sec:4_2_2}

\begin{figure}[!htbp]
\centering
\includegraphics[width=\linewidth,height=0.82\textheight,keepaspectratio]{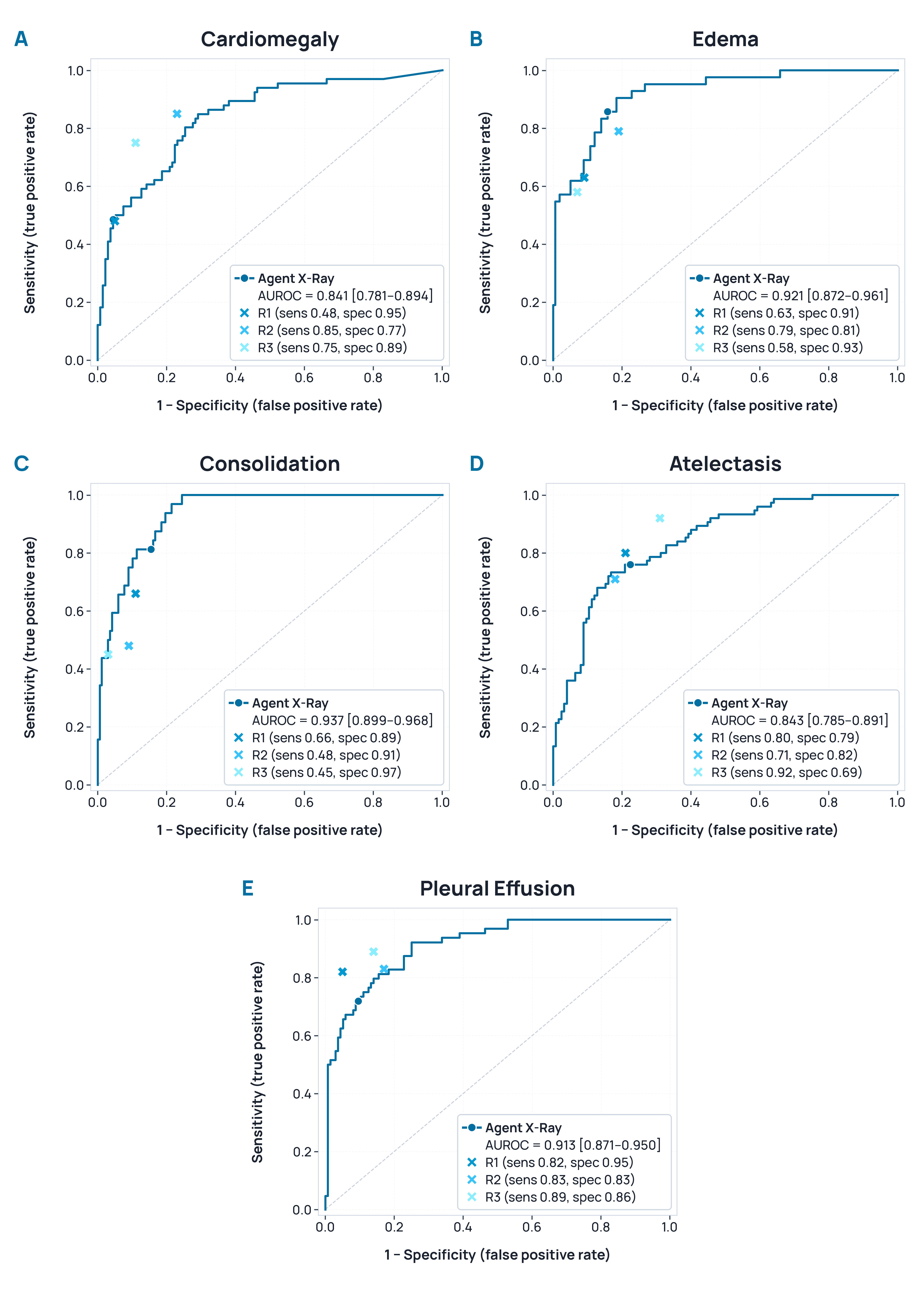}
\caption{Study X-B, CheXpert held-out set (200 studies): ROC curves of Agent X-Ray for cardiomegaly, edema, consolidation, atelectasis and pleural effusion. AUROC with 95\% CI in the legend. The dot marks the operating point of Agent X-Ray, and the crosses mark the sensitivity and specificity of the three radiologists (R1 to R3). Radiologist operating points (R1–R3) from Irvin et al. (2019).}
\label{fig:4_2_3}
\end{figure}

Study X-B evaluates the 14-class cascade of Agent X-Ray on the validation set of the CheXpert dataset~\cite{irvin2019chexpert}, which comprises 200 studies from 200 patients randomly sampled from the full dataset. The reference standard is the majority vote of the annotations of three board-certified radiologists, in which findings labeled as present or uncertain-likely were considered positive and findings labeled as absent or uncertain-unlikely were considered negative~\cite{irvin2019chexpert}. Each study was scored on its first view, as in production, and the AUROC and its 95\% CI were estimated with a percentile bootstrap (2,000 resamples of the 200 studies, seed 42, without stratification by finding; resamples containing a single class were skipped). Furthermore, three radiologists from a private clinic in Argentina (R1 to R3) read the same studies, and their sensitivity and specificity were plotted as single operating points on the ROC curves of Agent X-Ray. The number of positive studies varies widely between findings, from 116 for lung opacity to a single study for lung lesion (Table~\ref{tab:4_2_2}), and a ROC curve is only informative when both classes are sufficiently represented. Therefore, the ROC curves and the comparison with the radiologists are shown for the five findings with at least 32 positive studies that were evaluated by the radiologists (cardiomegaly, 66; edema, 42; consolidation, 32; atelectasis, 75; and pleural effusion, 64; Figure~\ref{fig:4_2_3}), whereas pneumonia (8 positive studies) and pneumothorax (6) are reported only in Table~\ref{tab:4_2_2}, where their wide intervals show how imprecise the estimates are, and lung lesion (1) was not evaluated.

\textbf{Discrimination.} The AUROC of Agent X-Ray ranged from 0.74 for enlarged cardiomediastinum to 0.94 for consolidation across the nine findings with at least six positive studies (Table~\ref{tab:4_2_2}). For the five findings shown in Figure~\ref{fig:4_2_3}, which have the largest numbers of positive studies among those read by the radiologists, the AUROC was 0.84 (95\% CI 0.78 to 0.89) for cardiomegaly, 0.92 (0.87 to 0.96) for edema, 0.94 (0.90 to 0.97) for consolidation, 0.84 (0.79 to 0.89) for atelectasis and 0.91 (0.87 to 0.95) for pleural effusion. For edema and consolidation, the operating points of the three radiologists lay on or below the ROC curve of Agent X-Ray, whereas for cardiomegaly, atelectasis and pleural effusion the operating point of at least one radiologist lay above it (Figure~\ref{fig:4_2_3}). However, a single operating point cannot be compared directly with a full ROC curve, because the radiologists and Agent X-Ray may operate at different trade-offs between sensitivity and specificity. For pneumonia (8 positive studies) and pneumothorax (6), the confidence intervals are wide and, because resamples with a single class were skipped, they may be distorted. Lung lesion had a single positive study, so its AUROC was not estimated.

\begin{table}[htbp]
\centering
\footnotesize
\caption{Study X-B: AUROC of Agent X-Ray (95\% bootstrap CI) by finding in the 200 CheXpert validation studies. Lung lesion (1 positive study) is excluded.}
\label{tab:4_2_2}
\begin{tabularx}{\linewidth}{>{\raggedright\arraybackslash\hsize=1.31\hsize}X>{\raggedright\arraybackslash\hsize=0.77\hsize}X>{\raggedright\arraybackslash\hsize=0.92\hsize}X}
\toprule
\textbf{Finding} & \textbf{Positive studies} & \textbf{AUROC (95\% CI)} \\
\midrule
Cardiomegaly & 66 & 0.84 (0.78 to 0.89) \\
Edema & 42 & 0.92 (0.87 to 0.96) \\
Consolidation & 32 & 0.94 (0.90 to 0.97) \\
Atelectasis & 75 & 0.84 (0.79 to 0.89) \\
Pleural effusion & 64 & 0.91 (0.87 to 0.95) \\
Enlarged cardiomediastinum & 105 & 0.74 (0.67 to 0.81) \\
Lung opacity & 116 & 0.89 (0.85 to 0.94) \\
Pneumonia & 8 & 0.82 (0.67 to 0.93) \\
Pneumothorax & 6 & 0.93 (0.86 to 0.98) \\
\bottomrule
\end{tabularx}
\end{table}

\textbf{Limitations of Study X-B.} The validation set contains only 200 studies, so most findings have few positive studies and the confidence intervals are wide, and three readers from a single private clinic cannot characterize the variability between radiologists. Furthermore, the reference standard is a majority vote of three radiologists in which uncertain annotations were binarised, and Agent X-Ray was evaluated on a single view per study.

\FloatBarrier
\subsection{Agent Neuro}\label{sec:4_3}

This section presents the technical and clinical validation of the Agent Neuro framework, encompassing both its tissue parcellation and demyelinating lesion segmentation modules. Evaluation was conducted across seven complementary studies spanning multi-center cohorts, cross-scanner repeatability trials, open challenge benchmarks, and clinical utility assessments. This includes: (1) a cross-sectional volumetric agreement study against established legacy software in healthy controls (Study N-A), (2) a multi-scanner volumetric robustness and test-retest repeatability trial (Study N-B), (3) an anatomical spatial precision evaluation against manual expert subcortical ground truths and lesion-filling ablation (Study N-C), (4) a multi-center generalization benchmark for MS lesion segmentation across real-world and challenge cohorts (Study N-D), (5) a cross-scanner lesion segmentation robustness trial (Study N-E), (6) a real-world prevalence study of occult atrophy in newly diagnosed MS patients (Study N-F), and (7) a clinical survey assessing the impact of automated atrophy reports on specialist decision-making and therapy escalation (Study N-G). Table~\ref{tab:4_3_1} summarizes the population, scanners and reference standard of each study.

Studies N-A to N-G were conducted before the Agent One platform, with the software then released as Entelai Pic~\cite{chaves2021brain,chaves2024lesion,chaves2024atrophy}. Agent Neuro uses the same parcellation and lesion segmentation networks, preprocessing and normative database as those versions; the changes concern the report layout and the integration into the Agent One platform.

\begin{table}[htbp]
\centering
\footnotesize
\caption{Overview of the Agent Neuro studies (N-A to N-G): populations, scanners, analyzed samples and reference standards.}
\label{tab:4_3_1}
\begin{tabularx}{\linewidth}{>{\raggedright\arraybackslash\hsize=0.52\hsize}X>{\raggedright\arraybackslash\hsize=1.10\hsize}X>{\raggedright\arraybackslash\hsize=1.10\hsize}X>{\raggedright\arraybackslash\hsize=1.10\hsize}X>{\raggedright\arraybackslash\hsize=1.10\hsize}X>{\raggedright\arraybackslash\hsize=1.10\hsize}X}
\toprule
\textbf{Study} & \textbf{Population} & \textbf{Origin} & \textbf{System} & \textbf{Analyzed (N)} & \textbf{Reference standard} \\
\midrule
N-A & Healthy adults & Argentina & Philips Achieva 1.5 T; GE Discovery 750 3.0 T & 16 subjects & FreeSurfer \\
N-B & Same healthy adults (test-retest) & Argentina & Philips Achieva 1.5 T; GE Discovery 750 3.0 T & 16 subjects (64 scans) & Test-retest repeatability (coefficient of variation); FreeSurfer \\
N-C & Patients with MS & Argentina (20), Latin America (18), MICCAI 2016 MSSEG challenge (53) & Philips Achieva 1.5 T; GE Discovery 750 3.0 T & 10 (manual subcortical segmentation); 91 (lesion inpainting) & Manual segmentation of the right thalamus and hippocampus; FreeSurfer \\
N-D & Patients with MS & Latin America (20 internal, 18 external); MICCAI 2016 MSSEG challenge (49) & GE Discovery 750 3.0 T; Siemens Magnetom Prisma 3.0 T; Siemens Verio 3.0 T, GE Discovery 750 3.0 T, Siemens Aera 1.5 T and Philips Ingenia 3.0 T (challenge) & 87 & Manual lesion segmentations; nicMSlesions, LPA and LGA as comparators \\
N-E & Patients with MS (prospective) & Fleni, Argentina & Philips Achieva 1.5 T; GE Discovery 750 3.0 T & 6 patients (24 scans) & Test-retest agreement (Dice coefficient, coefficient of variation) \\
N-F & Treatment-naïve patients with newly diagnosed relapsing-remitting MS & Fleni, Argentina & Philips Achieva 1.5 T; GE Discovery 750 3.0 T & 166 & Normative database (2,653 subjects), 5th percentile \\
N-G & MS neurologists (4 clinical vignettes, 2 sessions, 1-month washout) & Fleni, Argentina & Not applicable & 21 neurologists & Decisions without versus with the Agent Neuro report \\
\bottomrule
\end{tabularx}
\end{table}

\subsubsection{Technical Validation of the Volumetry Protocol}\label{sec:4_3_1}

\paragraph{Study N-A: Baseline Volumetric Concordance~\cite{chaves2021brain}}\label{sec:4_3_1_1}

To establish the baseline precision and cross-platform robustness of the 3D CNN parcellation engine, Agent Neuro (evaluated as Entelai Pic v2) was compared with three widely used neuroimaging software packages: FreeSurfer (v6.0.0, used as the reference)~\cite{fischl2002freesurfer}, the Computational Anatomy Toolbox 12 (CAT12 v12.5)~\cite{gaser2024cat} and the FMRIB Software Library (FSL v5.0.9)~\cite{jenkinson2012fsl}. The prospective study was approved by the institutional review board and ethics committee, was conducted in accordance with the Declaration of Helsinki, and all participants provided written informed consent. The cohort comprised 16 healthy adults (8 females and 8 males; age 25 to 37 years, mean 30.4 ± 2.9 years) with no history of neurological or psychiatric disease.

Volumes and binary segmentations were obtained for the whole-brain parenchyma, white matter (WM), gray matter (GM) and cerebrospinal fluid (CSF). Three analyses were performed:

\begin{itemize}
\item
  \textbf{Volumetric correlation:} intraclass correlation coefficients (ICC) were computed with a two-way mixed-effects model~\cite{koo2016icc} to assess consistency and absolute agreement between software packages.
\item
  \textbf{Volumetric measurement agreement:} Bland--Altman plots~\cite{bland1986} were generated, using the mean of the paired measurements as the reference, to visualize systematic offsets, bias and 95\% limits of agreement relative to FreeSurfer.
\item
  \textbf{Voxelwise spatial overlap:} spatial agreement was quantified with the Dice similarity coefficient (DSC)~\cite{dice1945} against FreeSurfer masks that were visually audited, corrected and confirmed by an experienced neuroradiologist.
\end{itemize}

All statistical analyses were performed in STATA (version 14), using the Kruskal--Wallis rank test followed by post hoc paired comparisons with the Wilcoxon rank-sum test; statistical significance was defined as p \textless{} 0.05.

\subparagraph*{Volumetric Correlation and Measurement Agreement}

\begin{figure}[!htbp]
\centering
\includegraphics[width=\linewidth,height=0.82\textheight,keepaspectratio]{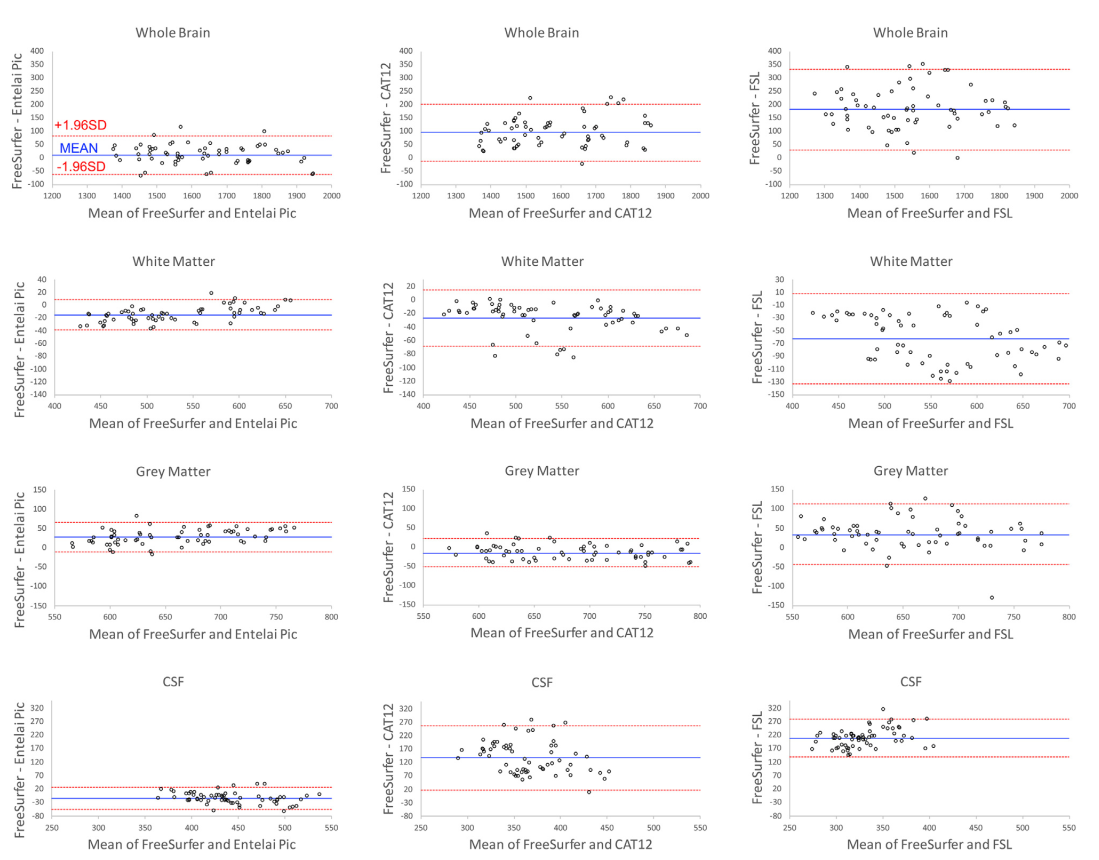}
\caption{Study N-A: Bland--Altman plots of the agreement between the volumes measured by Agent Neuro (first column), CAT12 (second column) and FSL (third column) and those measured by FreeSurfer. Whole brain (first row), WM (second row), GM (third row) and CSF (fourth row). Adapted from Chaves et al. (2021).}
\label{fig:4_3_1}
\end{figure}

The whole-brain ICC with FreeSurfer was 0.96 (95\% CI 0.94 to 0.97) for Agent Neuro, 0.92 (0.88 to 0.96) for CAT12 and 0.87 (0.79 to 0.91) for FSL (Table~\ref{tab:4_3_2}). For WM, the ICC was 0.96 (0.53 to 0.99) for Agent Neuro, 0.88 (0.24 to 0.97) for CAT12 and 0.65 (−0.07 to 0.87) for FSL. For GM, it was 0.84 (0.38 to 0.94) for Agent Neuro, 0.92 (0.74 to 0.96) for CAT12 and 0.69 (0.23 to 0.87) for FSL. For CSF, the ICC was 0.84 (0.61 to 0.92) for Agent Neuro, 0.04 (−0.04 to 0.15) for CAT12 and 0.02 (−0.01 to 0.15) for FSL, so the agreement of CAT12 and FSL with FreeSurfer was close to zero for this compartment, which the original study attributed to partial volume effects. In the Bland--Altman plots against FreeSurfer, Agent Neuro showed narrower limits of agreement and a smaller systematic bias than CAT12 and FSL (Figure~\ref{fig:4_3_1}).

\begin{table}[htbp]
\centering
\footnotesize
\caption{Study N-A: Volumetric correlation (ICC with 95\% CI) relative to FreeSurfer.}
\label{tab:4_3_2}
\begin{tabularx}{\linewidth}{>{\raggedright\arraybackslash\hsize=1.19\hsize}X>{\raggedright\arraybackslash\hsize=0.90\hsize}X>{\raggedright\arraybackslash\hsize=0.95\hsize}X>{\raggedright\arraybackslash\hsize=0.95\hsize}X}
\toprule
\textbf{Tissue class} & \textbf{Agent Neuro} & \textbf{CAT12} & \textbf{FSL} \\
\midrule
Whole brain & 0.96 (0.94 to 0.97) & 0.92 (0.88 to 0.96) & 0.87 (0.79 to 0.91) \\
White matter (WM) & 0.96 (0.53 to 0.99) & 0.88 (0.24 to 0.97) & 0.65 (−0.07 to 0.87) \\
Gray matter (GM) & 0.84 (0.38 to 0.94) & 0.92 (0.74 to 0.96) & 0.69 (0.23 to 0.87) \\
Cerebrospinal fluid (CSF) & 0.84 (0.61 to 0.92) & 0.04 (−0.04 to 0.15) & 0.02 (−0.01 to 0.15) \\
\bottomrule
\end{tabularx}
\end{table}

\subparagraph*{Voxelwise Spatial Overlap}

Against the audited FreeSurfer masks, the mean DSC of Agent Neuro was 0.92 (range 0.89 to 0.94) for WM, 0.86 (0.82 to 0.88) for GM and 0.74 (0.69 to 0.80) for CSF (Table~\ref{tab:4_3_3}). The corresponding values were 0.90 (0.88 to 0.92), 0.86 (0.83 to 0.88) and 0.64 (0.55 to 0.72) for CAT12, and 0.85 (0.77 to 0.90), 0.79 (0.72 to 0.84) and 0.54 (0.45 to 0.61) for FSL.

\begin{table}[htbp]
\centering
\footnotesize
\caption{Study N-A: Mean spatial agreement (Dice similarity coefficient, range) with FreeSurfer.}
\label{tab:4_3_3}
\begin{tabularx}{\linewidth}{>{\raggedright\arraybackslash\hsize=1.22\hsize}X>{\raggedright\arraybackslash\hsize=0.93\hsize}X>{\raggedright\arraybackslash\hsize=0.93\hsize}X>{\raggedright\arraybackslash\hsize=0.93\hsize}X}
\toprule
\textbf{Tissue class} & \textbf{Agent Neuro} & \textbf{CAT12} & \textbf{FSL} \\
\midrule
White matter (WM) & 0.92 (0.89 to 0.94) & 0.90 (0.88 to 0.92) & 0.85 (0.77 to 0.90) \\
Gray matter (GM) & 0.86 (0.82 to 0.88) & 0.86 (0.83 to 0.88) & 0.79 (0.72 to 0.84) \\
Cerebrospinal fluid (CSF) & 0.74 (0.69 to 0.80) & 0.64 (0.55 to 0.72) & 0.54 (0.45 to 0.61) \\
\bottomrule
\end{tabularx}
\end{table}

To characterize the anatomical distribution of the parcellation errors, difference maps were registered to a common reference space to show voxelwise under-segmentation (missing tissue, blue) and over-segmentation (excess tissue, red). Convexal subarachnoid CSF was difficult to segment for all packages. However, CAT12 and FSL showed more pronounced under-segmentation along the peripheral subarachnoid convexity, and their GM error maps showed larger boundary discrepancies in deep subcortical structures (striatum, thalami and mesencephalon), whereas the error maps of Agent Neuro showed less bias in these regions and preserved the margins of the subcortical nuclei (Figures 4.3.4 and 4.3.5).

\begin{figure}[!htbp]
\centering
\includegraphics[width=\linewidth,height=0.82\textheight,keepaspectratio]{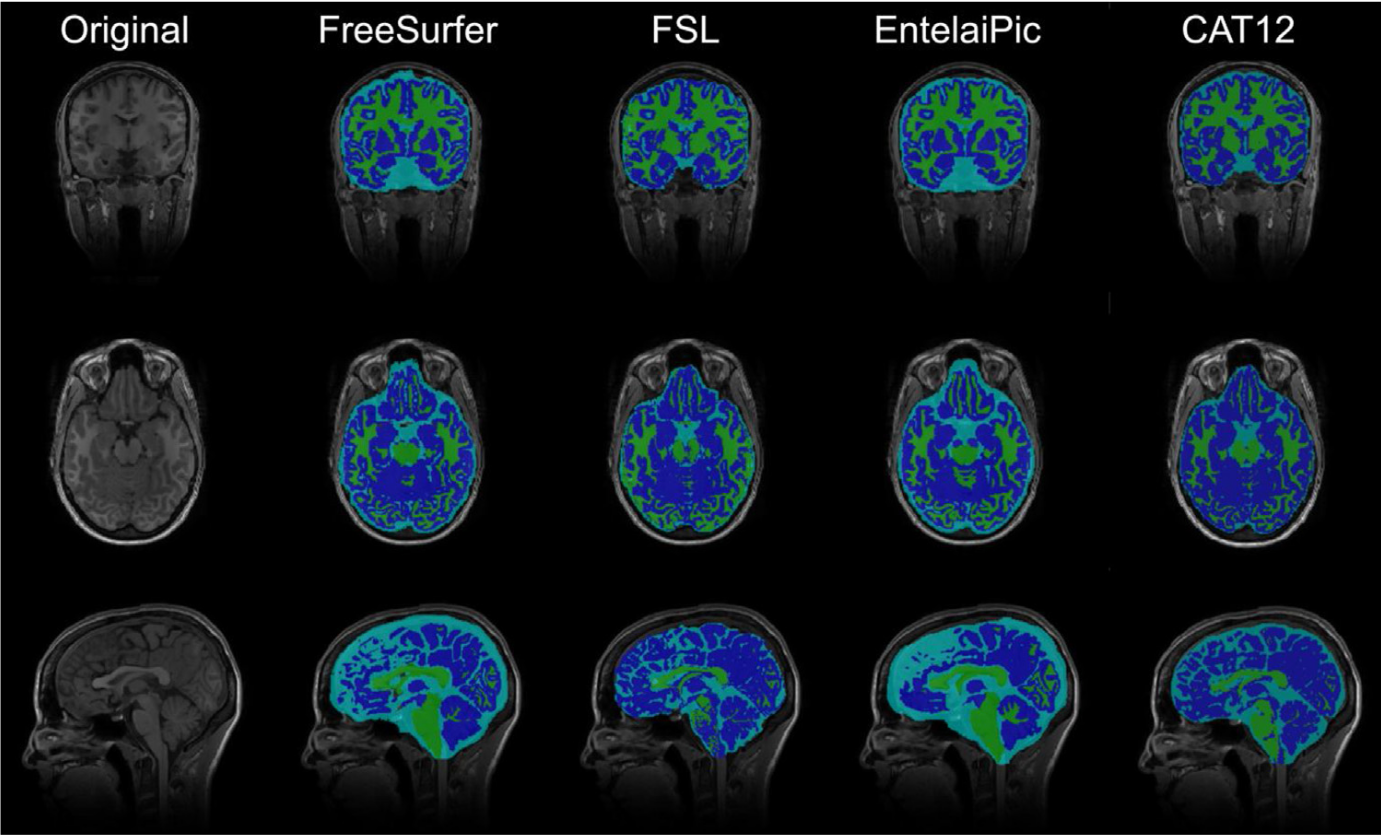}
\caption{Study N-A: Original 3D T1-weighted images and segmentation masks of one subject obtained with FreeSurfer, FSL, Agent Neuro and CAT12. Coronal (top row), axial (middle row) and sagittal (bottom row) images are shown. The color-coded segmentations show WM (green), GM (blue) and CSF (teal). Adapted from Chaves et al. (2021).}
\label{fig:4_3_2}
\end{figure}

\begin{figure}[!htbp]
\centering
\includegraphics[width=\linewidth,height=0.82\textheight,keepaspectratio]{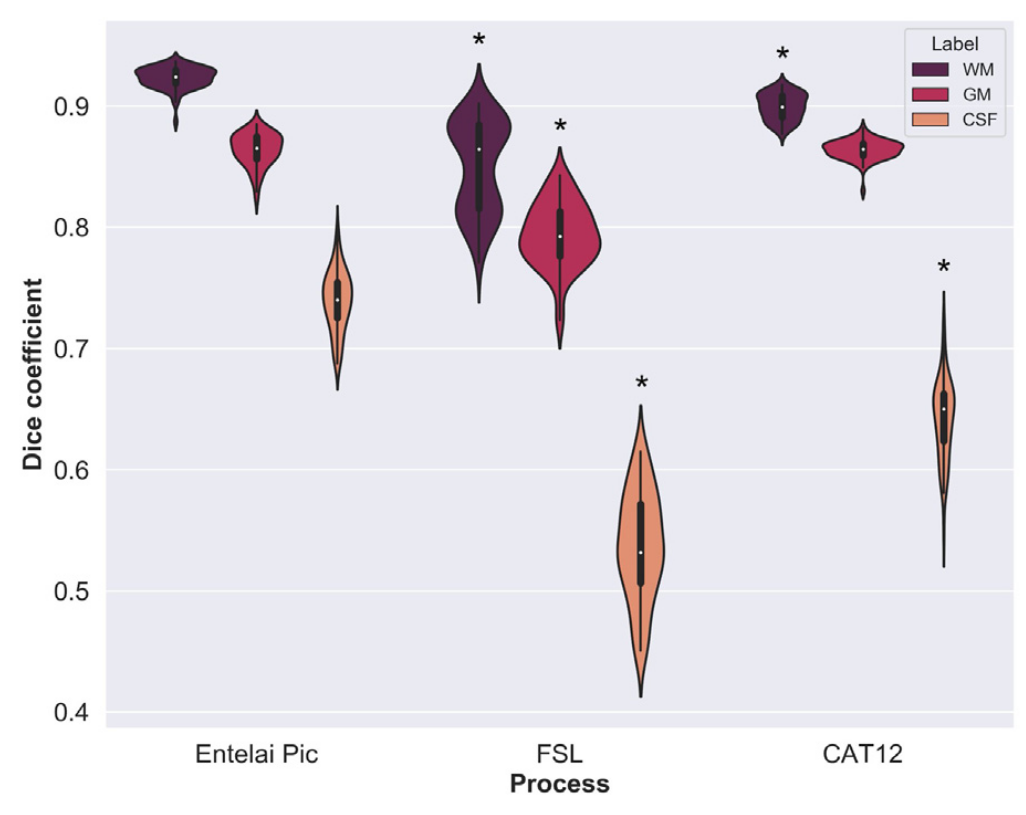}
\caption{Study N-A: Distribution of the Dice coefficients for each method and tissue type, shown as violin plots. For every method, WM Dice \textgreater{} GM Dice \textgreater{} CSF Dice. Statistically significant differences with FreeSurfer (p \textless{} 0.05) are marked with an asterisk (*). Adapted from Chaves et al. (2021).}
\label{fig:4_3_3}
\end{figure}

\begin{figure}[!htbp]
\centering
\includegraphics[width=\linewidth,height=0.82\textheight,keepaspectratio]{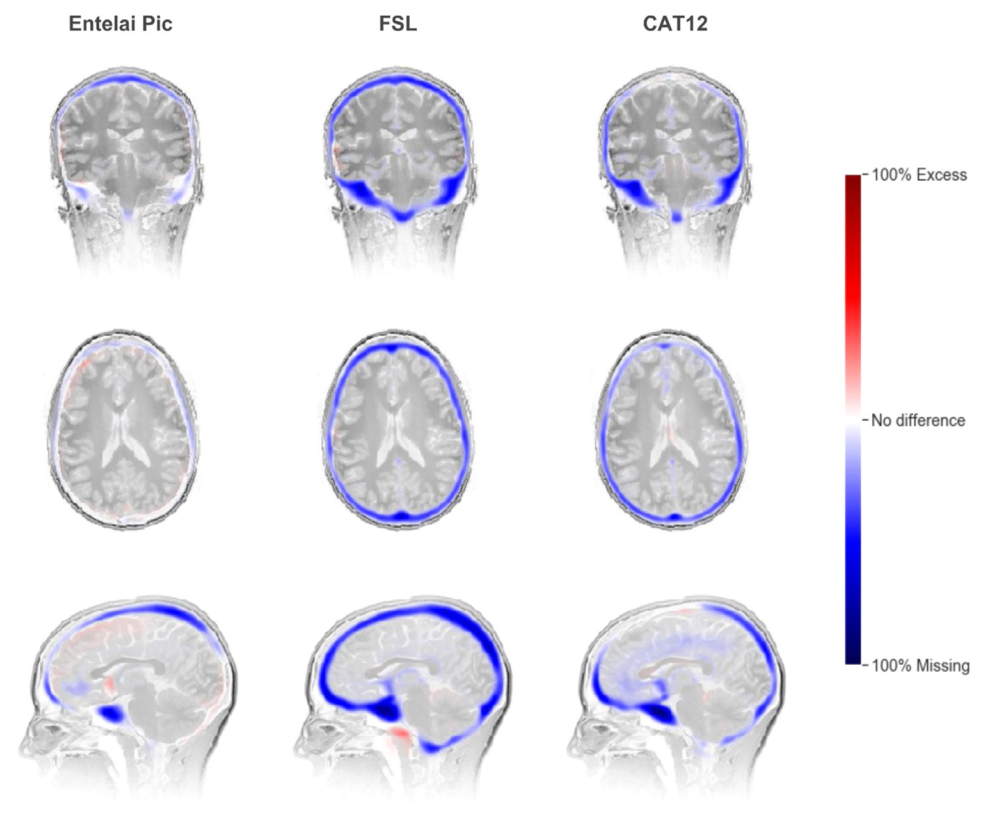}
\caption{Study N-A: Average differences in the CSF segmentations of the three methods with respect to FreeSurfer (coronal, axial and sagittal slices). Each voxel is colored according to the average discrepancy between the segmentation of each method and the reference (FreeSurfer). Voxels where the method tends to under-segment (voxels that are not labeled as CSF and should be) are blue, and voxels segmented as CSF that should have been labeled otherwise are red. Difference maps for all sessions were registered to a reference image (the first session of the first subject) before averaging. Each method has a distinct error pattern, although some areas are problematic for all three. Adapted from Chaves et al. (2021).}
\label{fig:4_3_4}
\end{figure}

\begin{figure}[!htbp]
\centering
\includegraphics[width=\linewidth,height=0.82\textheight,keepaspectratio]{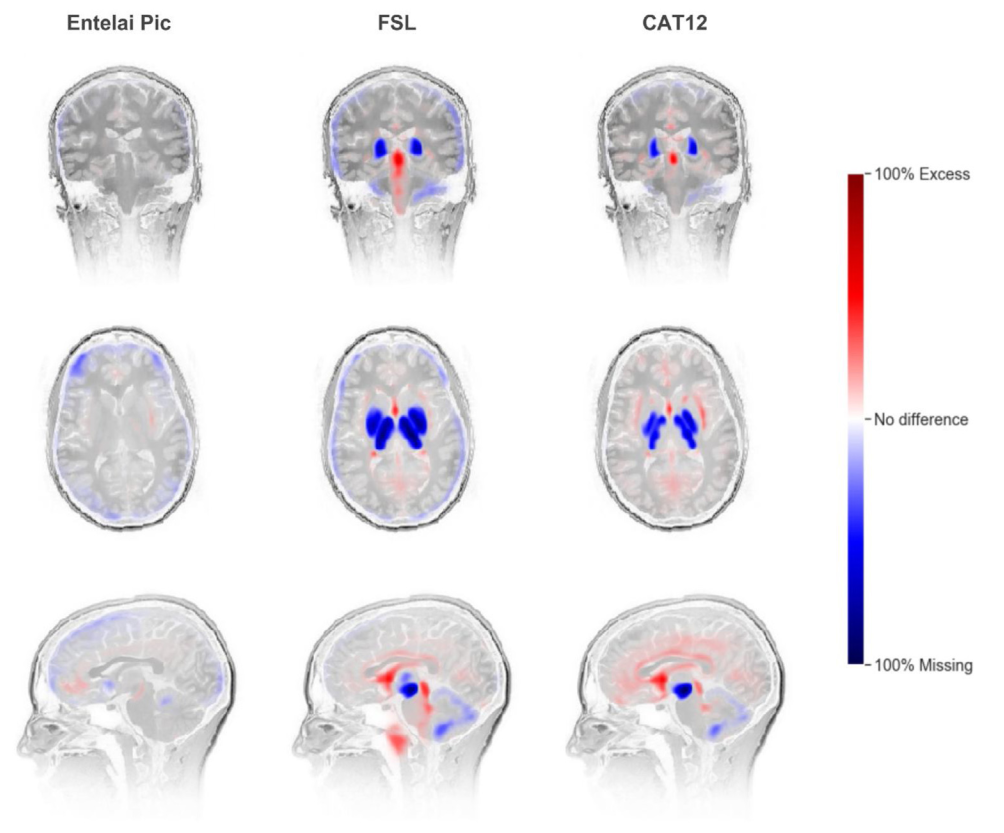}
\caption{Study N-A: Average differences in the GM segmentations of the three methods with respect to FreeSurfer (coronal, axial and sagittal slices). Voxels where the method tends to under-segment (voxels that are not labeled as GM and should be) are blue, and voxels segmented as GM that should have been labeled otherwise are red. Difference maps for all sessions were registered to a reference image (the first session of the first subject) before averaging. Some areas are problematic for FSL and CAT12. Adapted from Chaves et al. (2021).}
\label{fig:4_3_5}
\end{figure}

Post-processing runtimes were recorded on a standardized cloud computing node (Amazon Web Services g4dn.2xlarge instance with an NVIDIA T4 GPU). Agent Neuro completed skull stripping and multi-class whole-brain tissue segmentation in 5.0 ± 0.5 min per case. The CPU-bound packages required longer: FreeSurfer averaged 80 ± 10 min (up to 480 min for unaccelerated recon-all), CAT12 40 ± 2 min and FSL FAST 15 ± 1 min.

\paragraph{Study N-B: Multi-Scanner Volumetric Robustness~\cite{chaves2021brain}}\label{sec:4_3_1_2}

To evaluate the stability and repeatability of the volumetric outputs across scanners, the 16 healthy volunteers of Study N-A underwent a structured test-retest protocol. Every subject had four unenhanced 3D T1-weighted acquisitions on two MRI systems (a Philips Achieva 1.5 T and a GE Discovery 750 3.0 T) in two imaging sessions. The cohort was divided into two scanning pathways to assess intra-scanner and inter-scanner variation:

\begin{itemize}
\item
  Group A (n = 9): subjects were scanned twice consecutively on the same scanner on Day 1 and twice consecutively on the other scanner on Day 2.
\item
  Group B (n = 7): subjects were scanned once on each scanner sequentially on Day 1 and once on each scanner sequentially on Day 2.
\end{itemize}

Same-day acquisitions were separated by 30 to 60 minutes, during which the subjects stayed in the MRI facility, and different-day sessions were separated by 1 to 3 weeks. The acquisition parameters were:

\begin{itemize}
\item
  Philips Achieva 1.5 T: field of view 256 mm², repetition time 7.14 ms, echo time 3.4 ms, flip angle 8°, reconstructed voxel size 0.7 × 0.7 × 1.2 mm³.
\item
  GE Discovery 750 3.0 T: field of view 250 mm², repetition time 8.19 ms, echo time 3.2 ms, flip angle 12°, reconstructed voxel size 1 × 1 × 1.2 mm³.
\end{itemize}

Repeatability and reproducibility were quantified with the within-subject coefficient of variation ($\mathrm{CV}=\sigma/\mu\times 100$) under four conditions: same-day same-scanner (SDSS), different-day same-scanner (DDSS), same-day different-scanner (SDDS) and different-day different-scanner (DDDS).

\subparagraph*{Cross-Scanner Volumetric Robustness and Repeatability}

Across all packages, the CV was lower for same-scanner acquisitions (SDSS and DDSS; range 0.31 to 2.70\%) than for different-scanner acquisitions (SDDS and DDDS; range 2.75 to 5.49\%; p \textless{} 0.0001), which the original study attributed to differences in contrast-to-noise ratio between 1.5 T and 3.0 T systems. For same-scanner acquisitions, the CV of Agent Neuro (mean 1.07\%, range 0.20 to 3.13\%) was similar to that of FreeSurfer (mean 1.05\%, range 0.21 to 3.20\%; p = 0.86). For different-scanner acquisitions, the overall CV was 3.84\% (range 2.49 to 5.91\%) for Agent Neuro and 3.84\% (2.62 to 5.13\%) for FreeSurfer (p = 0.96). For GM, the CV of Agent Neuro was lower than that of FreeSurfer on different-scanner acquisitions (SDDS: mean 1.48\% versus 3.48\%, p = 0.001; DDDS: mean 2.02\% versus 3.64\%, p = 0.0013). Table~\ref{tab:4_3_4} gives the global CV across all sessions for each package.

\begin{table}[htbp]
\centering
\footnotesize
\caption{Study N-B: Global within-subject coefficient of variation (mean \%, range) across all sessions.}
\label{tab:4_3_4}
\begin{tabularx}{\linewidth}{>{\raggedright\arraybackslash\hsize=1.20\hsize}X>{\raggedright\arraybackslash\hsize=0.96\hsize}X>{\raggedright\arraybackslash\hsize=0.91\hsize}X>{\raggedright\arraybackslash\hsize=0.96\hsize}X>{\raggedright\arraybackslash\hsize=0.96\hsize}X}
\toprule
\textbf{Tissue class} & \textbf{FreeSurfer} & \textbf{Agent Neuro} & \textbf{CAT12} & \textbf{FSL} \\
\midrule
Whole brain & 1.50 (0.01 to 5.66) & 1.99 (0.01 to 6.38) & 0.57 (0.00 to 2.71) & 4.14 (0.27 to 13.85) \\
Gray matter (GM) & 1.64 (0.01 to 6.75) & 1.19 (0.00 to 4.48) & 2.63 (0.00 to 10.89) & 4.28 (0.01 to 17.88) \\
White matter (WM) & 1.77 (0.01 to 5.41) & 1.82 (0.00 to 6.03) & 2.60 (0.00 to 12.10) & 4.90 (0.12 to 16.06) \\
Cerebrospinal fluid (CSF) & 3.13 (0.06 to 12.12) & 3.00 (0.01 to 8.95) & 9.68 (0.00 to 32.26) & 5.81 (0.06 to 16.07) \\
\bottomrule
\end{tabularx}
\end{table}

\begin{figure}[!htbp]
\centering
\includegraphics[width=\linewidth,height=0.82\textheight,keepaspectratio]{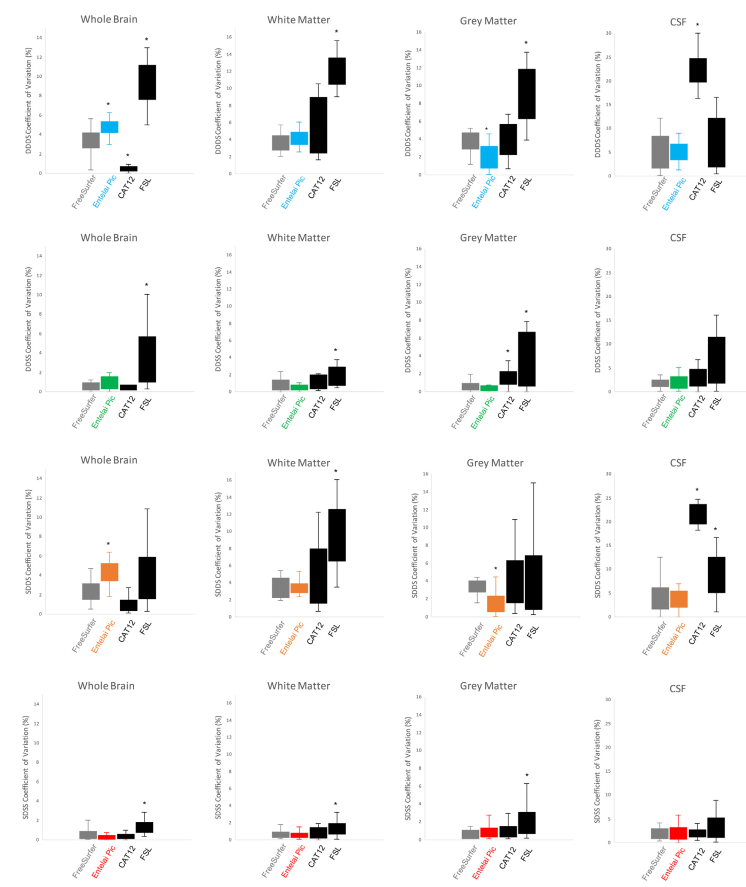}
\caption{Study N-B: Box-and-whisker plots of the CV: different-day different-scanner, DDDS (first row); different-day same-scanner, DDSS (second row); same-day different-scanner, SDDS (third row); and same-day same-scanner, SDSS (fourth row). CV for the whole brain (first column), WM (second column), GM (third column) and CSF (fourth column). Statistically significant differences with FreeSurfer (p \textless{} 0.05) are marked with an asterisk (*). Adapted from Chaves et al. (2021).}
\label{fig:4_3_6}
\end{figure}

\paragraph{Study N-C: Subcortical Precision and Lesion Inpainting~\cite{chaves2024atrophy}}\label{sec:4_3_1_3}

To verify the anatomical precision of the engine in subcortical structures relevant for tracking neurodegeneration, and to evaluate the effect of automated T1 lesion inpainting on tissue classification, a two-part validation study was conducted.

\begin{itemize}
\item
  Subcortical manual validation: an experienced neuroradiologist manually segmented the right thalamus and right hippocampus of 10 patients with MS on 3D T1-weighted images using ITK-SNAP (version 4.0)~\cite{yushkevich2006itksnap}. The outputs of Agent Neuro and FreeSurfer were evaluated against these manual masks.
\item
  Lesion inpainting ablation: 91 patients with MS were processed under two conditions, native parcellation (without lesion filling) and inpainted parcellation (with automated lesion filling before tissue extraction). The cohort included 20 subjects from an internal clinical center in Argentina, 18 subjects from an external clinical center in Latin America and 53 subjects from the publicly available European multicenter cohort of the MICCAI 2016 MSSEG challenge~\cite{commowick2018msseg}.
\end{itemize}

\subparagraph*{Subcortical Spatial Precision}

\begin{figure}[!htbp]
\centering
\includegraphics[width=\linewidth,height=0.82\textheight,keepaspectratio]{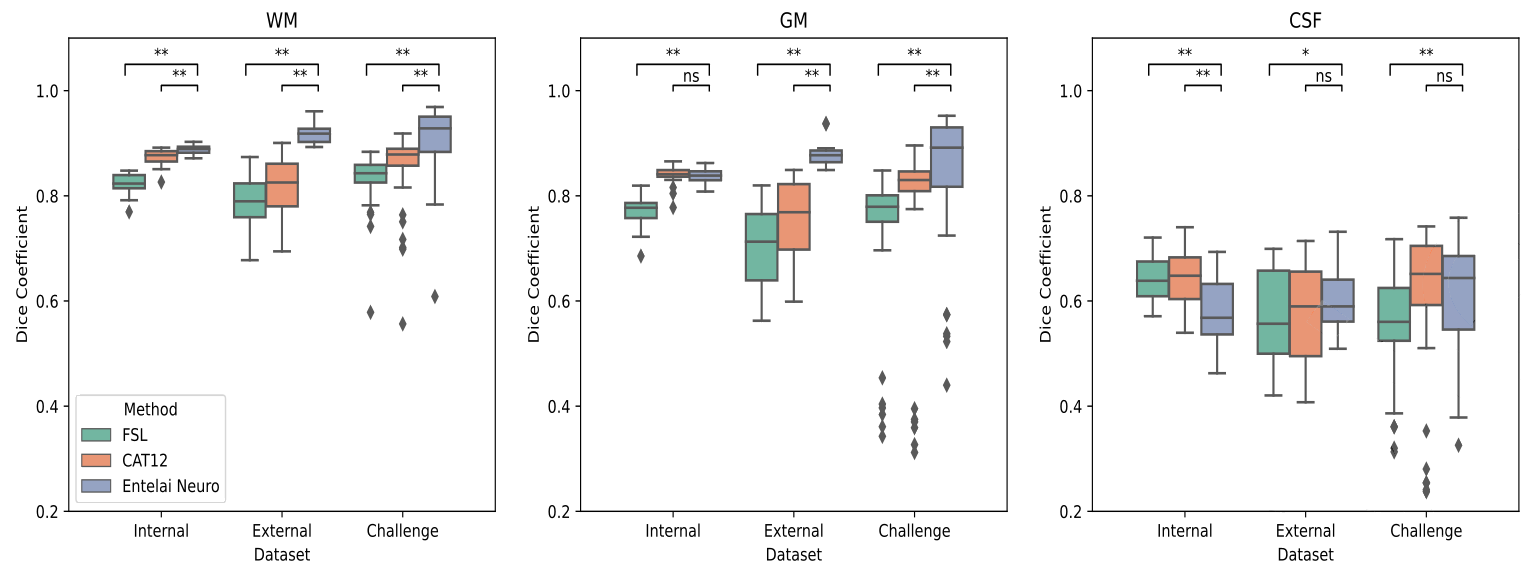}
\caption{Study N-C: DC in the main brain tissues obtained with FSL, CAT12 and Agent Neuro, using FreeSurfer as reference. * and ** denote p \textless{} 0.05 and p \textless{} 0.001, respectively, and ns denotes a non-significant difference. WM: white matter; GM: gray matter; CSF: cerebrospinal fluid. Adapted from Chaves et al. (2023).}
\label{fig:4_3_7}
\end{figure}

\begin{figure}[!htbp]
\centering
\includegraphics[width=\linewidth,height=0.82\textheight,keepaspectratio]{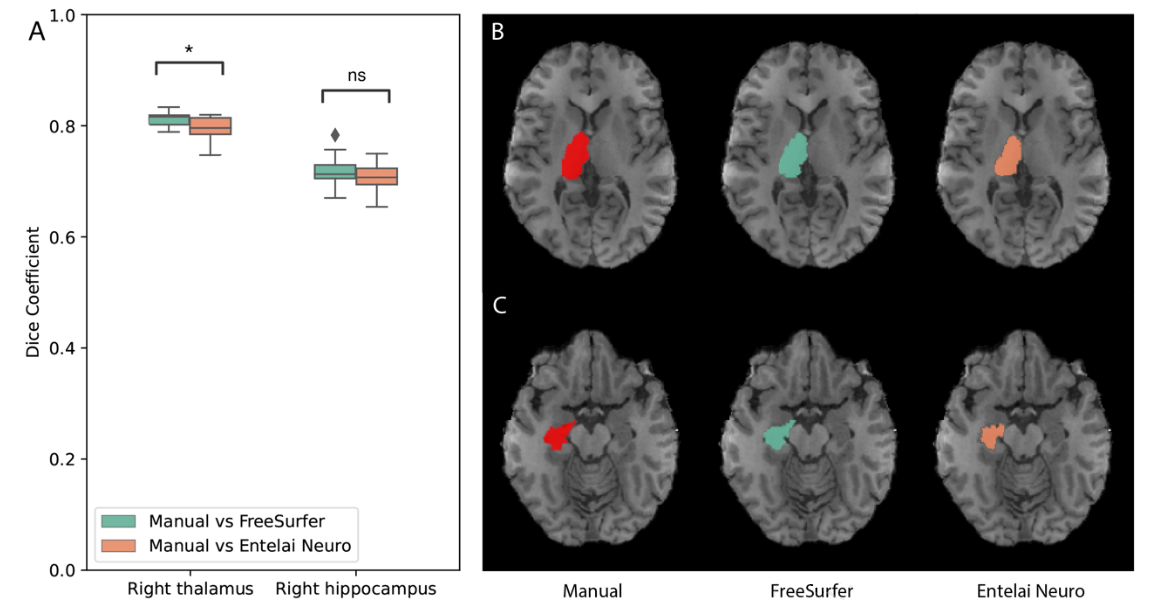}
\caption{Study N-C: Panel A shows the DC between the manual segmentations of the right thalamus and hippocampus and the outputs of FreeSurfer and Agent Neuro. * and ** denote p \textless{} 0.05 and p \textless{} 0.001, respectively, and ns denotes a non-significant difference. Panels B and C show the manual, FreeSurfer and Agent Neuro masks of the right thalamus and hippocampus. Adapted from Chaves et al. (2023).}
\label{fig:4_3_8}
\end{figure}

Against the manual segmentations, Agent Neuro obtained a mean Dice coefficient (DC) of 0.80 for the right thalamus and 0.71 for the right hippocampus. FreeSurfer obtained a mean DC of 0.81 for the right thalamus (p = 0.025) and 0.72 for the right hippocampus (p = 0.035) on the same dataset (Table~\ref{tab:4_3_5}). Figure~\ref{fig:4_3_7} shows the agreement between the tissue segmentations of FSL, CAT12 and Agent Neuro and the FreeSurfer reference, and Figure~\ref{fig:4_3_8} shows the subcortical results.

\begin{table}[htbp]
\centering
\footnotesize
\caption{Study N-C: Subcortical spatial agreement (mean DC) with the manual segmentations. p values refer to the comparison between Agent Neuro and FreeSurfer.}
\label{tab:4_3_5}
\begin{tabularx}{\linewidth}{>{\raggedright\arraybackslash\hsize=1.34\hsize}X>{\raggedright\arraybackslash\hsize=0.84\hsize}X>{\raggedright\arraybackslash\hsize=1.22\hsize}X>{\raggedright\arraybackslash\hsize=0.61\hsize}X}
\toprule
\textbf{Structure} & \textbf{Agent Neuro} & \textbf{FreeSurfer} & \textbf{p value} \\
\midrule
Right thalamus & 0.80 & 0.81 & 0.025 \\
Right hippocampus & 0.71 & 0.72 & 0.035 \\
\bottomrule
\end{tabularx}
\end{table}

\subparagraph*{Lesion Inpainting Ablation}

The tissue parcellation pipeline was run with and without lesion filling in the 91 patients. The inpainting step synthesizes normal-appearing white matter intensities inside the hyperintense FLAIR lesion footprints before T1 parcellation, which is intended to prevent hypointense lesions from being classified as sulcal CSF or cortical GM. In patients with low lesion loads, the differences between both pipelines were small. In patients with lesion loads above 15 mL, lesion filling was associated with more stable CSF and GM segmentation.

\subsubsection{Technical Validation of the Demyelinating Protocol}\label{sec:4_3_2}

\paragraph{Study N-D: MS Lesion Generalization Benchmark~\cite{chaves2024lesion}}\label{sec:4_3_2_1}

To evaluate the generalization of the 2.5D fully convolutional densely connected lesion segmentation module, Agent Neuro was compared with a deep learning method (nicMSlesions)~\cite{valverde2019oneshot} and two non-deep learning algorithms, the Lesion Prediction Algorithm (LPA)~\cite{schmidt2017lpa} and the Lesion Growth Algorithm (LGA)~\cite{schmidt2012lga}. The module was trained on an internal clinical cohort of 275 patients with MS and tested on three independent datasets:

\begin{itemize}
\item
  Internal real-world cohort (n = 20): retrospectively collected at the primary clinical center in Latin America and acquired on a GE Discovery 750 3.0 T scanner.
\item
  External real-world cohort (n = 18): retrospectively collected at an independent clinical center in Latin America and acquired on a Siemens Magnetom Prisma 3.0 T scanner.
\item
  External challenge cohort (n = 49): data from the MICCAI 2016 MSSEG challenge, acquired on four scanners (Siemens Verio 3.0 T, GE Discovery 750 3.0 T, Siemens Aera 1.5 T and Philips Ingenia 3.0 T)~\cite{commowick2018msseg}.
\end{itemize}

A stratified convenience sampling approach was used so that each dataset contained a similar distribution of subjects with low (\textless{} 5 mL), medium (5 to 15 mL) and high (\textgreater{} 15 mL) lesion loads (Table~\ref{tab:4_3_6}).

\begin{table}[htbp]
\centering
\footnotesize
\caption{Study N-D: Demographics and lesion load stratification of the MS cohorts.}
\label{tab:4_3_6}
\begin{tabularx}{\linewidth}{>{\raggedright\arraybackslash\hsize=1.32\hsize}X>{\raggedright\arraybackslash\hsize=0.86\hsize}X>{\raggedright\arraybackslash\hsize=0.86\hsize}X>{\raggedright\arraybackslash\hsize=0.95\hsize}X}
\toprule
\textbf{Characteristic} & \textbf{Internal real-world} & \textbf{External real-world} & \textbf{MICCAI 2016 challenge} \\
\midrule
Number of subjects & 20 & 18 & 49 \\
Female sex, n (\%) & 13 (65.0\%) & 12 (66.7\%) & 36 (73.5\%) \\
Mean age in years (range) & 35 (24 to 58) & 39 (23 to 79) & 45 (24 to 66) \\
Mean lesion load in mL & 10.2 & 11.9 & 15.1 \\
Lesion load \textless{} 5 mL, n (\%) & 7 (35.0\%) & 8 (44.4\%) & 19 (38.8\%) \\
Lesion load 5 to 15 mL, n (\%) & 8 (40.0\%) & 5 (27.8\%) & 12 (24.5\%) \\
Lesion load \textgreater{} 15 mL, n (\%) & 5 (25.0\%) & 5 (27.8\%) & 18 (36.7\%) \\
\bottomrule
\end{tabularx}
\end{table}

Using the expert manual segmentations as reference, Agent Neuro obtained a median DC of 0.73 in the internal dataset, compared with 0.53 for nicMSlesions, 0.57 for LPA and 0.41 for LGA. In the external real-world dataset, the median DC was 0.66 for Agent Neuro, 0.43 for nicMSlesions, 0.30 for LPA and 0.48 for LGA. In the challenge dataset, the median DC was 0.70 for Agent Neuro, 0.58 for nicMSlesions, 0.48 for LPA and 0.53 for LGA. The DC differences between Agent Neuro and each comparator were statistically significant in the three datasets. Agent Neuro also had the lowest median Hausdorff distance (HD) and average symmetric surface distance (ASSD) in each dataset. However, the HD differences were not statistically significant for LGA in the internal dataset, nor for nicMSlesions and LGA in the external real-world dataset (Table~\ref{tab:4_3_7}).

\begin{table}[htbp]
\centering
\footnotesize
\caption{Study N-D: ASSD, DC and HD (median, IQR) of each method against the manual segmentations. Asterisks denote the Wilcoxon rank-sum test for the comparison with Agent Neuro (*p \textless{} 0.05, **p \textless{} 0.001). ASSD: average symmetric surface distance; DC: Dice coefficient; HD: Hausdorff distance; IQR: interquartile range.}
\label{tab:4_3_7}
\begin{tabularx}{\linewidth}{>{\raggedright\arraybackslash\hsize=0.85\hsize}X>{\raggedright\arraybackslash\hsize=0.80\hsize}X>{\raggedright\arraybackslash\hsize=1.04\hsize}X>{\raggedright\arraybackslash\hsize=1.13\hsize}X>{\raggedright\arraybackslash\hsize=1.09\hsize}X>{\raggedright\arraybackslash\hsize=1.09\hsize}X}
\toprule
\textbf{Cohort} & \textbf{Metric} & \textbf{Agent Neuro} & \textbf{nicMSlesions} & \textbf{LPA} & \textbf{LGA} \\
\midrule
Internal (n = 20) & Median DC (IQR) & 0.73 (0.65 to 0.76) & 0.53 (0.42 to 0.59)** & 0.57 (0.43 to 0.67)* & 0.41 (0.31 to 0.57)** \\
Internal (n = 20) & Median HD (IQR) & 28.41 (23.13 to 52.18) & 36.52 (32.51 to 43.71)* & 35.89 (30.25 to 47.02)* & 38.54 (32.41 to 54.48) \\
Internal (n = 20) & Median ASSD (IQR) & 0.94 (0.77 to 2.36) & 2.15 (1.69 to 4.44)* & 2.72 (1.58 to 5.38)* & 4.11 (2.27 to 10.19)** \\
External (n = 18) & Median DC (IQR) & 0.66 (0.39 to 0.73) & 0.43 (0.04 to 0.61)* & 0.30 (0.23 to 0.51)** & 0.48 (0.32 to 0.60)* \\
External (n = 18) & Median HD (IQR) & 36.67 (29.68 to 48.63) & 47.27 (33.34 to 83.68) & 40.26 (35.08 to 52.48)* & 39.96 (34.73 to 45.79) \\
External (n = 18) & Median ASSD (IQR) & 2.13 (1.09 to 5.66) & 6.88 (1.85 to 16.21)* & 2.85 (1.99 to 6.94)* & 3.70 (2.21 to 5.46)* \\
Challenge (n = 49) & Median DC (IQR) & 0.70 (0.57 to 0.78) & 0.58 (0.31 to 0.67)** & 0.48 (0.30 to 0.65)** & 0.53 (0.24 to 0.67)* \\
Challenge (n = 49) & Median HD (IQR) & 28.79 (22.71 to 42.39) & 40.37 (33.23 to 57.32)** & 35.27 (29.78 to 44.87)* & 36.55 (31.02 to 47.48)* \\
Challenge (n = 49) & Median ASSD (IQR) & 1.64 (0.96 to 3.97) & 3.75 (1.78 to 8.82)** & 3.22 (2.19 to 8.41)* & 4.29 (2.13 to 11.99)** \\
\bottomrule
\end{tabularx}
\end{table}

Performance was also stratified by lesion volume (\textless{} 5 mL, 5 to 15 mL and \textgreater{} 15 mL). Figures 4.3.9, 4.3.10 and 4.3.11 show the overall DC and the DC by lesion volume for Agent Neuro, LGA, LPA and nicMSlesions in the internal, external real-world and challenge datasets, and Figure~\ref{fig:4_3_12} shows an example subject from the internal dataset.

\begin{figure}[!htbp]
\centering
\includegraphics[width=\linewidth,height=0.82\textheight,keepaspectratio]{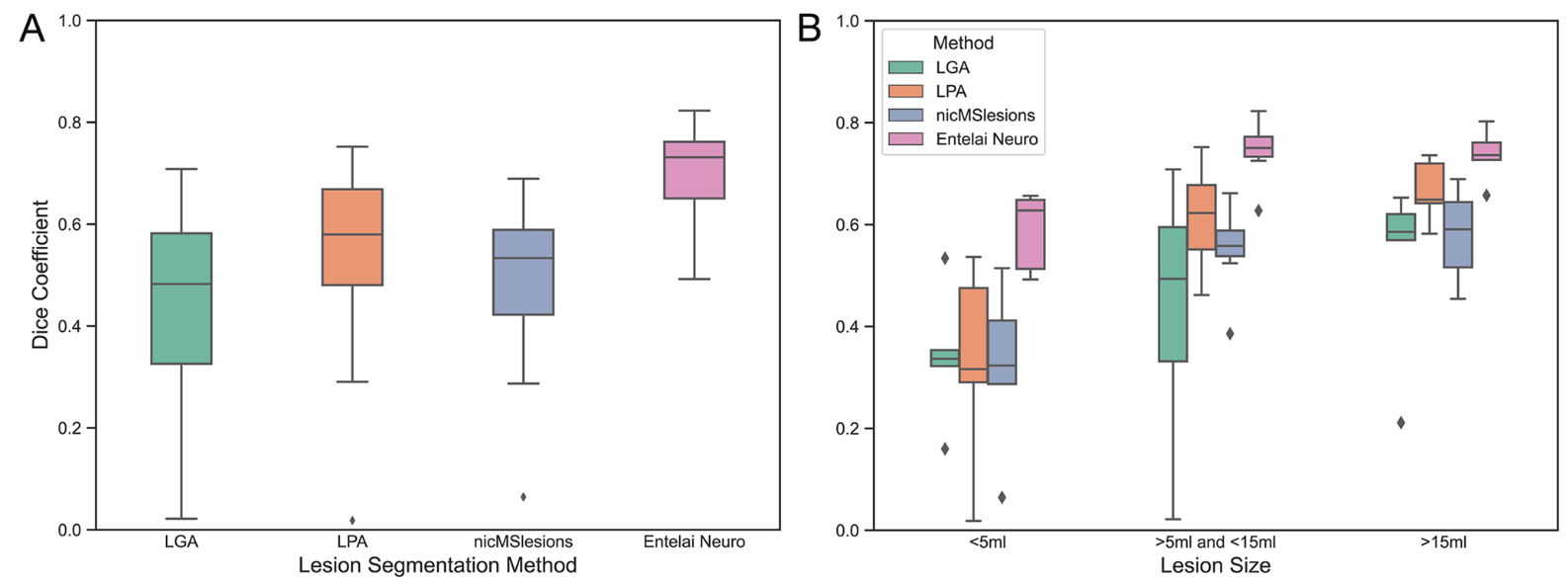}
\caption{Study N-D: Internal testing results. Overall DC (A) and DC grouped by lesion volume (\textless{} 5 mL, 5 to 15 mL and \textgreater{} 15 mL) (B) for Agent Neuro, LGA, LPA and nicMSlesions. Adapted from Chaves et al. (2024).}
\label{fig:4_3_9}
\end{figure}

\begin{figure}[!htbp]
\centering
\includegraphics[width=\linewidth,height=0.82\textheight,keepaspectratio]{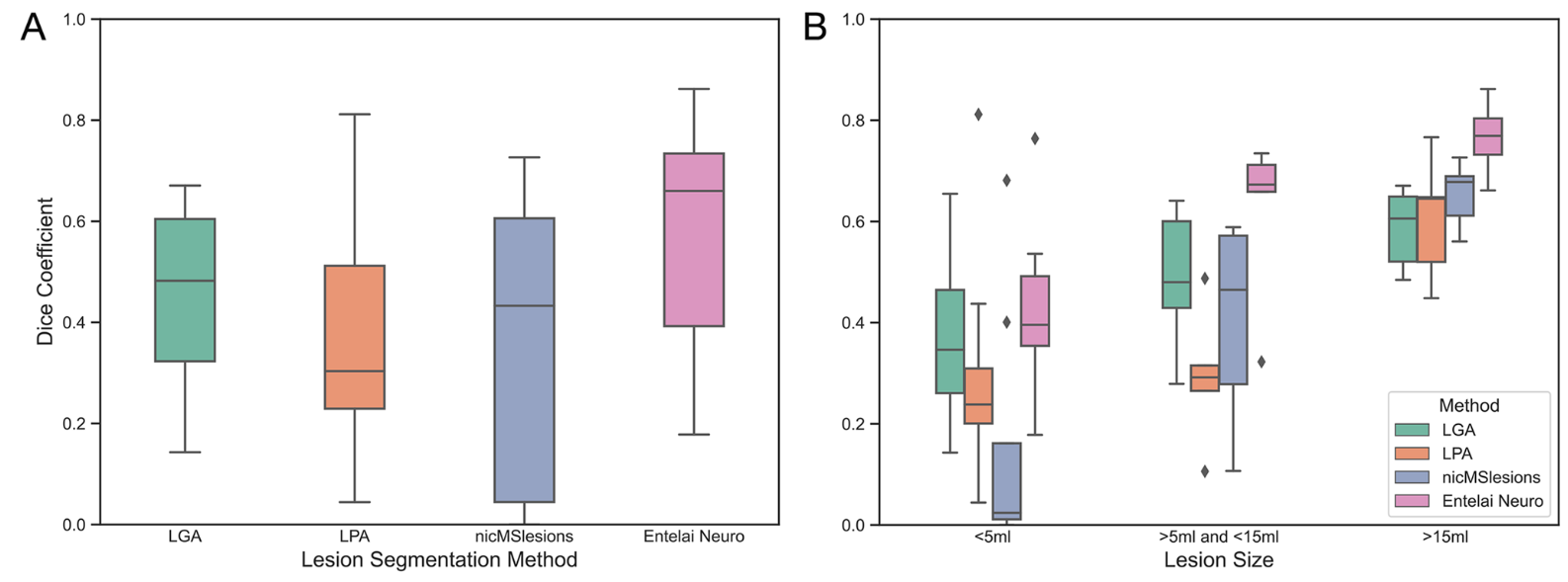}
\caption{Study N-D: External real-world testing results. Overall DC (A) and DC grouped by lesion volume (\textless{} 5 mL, 5 to 15 mL and \textgreater{} 15 mL) (B) for Agent Neuro, LGA, LPA and nicMSlesions. Adapted from Chaves et al. (2024).}
\label{fig:4_3_10}
\end{figure}

\begin{figure}[!htbp]
\centering
\includegraphics[width=\linewidth,height=0.82\textheight,keepaspectratio]{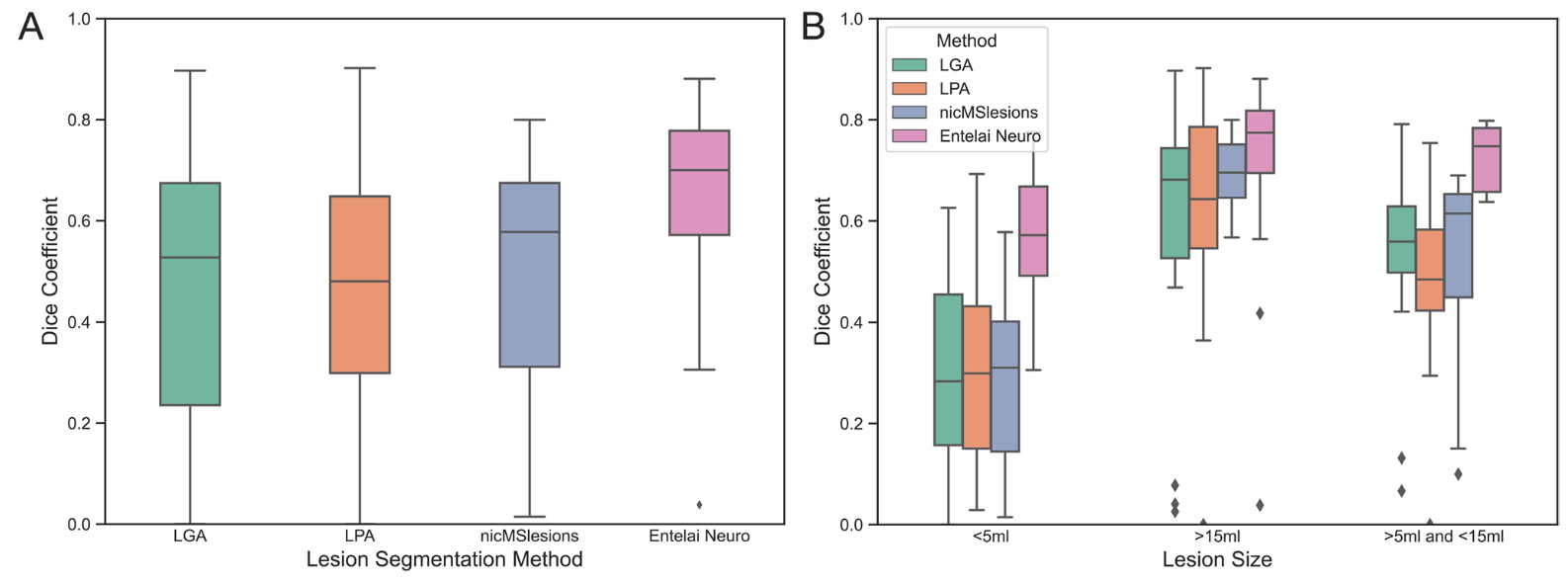}
\caption{Study N-D: External challenge testing results. Overall DC (A) and DC grouped by lesion volume (\textless{} 5 mL, 5 to 15 mL and \textgreater{} 15 mL) (B) for Agent Neuro, LGA, LPA and nicMSlesions. Adapted from Chaves et al. (2024).}
\label{fig:4_3_11}
\end{figure}

\begin{figure}[!htbp]
\centering
\includegraphics[width=\linewidth,height=0.82\textheight,keepaspectratio]{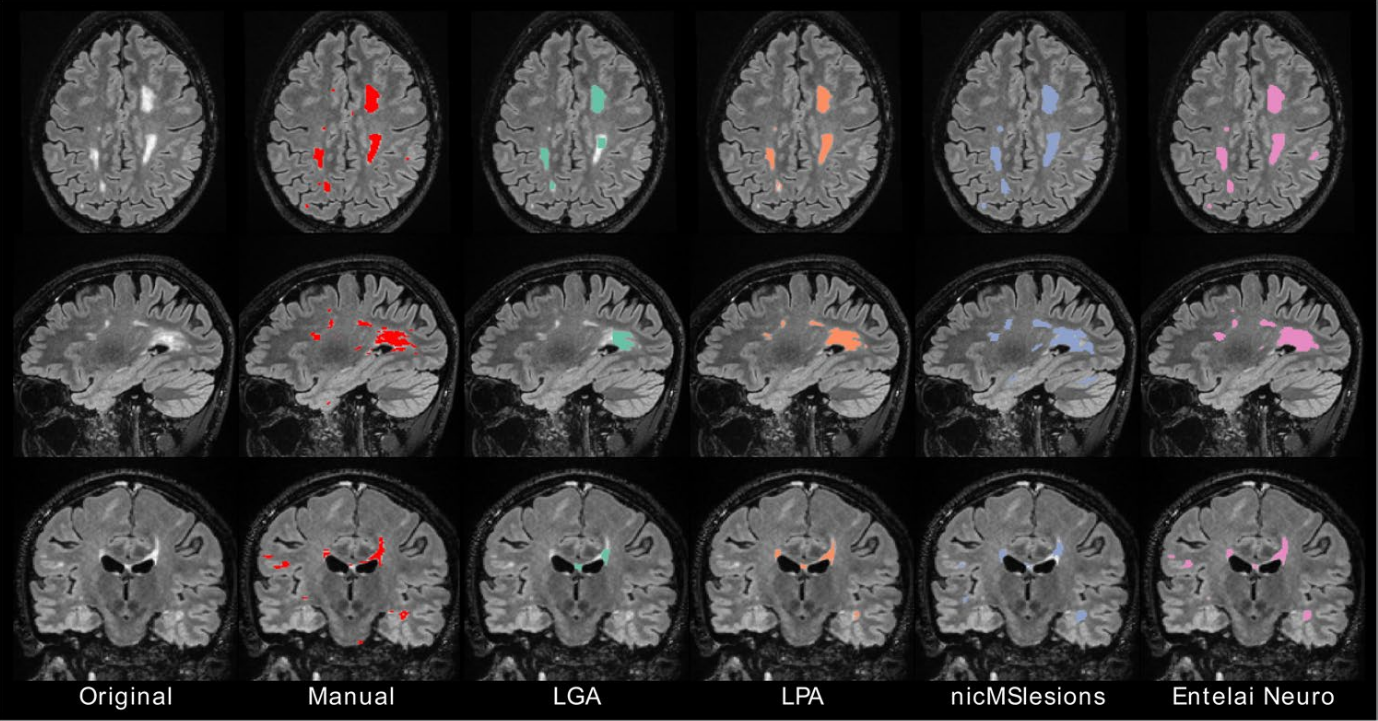}
\caption{Study N-D: Example subject from the internal dataset (35-year-old male) with the original 3D FLAIR sequence (first column) and the manual (second column), LGA (third column), LPA (fourth column), nicMSlesions (fifth column) and Agent Neuro (sixth column) segmentation masks over axial (first row), sagittal (second row) and coronal (third row) reformatted 3D FLAIR images. Adapted from Chaves et al. (2024).}
\label{fig:4_3_12}
\end{figure}

\paragraph{Study N-E: Cross-Scanner Lesion Robustness~\cite{chaves2024lesion}}\label{sec:4_3_2_2}

To assess the stability of lesion load quantification when a patient is scanned on different hardware, an ambispective test-retest study was conducted. Six patients with MS were prospectively recruited and underwent four MRI scans in two visits on two scanners (a Philips Achieva 1.5 T and a GE Discovery 750 3.0 T). Robustness was quantified with the DC (spatial agreement) and the volumetric coefficient of variation (CV) in four conditions: same scanner and same visit (SSSV), same scanner and different visit (SSDV), different scanner and same visit (DSSV), and different scanner and different visit (DSDV).

Agent Neuro had the highest median DC in all four conditions (0.88 in SSSV, 0.90 in SSDV, 0.83 in DSSV and 0.82 in DSDV). The differences with nicMSlesions, LPA and LGA were statistically significant in all comparisons except LPA in the SSSV condition (Table~\ref{tab:4_3_8}). The median DC of the four methods was lower in the different-scanner conditions (DSSV and DSDV) than in the same-scanner conditions. In the DSDV condition, the median DC was 0.82 for Agent Neuro, 0.54 for nicMSlesions, 0.73 for LPA and 0.56 for LGA. The volumetric CV of Agent Neuro ranged from 0.7\% to 7.9\% across conditions and was the lowest among the methods.

\begin{table}[htbp]
\centering
\footnotesize
\caption{Study N-E: Median DC (IQR) in each scanning condition. Asterisks denote the Wilcoxon rank-sum test for the comparison with Agent Neuro (*p \textless{} 0.05, **p \textless{} 0.001).}
\label{tab:4_3_8}
\begin{tabularx}{\linewidth}{>{\raggedright\arraybackslash\hsize=0.96\hsize}X>{\raggedright\arraybackslash\hsize=1.00\hsize}X>{\raggedright\arraybackslash\hsize=1.00\hsize}X>{\raggedright\arraybackslash\hsize=1.00\hsize}X>{\raggedright\arraybackslash\hsize=1.05\hsize}X}
\toprule
\textbf{Algorithm} & \textbf{SSSV} & \textbf{SSDV} & \textbf{DSSV} & \textbf{DSDV} \\
\midrule
Agent Neuro & 0.88 (0.87 to 0.90) & 0.90 (0.90 to 0.92) & 0.83 (0.82 to 0.85) & 0.82 (0.80 to 0.83) \\
nicMSlesions & 0.80 (0.78 to 0.83)* & 0.83 (0.75 to 0.85)* & 0.63 (0.51 to 0.66)* & 0.54 (0.43 to 0.56)** \\
LPA & 0.85 (0.81 to 0.89) & 0.87 (0.86 to 0.89)* & 0.77 (0.75 to 0.78)* & 0.73 (0.69 to 0.76)** \\
LGA & 0.82 (0.76 to 0.83)* & 0.83 (0.78 to 0.86)* & 0.63 (0.55 to 0.66)* & 0.56 (0.50 to 0.64)** \\
\bottomrule
\end{tabularx}
\end{table}

\begin{figure}[!htbp]
\centering
\includegraphics[width=\linewidth,height=0.82\textheight,keepaspectratio]{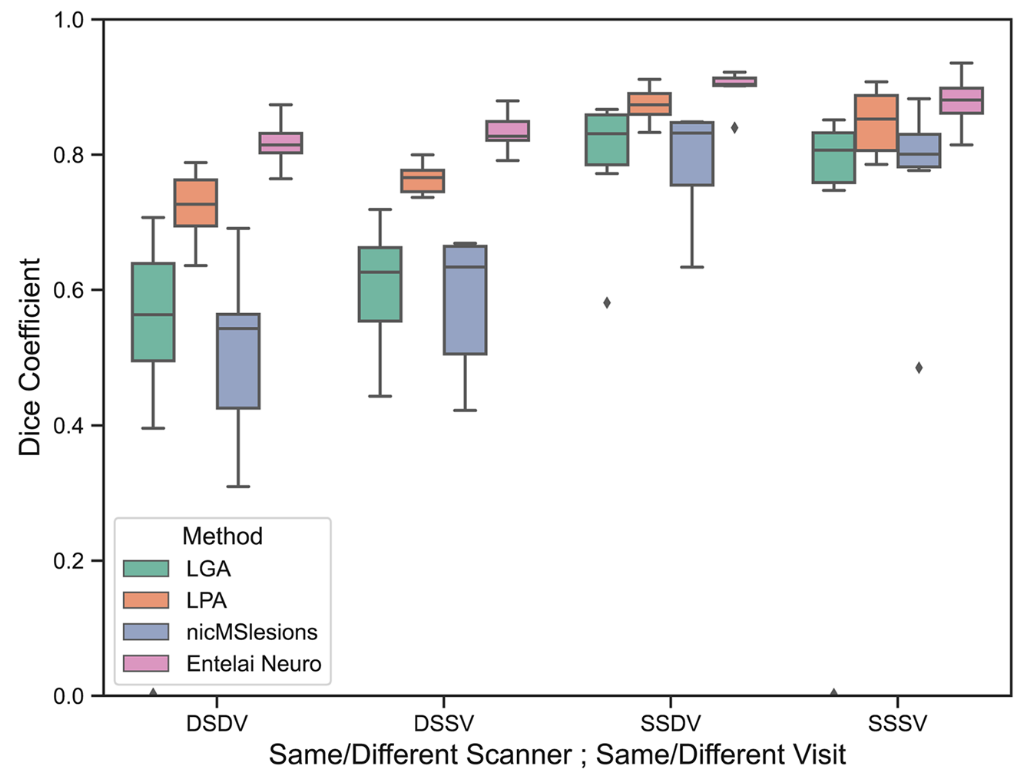}
\caption{Study N-E: Box plots of the DC of Agent Neuro, nicMSlesions, LPA and LGA in the SSSV, SSDV, DSSV and DSDV conditions. Adapted from Chaves et al. (2024).}
\label{fig:4_3_13}
\end{figure}

\subsubsection{Clinical Evaluation and Diagnostic Impact}\label{sec:4_3_3}

\paragraph{Study N-F: Early Atrophy Prevalence~\cite{chaves2024atrophy}}\label{sec:4_3_3_1}

To evaluate the prevalence of brain atrophy at disease onset, Agent Neuro was applied to an inception cohort of 166 patients with newly diagnosed relapsing-remitting MS (2017 McDonald criteria~\cite{thompson2018mcdonald}). All patients were treatment-naïve at the time of the baseline MRI. In this cohort, 67\% were female, the mean age was 40 years (range 22 to 78) and the mean baseline lesion load was 8.3 mL (Table~\ref{tab:4_3_9}). Atrophy was defined as a volume below the 5th percentile of a normative database of 2,653 subjects, 57\% of whom were female.

\begin{figure}[!htbp]
\centering
\includegraphics[width=\linewidth,height=0.82\textheight,keepaspectratio]{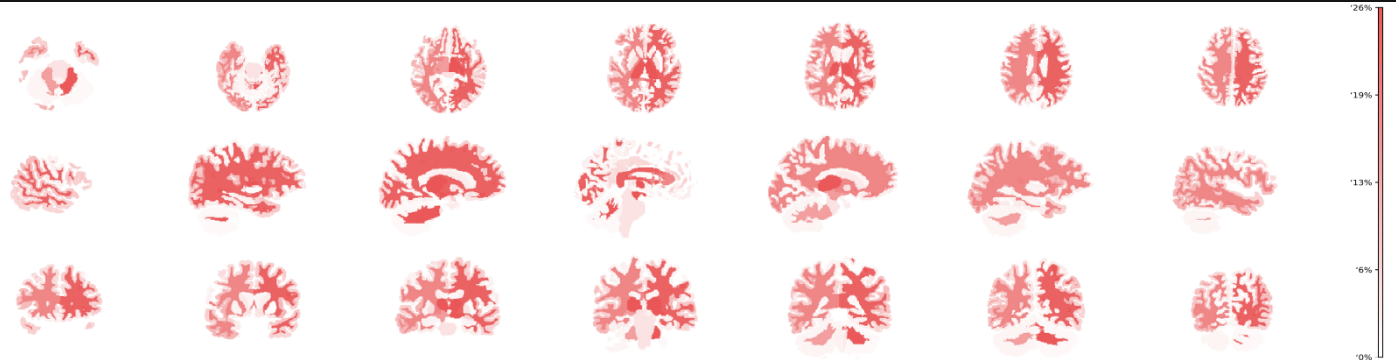}
\caption{Study N-F: Prevalence of atrophy in the recently diagnosed MS cohort. Cortical and subcortical regions with a higher degree of atrophy (defined as a percentile below the 5th) are shown in burgundy (maximum of 26\% in the thalami), and regions with a lower degree or no atrophy are shown in light salmon. Axial, sagittal and coronal slices are shown in the first, second and third rows, respectively. Adapted from Chaves et al. (2023).}
\label{fig:4_3_14}
\end{figure}

\begin{figure}[!htbp]
\centering
\includegraphics[width=\linewidth,height=0.82\textheight,keepaspectratio]{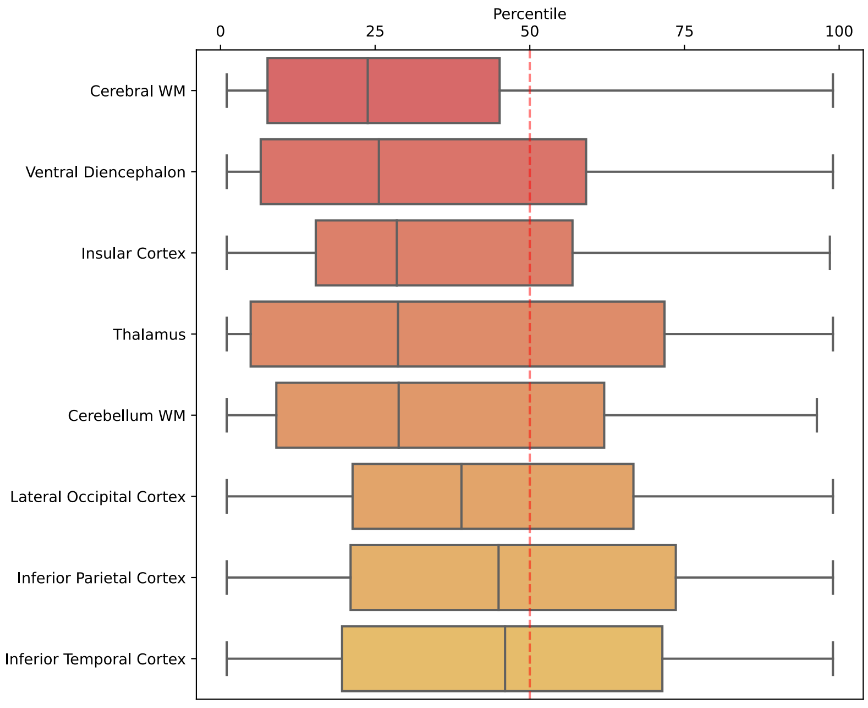}
\caption{Study N-F: Cerebral regions with median percentiles below the 50th percentile in recently diagnosed MS patients. Box-and-whisker plot showing the regions with median percentiles lower than the 50th percentile and their interquartile ranges. The red dashed line denotes the 50th percentile. Adapted from Chaves et al. (2023).}
\label{fig:4_3_15}
\end{figure}

White matter atrophy was found in 23\% of the patients (42 patients) and gray matter atrophy in 5.5\% (10 patients). Global atrophy, defined as a brain parenchymal fraction below the 5th normative percentile, was found in 8.2\% of the patients (15 patients). Among the smaller regions, thalamic atrophy was found in 26\% of the patients (48 patients) and hippocampal atrophy in 2.2\% (4 patients). Figure~\ref{fig:4_3_14} shows the regional prevalence of atrophy, and Figure~\ref{fig:4_3_15} shows the regions with median percentiles below the 50th percentile.

\begin{table}[htbp]
\centering
\footnotesize
\caption{Study N-F: Clinical characteristics of the newly diagnosed MS inception cohort.}
\label{tab:4_3_9}
\begin{tabularx}{\linewidth}{>{\raggedright\arraybackslash\hsize=1.38\hsize}X>{\raggedright\arraybackslash\hsize=0.62\hsize}X}
\toprule
\textbf{Variable} & \textbf{Value} \\
\midrule
Number of subjects, n (\%) & 166 (100.0\%) \\
Female sex & 67\% \\
Mean age in years (range) & 40 (22 to 78) \\
Mean lesion load in mL & 8.3 \\
Treatment-naïve, n (\%) & 166 (100.0\%) \\
Lesion load \textless{} 5 mL, n (\%) & 98 (59.0\%) \\
Lesion load 5 to 15 mL, n (\%) & 37 (22.3\%) \\
Lesion load \textgreater{} 15 mL, n (\%) & 31 (18.7\%) \\
\bottomrule
\end{tabularx}
\end{table}

\paragraph{Study N-G: Clinical Decision Impact~\cite{chaves2024atrophy}}\label{sec:4_3_3_2}

To assess whether automated brain atrophy information changes the clinical management of specialists, a two-session survey with a one-month washout interval was conducted in 21 neurologists specialized in MS. Each neurologist evaluated four anonymized clinical vignettes based on real patients with MS. The vignettes combined clinical disease activity (active or stable) and brain atrophy (present or absent). In the first session, the neurologists made treatment and prognostic decisions using the clinical history and the native MRI images. In the second session, they re-evaluated the same cases with the Agent Neuro volumetric report in addition (Table~\ref{tab:4_3_10}).

In the vignette with atrophy and without clinical activity, the choice of a more intensive treatment strategy changed after the report (p \textless{} 0.001): second-line DMT was selected by 6 neurologists (28.6\%) in session 1 and 9 (42.9\%) in session 2, and no DMT by 2 (9.5\%) in session 1 and 0 (0.0\%) in session 2. In the vignette without atrophy and without clinical activity, the choice of no DMT increased from 14 neurologists (66.7\%) to 17 (81.0\%).

The prognosis assessment changed after the report in the vignette with atrophy and clinical activity (p \textless{} 0.001). In the vignettes without atrophy, the prognosis was rated as better both with clinical activity (p = 0.01) and without it (p \textless{} 0.001). Finally, in the two vignettes without atrophy, the number of neurologists requesting cognitive evaluation decreased from 17 (81.0\%) to 15 (71.4\%).

\begin{table}[htbp]
\centering
\scriptsize
\caption{Study N-G: Treatment, cognitive evaluation and prognosis decisions of the 21 neurologists in session 1 (without the report) and session 2 (with the Agent Neuro report) in each of the four clinical vignettes, n (\%).}
\label{tab:4_3_10}
\begin{tabularx}{\linewidth}{>{\raggedright\arraybackslash\hsize=1.60\hsize}X>{\raggedright\arraybackslash\hsize=0.89\hsize}X>{\raggedright\arraybackslash\hsize=0.89\hsize}X>{\raggedright\arraybackslash\hsize=0.89\hsize}X>{\raggedright\arraybackslash\hsize=0.89\hsize}X>{\raggedright\arraybackslash\hsize=0.89\hsize}X>{\raggedright\arraybackslash\hsize=0.89\hsize}X>{\raggedright\arraybackslash\hsize=1.02\hsize}X>{\raggedright\arraybackslash\hsize=1.02\hsize}X}
\toprule
 & \multicolumn{2}{l}{\textbf{No atrophy and activity}} & \multicolumn{2}{l}{\textbf{No atrophy and no activity}} & \multicolumn{2}{l}{\textbf{Atrophy and no activity}} & \multicolumn{2}{l}{\textbf{Atrophy and activity}} \\
\midrule
 & Session 1 & Session 2 & Session 1 & Session 2 & Session 1 & Session 2 & Session 1 & Session 2 \\
Treatment &  &  &  &  &  &  &  &  \\
No DMT & 2 (9.5\%) & 1 (4.8\%) & 14 (66.7\%) & 17 (81.0\%) & 2 (9.5\%) & 0 (0.0\%) & 0 (0.0\%) & 0 (0.0\%) \\
First-line DMT & 5 (23.8\%) & 6 (28.6\%) & 7 (33.3\%) & 4 (19.0\%) & 13 (61.9\%) & 12 (57.1\%) & 0 (0.0\%) & 0 (0.0\%) \\
Second-line DMT & 14 (66.7\%) & 14 (66.7\%) & 0 (0.0\%) & 0 (0.0\%) & 6 (28.6\%) & 9 (42.9\%) & 21 (100.0\%) & 21 (100.0\%) \\
Cognitive evaluation &  &  &  &  &  &  &  &  \\
Yes & 17 (81.0\%) & 15 (71.4\%) & 17 (81.0\%) & 15 (71.4\%) & 20 (95.2\%) & 19 (90.5\%) & 19 (90.5\%) & 19 (90.5\%) \\
No & 4 (19.0\%) & 6 (28.6\%) & 4 (19.0\%) & 6 (28.6\%) & 1 (4.8\%) & 2 (9.5\%) & 2 (9.5\%) & 2 (9.5\%) \\
Prognosis &  &  &  &  &  &  &  &  \\
Very bad & 0 (0.0\%) & 0 (0.0\%) & 0 (0.0\%) & 0 (0.0\%) & 0 (0.0\%) & 1 (4.8\%) & 5 (23.8\%) & 1 (4.8\%) \\
Bad & 4 (19.0\%) & 2 (9.5\%) & 0 (0.0\%) & 0 (0.0\%) & 2 (9.5\%) & 2 (9.5\%) & 11 (52.4\%) & 12 (57.1\%) \\
Regular & 13 (61.9\%) & 12 (57.1\%) & 5 (23.8\%) & 5 (23.8\%) & 12 (57.1\%) & 12 (57.1\%) & 4 (19.0\%) & 7 (33.3\%) \\
Good & 3 (14.3\%) & 5 (23.8\%) & 13 (61.9\%) & 11 (52.4\%) & 7 (33.3\%) & 6 (28.6\%) & 1 (4.8\%) & 1 (4.8\%) \\
Very good & 1 (4.8\%) & 2 (9.5\%) & 3 (14.3\%) & 5 (23.8\%) & 0 (0.0\%) & 0 (0.0\%) & 0 (0.0\%) & 0 (0.0\%) \\
\bottomrule
\end{tabularx}
\end{table}

\section{Limitations, Operating Boundaries and Clinical Safety}\label{sec:5}

Deploying artificial intelligence, including multimodal generative models, in high-throughput clinical workflows requires documenting the operational parameters, hardware constraints, regulatory clearances and potential failure modes of each system. Agent One operates as an assistive Software as a Medical Device (SaMD) and is subject to the governance protocols described in this section.

\FloatBarrier
\subsection{Regulatory Clearance and Quality Assurance Framework}\label{sec:5_1}

The clinical translation of Agent One builds on the quality management framework and the regulatory registrations of its predecessor platform, Entelai Pic.

\subsubsection*{Regulatory Authorizations}

Entelai Pic is authorized by the National Administration of Drugs, Foods and Medical Technology of Argentina (ANMAT) under Medical Product Registration No. 2477-1 (PM 2477-1). This authorization followed an eighteen-month joint technical collaboration with ANMAT to establish a regulatory framework for medical AI in the region. Regulatory reciprocity agreements between ANMAT and the Public Health Institute (ISP) of Chile enable its clinical deployment in Chilean healthcare institutions. In addition, the platform obtained regulatory clearance for the Brazilian market from the National Health Surveillance Agency (ANVISA) under Registration No. INVIMA 2025DM-0031624.

\subsubsection*{Quality Management Standards}

All algorithmic pipelines and operational deployments comply with quality and risk management standards for medical software ( e.g., ISO 62304 and  ISO 14971).

\subsubsection*{Three-Tiered Quality Control Protocol}

Before production deployment, every diagnostic algorithm goes through three validation stages to support its clinical accuracy: (1) internal verification against curated benchmark corpora, (2) external validation on independent academic cohorts, and (3) site-specific commissioning with the installing clinical facility using local patient data. If commissioning reveals a variance that exceeds the predetermined quality criteria, the pipeline supports custom fine-tuning and calibration to the local equipment and workflow.

\FloatBarrier
\subsection{Hardware Compatibility and Acquisition Boundaries}\label{sec:5_2}

Diagnostic reliability depends on adherence to the acquisition protocols. Processing contraindicated or non-standard studies may lead to feature corruption, segmentation inaccuracies or misclassification.

\subsubsection*{Agent Mammo}

\paragraph*{Supported Hardware and Modalities}

Agent Mammo is intended for full-field digital mammography. Apart from pretraining on digitized screen-film images (CBIS-DDSM~\cite{lee2017cbisddsm}), the models were trained on direct digital acquisitions from Hologic, Siemens, General Electric and Fujifilm systems~\cite{wu2020nyu,trivedi2026rsna}. The evaluation in Section~\ref{sec:4_1} covers Siemens Mammomat Inspiration, Hologic Selenia Dimensions and Lorad Selenia, Planmed Nuance, IMS Giotto Class and Image 3DL, and the DRTECH RSM 1824C, a flat-panel detector that retrofits analog mammography units (Study M-D). Performance on other systems has not been evaluated.

Computed radiography (CR) mammography with storage-phosphor plates and digitized screen-film mammograms were not represented in fine-tuning or evaluation and are not supported.

\paragraph*{Supported Projections}

The pipeline requires paired orthogonal views, the craniocaudal (CC) and mediolateral-oblique (MLO) projections, for every breast evaluated.

\begin{itemize}
\item
  Bilateral exams: standard four-view screening studies (L-CC, L-MLO, R-CC and R-MLO) are processed with full bilateral comparative reasoning.
\item
  Unilateral exams: unilateral studies (e.g., in patients with a history of unilateral mastectomy) are supported, provided that the imaged breast includes both the CC and MLO projections.
\item
  Single-projection rejection: the ingestion gateway automatically rejects studies that contain only one view of a breast (CC or MLO alone).
\end{itemize}

\paragraph*{Contraindications and Out-of-Scope Studies}

\begin{itemize}
\item
  Digital Breast Tomosynthesis (DBT): tomosynthesis projection data and reconstructed slice stacks require dedicated volumetric processing and cannot be analyzed with the 2D FFDM pipeline.
\item
  Specialized diagnostic views: spot-compression, magnification and rolled views and Contrast-Enhanced Mammography (CEM) are contraindicated, because their spatial priors and local intensity profiles differ from those of standard screening views.
\item
  Breast implants and post-surgical architecture: implant views are ingested for triage classification. However, dense silicone or saline implants cause marked radiographic attenuation that can obscure the retropectoral and deep posterior parenchyma. In patients with previous breast-conserving surgery or implants, reports should be reviewed with caution because of foreign-body shadowing and architectural scarring.
\end{itemize}

\subsubsection*{Agent X-Ray}

\paragraph*{Supported Hardware and Projections}

Agent X-Ray is validated on standard digital radiography platforms (both CR and direct DX) with upright frontal projections, either posteroanterior (PA) or anteroposterior (AP).

\paragraph*{Pediatric Boundary}

The system is contraindicated in pediatric patients under 16 years of age because of differences in musculoskeletal development, open growth plates and cardiothoracic ratios.

\paragraph*{Contraindicated Acquisitions}

Lateral, lateral decubitus, lordotic and oblique projections are not supported. Severe patient rotation, suboptimal inspiration (fewer than 8 posterior ribs visible above the diaphragm), and heavy obscuration by external monitoring lines, surgical drains or orthopedic hardware may degrade localization accuracy.

\subsubsection*{Agent Neuro}

\paragraph*{Hardware, Coil and Spatial Coverage Requirements}

Diagnostic accuracy and volumetric consistency require the following scanner and acquisition parameters:

\begin{itemize}
\item
  Magnetic field strength: 1.5 T to 3.0 T systems.
\item
  Radiofrequency coil: dedicated phased-array head coil with more than 8 channels.
\item
  Anatomical coverage: the number of slices depends on the slice thickness, plane and acquisition scheme, but the volumetric field of view must completely encompass the neurocranium. Acquisitions must include visible free air surrounding the calvaria in all planes and provide complete, untruncated coverage of the posterior fossa and skull base.
\end{itemize}

\paragraph*{Minimum Sequence Acquisition Parameters}

To allow valid tissue parcellation (Volumetry Protocol) and lesion segmentation and inpainting (Demyelinating Protocol), the input volumes must meet the technical specifications in Table~\ref{tab:5_2_1}.

\begin{table}[htbp]
\centering
\footnotesize
\caption{Minimum acquisition parameters for the Agent Neuro input sequences.}
\label{tab:5_2_1}
\begin{tabularx}{\linewidth}{>{\raggedright\arraybackslash\hsize=0.56\hsize}X>{\raggedright\arraybackslash\hsize=1.22\hsize}X>{\raggedright\arraybackslash\hsize=1.22\hsize}X}
\toprule
\textbf{Parameter} & \textbf{Unenhanced 3D T1-weighted volume} & \textbf{3D FLAIR volume} \\
\midrule
Acquisition mode & 3D volumetric & 3D volumetric \\
Contrast agent & Non-contrast (unenhanced) & Non-contrast \\
Slice thickness & \textless{} 1.2 mm (1.0 mm isotropic recommended) & \textless{} 1.2 mm (1.0 mm isotropic recommended) \\
Field of view & 256 mm & 256 mm \\
Acquisition matrix & 256 × 256 & 256 × 256 \\
\bottomrule
\end{tabularx}
\end{table}

\paragraph*{Contraindications and Ingestion Rejection Triggers}

Studies that do not meet the following acquisition criteria are rejected or flagged as non-evaluable to prevent erroneous volumetric calculations:

\begin{itemize}
\item
  2D thick-slice acquisitions: 2D multi-slice acquisitions with a slice thickness of 2.0 mm or more, or with large inter-slice gaps, are contraindicated because of partial-volume artifacts along the cortical mantle.
\item
  Contrast-enhanced T1 sequences: post-gadolinium T1 scans cannot replace the unenhanced 3D T1 volume, because contrast enhancement in vascular structures, choroid plexuses and active lesions alters the native tissue intensity distributions.
\item
  Field strengths out of range: ultra-high-field systems (7.0 T or more) and low-field open scanners (below 1.5 T) are outside the validated operating range.
\item
  Gross structural distortion: scans with substantial patient motion, geometric truncation of the posterior fossa, or extensive space-occupying lesions with severe midline shift cannot be reliably parcellated.
\end{itemize}

\FloatBarrier
\subsection{Demographic Representation and Dataset Generalization}\label{sec:5_3}

\subsubsection*{Geographic and Vendor Distribution}

The public datasets used to train Agent Mammo and Agent X-Ray originate mainly from North America, Australia and Europe. Agent Mammo builds on CBIS-DDSM (United States)~\cite{lee2017cbisddsm}, the RSNA Screening Mammography Breast Cancer Detection dataset (Emory Healthcare, United States, and BreastScreen Victoria, Australia)~\cite{trivedi2026rsna} and the NYU Breast Cancer Screening Dataset (United States)~\cite{wu2020nyu}. Agent X-Ray was trained on PadChest (Spain)~\cite{bustos2020padchest}, CheXpert (United States)~\cite{irvin2019chexpert} and MIMIC-CXR (United States)~\cite{johnson2019mimic}. Agent Neuro was not trained on public datasets. Its volumetry network was trained on more than 1,500 FreeSurfer parcellations that were visually inspected and corrected by a neuroradiologist, and its lesion segmentation network on 275 patients with multiple sclerosis from a single center in Buenos Aires, Argentina. European multiple sclerosis data (MICCAI MSSEG) was used only for testing.

The training scanners also differ by module. The Agent Mammo cohorts include Hologic, Siemens, General Electric and Fujifilm systems. The Agent Neuro lesion model was trained on a single scanner, a GE Discovery 750 3.0 T, and was then tested on other vendors and field strengths. Section~\ref{sec:4} reports independent studies conducted with different scanner vendors, geographies and populations, which show the strengths and weaknesses of each module across these settings. Performance may still vary in clinical settings with different patient demographics, scanner models that were not represented, or different local scanning techniques.

\subsubsection*{Incidence and Spectrum Bias}

The prevalence of positive pathology in the training splits was intentionally enriched to optimize the discriminative boundaries. In routine, low-prevalence screening populations (approximately 0.5\%), the positive predictive value (PPV) of an uncalibrated score is substantially lower than in enriched cohorts, as reflected by the range of PPV values across the cohorts of Section~\ref{sec:4_1}. Agent Mammo therefore reports a rank-based percentile score calibrated against the pooled cohort of Studies M-A to M-E (Section~\ref{sec:3_1}), which combines screening, diagnostic and public benchmark data with malignancy prevalences between 0.6\% and 12.3\%. The score places a study relative to that cohort and is not a probability of malignancy, and the PPV at any operating point still depends on the prevalence of the population in which the system is deployed.

\FloatBarrier
\subsection{Intended Use and Human-in-the-Loop Governance}\label{sec:5_4}

\subsubsection*{Assistive CADe/CADx Classification}

Agent One is designated strictly as a concurrent reader, triage prioritization and clinical decision support system. It is not cleared or intended for autonomous diagnosis, for primary screening triage without radiologist review, or for automated signing of medical records.

\subsubsection*{Clinical Primacy}

All algorithmic scores, saliency bounding circles, volumetric percentiles and synthesized report drafts must be reviewed and confirmed by a board-certified physician or specialist. The final medical diagnosis, therapy modification and patient management decisions remain the sole professional responsibility of the treating clinician.

A deferral report from Agent Mammo is not a negative result: it marks a study that the system did not interpret. Agent Mammo has no access to prior examinations or clinical history, so findings whose classification depends on them are always deferred, and it cannot report findings that neither the upstream modules nor the VLM detect.

\section{Conclusion}\label{sec:6}

Agent One brings AI-assisted interpretation into the radiologist's everyday workflow. It is an AI-native PACS, RIS, and DICOM viewer that stores and displays studies from any DICOM modality, and it includes three AI modules: Agent Mammo for screening mammography, Agent X-Ray for chest radiography, and Agent Neuro for quantitative brain MRI. Because the AI runs inside the same environment where studies are stored, read, and reported, its outputs reach the radiologist at the point of interpretation, with no separate system to open.

Each module separates image analysis from report drafting. Deep learning models detect, localize, segment, or quantify findings, and their outputs are shown on the images so the radiologist can check them. Agent X-Ray and Agent Neuro then build the draft report from fixed templates with deterministic rules. Agent Mammo uses a vision-language model to describe the study, but deterministic rules decide whether that description is used and assign the BI-RADS category: a report is drafted only for studies classified as negative or benign, and every other study is referred to the radiologist.

The evaluation covered the conditions under which the system is expected to operate. The malignancy and breast density outputs of Agent Mammo were tested on five cohorts that differ in geography, acquisition equipment, disease prevalence, and reference standard. Agent X-Ray was assessed in a multi-reader observer study of COVID-19 pneumonia and compared with three radiologists on 200 CheXpert studies. Agent Neuro was compared with established neuroimaging software for volumetric concordance and scanner robustness, evaluated for demyelinating lesion segmentation across scanners from multiple vendors, and studied in a cohort of patients with newly diagnosed MS and in a survey of its effect on specialist decisions.

Agent One is an assistive CADe/CADx tool, used under human-in-the-loop governance: it supports clinical judgment but does not replace it. The results reported here apply within the operating boundaries described in Section~\ref{sec:5}.

\bibliographystyle{unsrtnat}
\bibliography{references}

\end{document}